\documentclass[11pt,letterpaper]{article}
\usepackage[margin=1in]{geometry}
\usepackage[T1]{fontenc}
\usepackage{lmodern}
\usepackage{amsmath,amssymb,amsthm,booktabs,array,tabularx}
\usepackage[round,authoryear]{natbib}
\usepackage{microtype,xurl}

\usepackage[hidelinks]{hyperref}
\hypersetup{pdftitle={Is Information Current? Latent Kernels and Multistage Learning with Random Cut Forests}}
\newtheorem{theorem}{Theorem}[section]
\newtheorem{proposition}[theorem]{Proposition}
\newtheorem{corollary}[theorem]{Corollary}
\theoremstyle{definition}
\newtheorem{example}[theorem]{Example}
\newcommand{\one}{\mathbf 1}
\newcommand{\tr}{\operatorname{tr}}

\newcommand{\R}{\mathbb R}
\newcommand{\E}{\mathbb E}
\newcommand{\parn}{\operatorname{par}}
\newcommand{\lca}{\operatorname{lca}}
\newcolumntype{Y}{>{\raggedright\arraybackslash}X}
\newcommand{\code}[1]{\texttt{\detokenize{#1}}}
\newcommand{\rcfd}[1]{\texttt{RCFDirected}(#1)}
\newcommand{\rcfself}{\rcfd{\texttt{self}}}
\newenvironment{procedure}[1]{\par\medskip\noindent\begin{minipage}{\linewidth}\hrule\medskip\noindent\textbf{#1}\par\smallskip\small}{\par\medskip\hrule\end{minipage}\par\medskip}
\title{Is Information Current? Latent Kernels and Multistage Learning with Random Cut Forests}
\author{Sudipto Guha\thanks{Email:{\tt contactsudiptoguha@gmail.com}}}
\date{}
\begin{document}
\maketitle
\begin{abstract}
We study classification on a stream in which few observations are labeled.
Celebrated transductive methods answer a large batch of queries together. We
show that a streaming transducer, which answers each query on its own from a
retained sample, can come within a few points of them. A stream allows no
replay, so a solution cannot go back for what it has forgotten, and its worst
case matters. Laplace learning on a fixed kernel can collapse as unlabeled
observations accumulate, and a pairwise kernel cannot react when an observation
departs. We retain the nested boxes of a random cut forest instead. Each cut
acts on the box that the earlier cuts have left, and this multistage geometry
gives every pair of points its own sequence of scales. Kernels can then be
constructed ex post, and they go beyond pairwise kernels. We provide a general
harmonic learner that abstracts both Laplace and Poisson solvers, and a directed
flow of information that can improve bring-your-own learners. Experiments on
classical machine learning datasets support these claims.
\end{abstract}

\section{Introduction}\label{sec:intro}

High speed data streams present significant opportunities and challenges for many machine learning problems that
are well studied in the batch context. The cost of building a model is justified by repeated use, which is
natural in a streaming setting. However, algorithmic choices such as an 80--20 train--test split are not necessarily
meaningful there. First, there are unlikely to be that many labels. Second, a repeated insistence on 80--20 split trains on four examples for every one that it evaluates, which is plain expensive; and not repeating the training creates obvious issues for data streams. Finally, the goal of machine learning in a specific context does not end with a single problem: a typical
automated analysis does not ask for one inference but has several follow-ups, explanations and counterfactuals. These
questions often have similar, but not the same, learning setups, and maintaining five or six alternate models on a
stream leaves fewer resources for each of them.

The cost of labels has long been recognized in classical machine learning on static datasets, and powerful techniques
that provide excellent classification have been proposed. For example, \citet{calder2020poisson} analyze the difficulty
of harmonic learning at low label rates and prescribe sources in place of fixed values.
 However, Poisson learning in its
transductive form gives up the dense labeling but evaluates all queries together. This is not reasonable in streaming,
where queries typically need to be answered in the order of arrival, or at least in small batches, and that limits the
power of the transduction.

In this paper we show that small space streaming algorithms, which are often referred to as streaming transducers, can provide a happy alternative to query batching, and provide effective transductive learning over the stream arrival order. We can show that the accuracy of the streaming transducer is close to the batch transductive process at even a third of the sample complexity (and the same number of labeled observations). The exploration shows that the initial randomization of the labeling has a significant impact on the accuracy of the learning --- but a streaming algorithm does not have a 
natural notion of a do-over or evaluation across multiple runs. Multiple runs can be simulated, again, using parallel runs at the expense of resources that could have improved a single authoritative run. 
A central contribution is a general harmonic learning problem that abstracts both Laplace and Poisson solvers, and a
directed flow of information that improves weak learners (and sometimes even strong ones). As a consequence we can
``correct'' any bring-your-own classifier, or our own alternative, using the reservoir of sampled observations. With the
labels alone as the source, the variation across the choice of labeled examples is also smaller than for Poisson
learning on the same retained sample in most settings, mainly because the worst runs improve.

\paragraph{Many uses of one forest.}
Serving many questions from one state motivates a separation between the maintenance of information, the construction of a model and the use of that model in making a decision. This is not typical of many machine learning methods. We study this separation using random cut forests, which are also an excellent sketch of a data stream
\citep{guha2016rrcf,guha2019rcfblog}.
From the perspective of information, sufficiency under updates requires this agreement after
every common admissible continuation of the stream. Our separations
concern deterministic recoverability conditional on the state, including
the realized cuts. They require no probability law on the hidden labels.
On a fixed connected graph with known positive edge conductances,
edge currents and potential differences determine one another. The
distinction in the title arises when the graph can change or when a
decision uses an absolute reference for a potential.
A random cut forest maintains a sample and its recursive partitions
under insertion and deletion \citep{guha2016rrcf}. Following the
proposal of \citet{guha2019rcfblog} to reuse a sketch for multiple forms
of inference, we call a model \emph{latent} if it can be constructed
from the retained state without replaying the stream. A \emph{kernel
stream} is a sequence of kernels evaluated on these successive states.
The choice of model can be deferred, although its construction may
still require a solve.
\begin{enumerate}
\item \emph{Characterizing a single query.}
Section~\ref{sec:solver} separates failures of coverage, changes of
decision under pooling, and loss of discrimination during diffusion.
Section~\ref{sec:recovery} builds kernels on demand from the retained
hierarchy, which supplies both distance estimates and
population-dependent affinities. It shows why a deletion can distinguish
states that agree on every present electrical response.
Section~\ref{sec:separate} separates what the geometry contributes to a fit from what the labels do, identifies the
boundary information sufficient to change the model at a fixed state,
and certifies when further computation cannot change an answer.
\item \emph{Correcting simultaneous predictions.}
Section~\ref{sec:batch} uses the original predictions as boundary
values for a single optimization over the answers. We derive the
correction by combining the conductances supplied by the trees.
The resulting feature representation can leave the class of random
partition kernels. We bound the effect of the correction and show
what changes when revised predictions can in turn influence others.
\item \emph{Correcting any classifier from memory.}
Section~\ref{sec:walkcorrect} sends the answers of a classifier at the remembered observations along a directed walk
to a query. Section~\ref{sec:agree} finds that the classifiers then nearly agree.
\end{enumerate}

Section~\ref{sec:protocol} tests these distinctions using the same
representations and label sequences within each comparison. In particular,
a classifier trained independently of the forest allows us to measure
the contribution of the second use alone. We distinguish \emph{multiscale}
representations, which use several resolutions of the geometry, from
\emph{multistage} computations, in which an earlier result changes the
input to a later stage.

Information in a stream has a peculiar property. Its utility may become
apparent only after some of the observations that accompanied it have
been forgotten. Two populations can induce identical kernels, identical
potentials and identical currents under every assignment of labels, and
yet require opposite classifications after the deletion of the same
unlabeled observation (Section~\ref{sec:expiry}). The reason is a third
point. Under a fixed kernel of distance, the affinity of two points depends
on those two points alone, and no deletion elsewhere can change it. In a
random cut forest it depends on the nested boxes that hold both, and therefore
on who else is present. A complete description of the present electrical
network can thus be an insufficient summary of the past. Laplace and Poisson
learning differ in whether the labels hold voltages or inject currents, and both
are limits of ridge regression (Section~\ref{sec:limitsofridge}). Information is
neither: here the boxes hold it, where it changes no present answer and decides a
later one. Information is unlikely to be current, in both senses of the word.

The boxes are built in stages. A cut is drawn from the box that the earlier
cuts have left. The points on each side are enclosed again, and the next cut
is drawn from the smaller box. The geometry is therefore \emph{multistage} and
not only multiscale: an earlier result changes the input to a later stage. Two
points travel together through a nested sequence of boxes until a cut separates
them. This sequence belongs to the pair. It records every range at which the
two could have separated, and each box was shaped by the other points inside
it. A deletion can change several stages at once.

The geometry also has a direction. Two points share a box, but they need not
reach it in the same way. An isolated point can meet a whole cluster in the
first box above it, while a point of that cluster meets many others before it
meets the isolated one. To be near is thus not a mutual relation, and a
symmetric kernel, which gives the pair the same value from either side, cannot
say so. We use only a part of this asymmetry. In \code{RCFDirected} every
remembered point chooses its neighbors among those that its own boxes propose, and
its evidence walks to the points it chose (Section~\ref{sec:walkcorrect}).

A kernel of distance reduces all this to one number. For example, the Mondrian kernel
\citep{balog2016mondrian} also starts from nested cuts, but it stops every pair
at one common lifetime, and in expectation only the distance is left. We keep
the sequence and decide how to read it after the stream has passed. Read as a
whole, its ranges recover a chosen function of the $\ell_1$ distance, the
Laplace kernel among them, exactly in expectation
(Theorem~\ref{thm:commonranges}). Read at its last box, it gives an affinity
that depends on the population. The distance is thus one reading of the
geometry, and not the whole of it -- and with any updates to the points the definition 
of the surviving kernel depends on information outside of pairs.
Recovering the distance is a property of the cut and how the cuts are used, and not of trees in general. The
choice of cuts in random cut forests serves two further purposes. Up to fixed weights on the
coordinates, it is the only choice based on side lengths that deletion
preserves, and its boxes localize at a rate set by the affine dimension of the
data. Under a uniform choice of coordinate no bound in terms of the affine
dimension alone is possible
\citep[Proposition~1 and Section~2.3]{companion2026anisotropic}.

Keeping the trees has a further advantage, particularly for latent kernels.
One retained tree also relates the models that are built on it. We may fix the
labels, charge for disagreement with them, or replace them by currents. On a
given tree these are relaxations of one problem on the same boxes, and the
relations between them hold for that tree and not only on average
(Section~\ref{sec:limitsofridge}). Relations that are linear in the scores
survive averaging over the trees. Had each model drawn its own random sample,
they could be compared only on average. A decision is not linear, and
Example~\ref{ex:poolflip} shows that it can depend on whether the trees are
combined before or after the fit.

A complementary difficulty arises in the use of the information that has been
retained. An invertible transformation of the predictions of a classifier
preserves all their information and can still change its decisions. Successive
improvements in an energy objective can systematically reduce classification
accuracy. A correction must therefore state which predictions may serve as
evidence for another answer, and how far the predictions would move.
We begin with the failures that arise on any finite set, before any subsequent discussion.

\section{What can go wrong with a kernel?}\label{sec:solver}
Suppose a learner already has a measure of similarity. Is a missing
prediction caused by insufficient contact with labels, a poor choice of
how to combine them, or agreement with the wrong population? These
possibilities call for different remedies. We first separate them on
finite sets, independently of how similarities are maintained.

\subsection{Scores, covariances and electrical networks}
Let $R$ index $n$ reference observations. A nonempty subset $A$
of them carry labels and are called \emph{pins}. Write $U=R\setminus A$.
For $C$ classes the target matrix $Y_A$ has one indicator column per
class. A \emph{reader} maps the available observations and labels to
a score matrix $F$, with one column per class. The decision at a row
is the column of largest score, with a fixed rule for ties. Its
\emph{margin} is the difference between the two largest entries. In
binary examples we report the contrast between the two scores and
use targets $+1,-1$. A positive contrast selects the first class.

A \emph{passive} query reads a fit computed on $R$ alone. In a
\emph{participating} batch $Q$ the unlabeled queries enter the
inference problem as additional vertices. This is the form of
transduction studied here. Neither operation reveals a test label.
We write $\one_k$ for the vector of $k$ ones, suppressing $k$ when
clear, $M^\dagger$ for the Moore--Penrose inverse, and
$\|F\|_H^2=\tr(F^\top HF)$ for $H\succeq0$.

\paragraph{Covariance.}
A kernel assigns a symmetric positive semidefinite Gram matrix to
every finite list of observations. Subscripts select rows and columns.

For a positive semidefinite kernel $K$ with feature space $\mathcal H$,
ridge regression minimizes
\[
 \sum_{i\in A}\|f(x_i)-Y_i\|^2+\lambda\sum_c\|f_c\|_{\mathcal H}^2.
\]
For $\lambda>0$ the predictions at queries $Q$ are
$K_{QA}(K_{AA}+\lambda I)^{-1}Y_A$. Appending a query to $Q$
appends a row. An admitted observation can change both kernel blocks.

\paragraph{Conductance.}
A symmetric entrywise nonnegative affinity $W$ on $R$ specifies an electrical
network. Let $D=\operatorname{diag}(W\one)$ and $L=D-W$.
We assume connectivity and unit vertex masses unless stated otherwise.
For a vector of potentials $f$ the current on edge $ij$ is
$W_{ij}(f_i-f_j)$ and the net outward current is $(Lf)_i$. The
Dirichlet energy is $f^\top Lf/2$. A self-loop cancels from $L$.
We retain the diagonal of $W$ when
making copies of a vertex, since two different occurrences can
share a positive affinity. A nonnegative kernel can serve as $W$.
The choice of how to use its entries still determines the estimator.

\paragraph{Prescribed values and prescribed currents.}\label{sec:transduction}
\emph{Laplace learning} minimizes the Dirichlet energy
with $F_A=Y_A$. \emph{Poisson learning} minimizes
$\tr(F^\top LF)/2-\tr(S^\top F)$ with balanced sources $S$ and
a specified centering convention. We take
\[
 S_A=Y_A-\one_A\bar y^\top,\qquad
 \bar y^\top=|A|^{-1}\one_A^\top Y_A,\qquad S_U=0,
 \qquad F=L^\dagger S .
\]
Here $\one_A$ denotes a column of ones of length $|A|$. The readers on the
forest kernel use empirical centering, $\one^\top F=0$. Those on a graph of nearest
neighbors, \code{localPoisson} and the graph on all $70{,}000$ images, center by degree,
as \citet{calder2020poisson} do.

A harmonic reader prescribes $G_A=Y_A$ and $(LG)_U=0$.
Equivalently its value is the expected target of the first pin
visited by the walk $D^{-1}W$. Both descriptions solve the same
averaging equations with the same boundary. If the walk mixes
before hitting a pin, the starting location can matter very little.

A clamp fixes the label voltage \citep{zhu2003semisupervised}. The Poisson
reader fixes its current \citep{calder2020poisson}. The latter paper
centers by degree. On the forest kernel we subtract the ordinary mean of each
solution column. The two conventions differ by a constant for each class, which can
move a decision boundary. In both cases a passive query reads the weighted mean
of its neighbors and a joint query has its own row in the solve.

\citet{calder2020poisson} use a random-walk iteration with a
mixing-time stopping criterion. Their PoissonMBO extension adds
diffusion and thresholding with class-volume constraints. The
equations also admit direct solutions. Solver iterations for a fixed
right-hand side differ from learning stages that change it.

\subsection{Random cut forests}\label{sec:rcf}
The failures in this section arise on any finite set. The later sections
ask what a stream has to remember in order to choose among the remedies.
They use one data structure, and this subsection collects the facts
about it that are already known.

\paragraph{Construction.}
Let $\mathcal X$ be a finite set in $\mathbb R^d$ whose bounding box has side
lengths $w_1,\ldots,w_d$ and range $R=\sum_jw_j$. A \emph{random cut
tree} \citep{guha2016rrcf} picks coordinate $j$ with probability
$w_j/R$, cuts at a uniform point of that side, and recurses on the two
parts until each holds a single location. A cut therefore separates
$x$ from $z$ with probability $\|x-z\|_1/R$. The long sides of a box are
more likely to be cut. A \emph{random cut forest} is a collection of such trees with
independent cuts. We take $B$ trees on a common sample and condition on
the sample unless stated otherwise. Each leaf records the multiplicity
at its location and the histogram of revealed classes.

For a node $v$ with descendant occurrences $D_v$, its \emph{box} is
\[
 \mathcal B_v=\prod_{j=1}^d
 [\min_{i\in D_v}x_{ij},\ \max_{i\in D_v}x_{ij}].
\]
The routing region is the intersection of the half-spaces selected by
the cuts above $v$. It contains $\mathcal B_v$ and may extend beyond it.
A new point can therefore be routed through $v$ even if it lies outside
$\mathcal B_v$. This distinction matters for virtual insertion and for
evaluating a fixed kernel without changing the population.

\paragraph{Maintenance.}
An insertion samples a cut on the enlarged box at each visited node.
A cut separating the new point from the old box creates a parent
above that node. Otherwise insertion follows the stored comparison.
A duplicate increments the leaf multiplicity.
Deleting the last occurrence at a leaf suppresses its parent and
promotes its sibling. This maintains the random cut law
\citep{guha2016rrcf}. The two child boxes determine the updated
parent box by coordinatewise minima and maxima. A tree-pass over a
complete tree can reconstruct all boxes from the leaves. A query
restricted to a single route also needs the extrema of unvisited
siblings, either stored or reconstructed from their subtrees.

The resulting tree has the law of a tree built afresh on the surviving
sample. This is what permits forgetting. Suppose a rule chooses the
coordinate with probabilities that depend only on the side lengths,
positive wherever the side is, and then cuts uniformly. It has this
property under every deletion if and only if the probabilities are
proportional to $c_jw_j$ for constants $c_j>0$
\citep[Proposition~1]{companion2026anisotropic}.

\paragraph{Adaptation to affine structure.}
The cuts are parallel to the axes, yet the depth at which boxes become
local is controlled by the dimension of the data and not by the number of
coordinates. Suppose $\mathcal X$ lies in some affine subspace of dimension
$r\ge1$, with $\ell_1$ diameter $\Delta>0$, and put
\[
 \mathbb K_r(\eta)=\Big\lceil 4r\big\{2r\log(1+64r)+\log(1/\eta)\big\}\Big\rceil .
\]
With probability at least $1-\eta$, every vertex at depth
$\mathbb K_r(\eta)$ holds points of $\ell_1$ diameter at most $\Delta/2$.
Let $R_{xz}$ be the range of the smallest box containing two stored
points at distance $\delta=\|x-z\|_1>0$. Then
\begin{equation}\label{eq:affine}
 \delta\ \le\ R_{xz},\qquad
 \E R_{xz}\ \le\ a\,\delta,\qquad
 a=2\,\mathbb K_r(1/2)\big(1+\lceil\log_2(\Delta/\delta)\rceil\big)
\end{equation}
\citep[Theorem~2]{companion2026anisotropic}. The subspace need not be known, and
no rotation is estimated.

For a kernel this has an immediate consequence. The function $e^{-R/h}$ is
decreasing and convex in $R$, so \eqref{eq:affine} and Jensen's inequality give
\begin{equation}\label{eq:sandwich}
 e^{-a\delta/h}\ \le\ \E e^{-R_{xz}/h}\ \le\ e^{-\delta/h}.
\end{equation}
The range of a shared box yields a similarity that is trapped between two
distance kernels. Their bandwidths differ by the factor $a$, which depends
on $r$ and logarithmically on $\Delta/\delta$, and not on $d$. Where it falls between them depends on the other points of
the sample. Section~\ref{sec:recovery} is about using that dependence, and
about removing it.

\subsection{Coverage and the order of fitting}\label{sec:coverage}
A partition $\pi$ puts observations into disjoint cells. Its
co-membership matrix $K_\pi(i,j)=\mathbf 1\{\pi(i)=\pi(j)\}$ is a
Gram matrix of cell indicators. With this kernel, ridge gives a
query the sum of targets in its cell divided by the number of pins
in that cell plus $\lambda$. A cell containing no pin gives zero
in every column. We record an abstention when there is no support.
\emph{Coverage} is the fraction of queries answered. Accuracy counts
abstentions as errors. \emph{Discrimination} concerns differences in
the relative scores of classes across queries. A reader can answer
every query and assign them all one class.

Suppose each pin occupies a different cell. Then $K_{AA}=I$,
so $K_{AA}+\lambda I$ has condition number one. Coverage can still
be zero. The missing entries are in $K_{QA}$. No choice of ridge
penalty supplies them.

\paragraph{Pooling.}
Let $K_t$ be component kernels with positive weights $\alpha_t$
summing to one. For a fitting rule $\mathcal A$, the two orders
of computation give
\[
 \mathcal A\Big(\sum_t\alpha_t K_t\Big)
 \qquad\text{and}\qquad
 \sum_t\alpha_t\mathcal A(K_t).
\]
In ridge, the first shares coefficients on the pins across all
components. The second lets each fit account separately for
redundancy among the pins. This choice is independent of which
observations participate in the fit.

\begin{example}[A change of class under pooling]\label{ex:poolflip}
Take two pins $p,r$ with targets $+1,-1$ and a query $x$.
Use two unit-diagonal kernels with equal weights and $\lambda=1$.
\[
\begin{array}{c|ccc|c}
t&K_t(p,r)&K_t(x,p)&K_t(x,r)& f_t(x)\\ \hline
1&3/4&15/16&3/4&3/20\\
2&1/4&1/4&1/2&-1/7
\end{array}
\]
Both kernels are mixtures of three nested partitions. The smallest
affinity is the weight of the single cell containing all three points.
The excess of the largest affinity over the smallest is the weight
of the partition joining just the closest pair. The remaining weight
goes to the singleton partition. For either kernel the score is
\[
 f_t(x)=\frac{K_t(x,p)-K_t(x,r)}{2-K_t(p,r)} .
\]
The mean of the two scores is $1/280$. Substituting the mean
affinities gives $-1/48$. The two classifiers disagree even though
all affinities are positive and both fits are unique.
\end{example}
Appendix~\ref{app:agreement} bounds the change at a specified query
in terms of disagreement among the component fits.

\subsection{Participation and the choice of zero}\label{sec:participation}
Even on a fixed network, all edge currents together need not specify
a decision. The choice of the zero of potential matters. We first
isolate that effect, then show how changing the population can move
the zero as well as the currents.

\begin{example}[The same currents with opposite decisions]\label{ex:zero}
On five vertices ordered $p,r,x,y,o$, give the off-diagonal
conductances by the following matrix, in units of $1/128$.
\[
 128W=\begin{pmatrix}
 *&5&8&8&17\\
 5&*&9&9&2\\
 8&9&*&64&5\\
 8&9&64&*&5\\
 17&2&5&5&*
 \end{pmatrix}.
\]
The diagonal plays no role here. Clamp $p,r$ to $+1,-1$. By symmetry
the harmonic values $u=h_x=h_y$ and $v=h_o$ satisfy
$22u=-1+5v$ and $29v=15+10u$. Solving gives
\[
 h_x=23/294>0,\qquad h_x-\bar h=-13/210<0,\qquad
 \bar h=\one^\top h/5.
\]
Subtracting the mean changes no current. It changes the decision
at both $x$ and $y$. Indeed $Lh=c(e_p-e_r)$ for
$c=h^\top Lh/2>0$, so the empirical-mean Poisson field for unit
sources is $(h-\bar h\one)/c$. The sign changes before the positive
rescaling. Appendix~\ref{app:expiry} realizes this network geometrically.
\end{example}

\paragraph{Three effects of participation.}\label{sec:threechanges}
For the Poisson reader write $F=L^\dagger S$ on the references.
Adding queries can smooth their scores, change the historical field
and shift the zero of each class. The following formula separates
the three contributions.

Let $Q$ contain $m$ unlabeled queries. Write $B$ for the $n$ by $m$
cross affinities, $J$ for the affinities within $Q$, and put
\[
 D_Q=\operatorname{diag}(B^\top\one_n),\quad
 D_R=\operatorname{diag}(B\one_m),\quad
 L_Q=\operatorname{diag}(J\one_m)-J,\quad H=D_Q+L_Q .
\]
Assume every query has positive degree into $R$. With the reference
field held fixed, the passive scores are
$Y_0=PF$, where $P=D_Q^{-1}B^\top$. The joint problem is
\begin{equation}\label{eq:jointbatch}
 L_+ Z_*=
 \begin{pmatrix}L+D_R&-B\\-B^\top&H\end{pmatrix}
 \begin{pmatrix}Z_{*,R}\\ Z_{*,Q}\end{pmatrix}
 =\begin{pmatrix}S\\0\end{pmatrix},
 \qquad \one_{n+m}^\top Z_*=0 .
\end{equation}

\begin{proposition}[Effect of participation]\label{prop:participation}
Set $T=H^{-1}B^\top$, $C=D_R-BT$, $V=(L+C)^\dagger S$ and
$b^\top=\one_m^\top TV/(n+m)$. Then
\begin{equation}\label{eq:participation}
 Z_{*,Q}-Y_0
 =-H^{-1}L_QY_0-T(L+C)^\dagger C F-\one_m b^\top .
\end{equation}
\end{proposition}
\begin{proof}
Eliminating the queries gives $L+C$. For any scalar reference field
$x$, $x^\top Cx$ is the minimum over $y$ of
$\sum_{i,q} B_{iq}(x_i-y_q)^2+y^\top L_Q y$.
Thus $C$ is positive semidefinite and kills constants. Since
$T\one_n=\one_m$, the joint solution with zero mean on the old
rows is $(V,TV)$ in block notation. Subtract $b^\top$ on every row
to center the whole population. Finally $T-P=-H^{-1}L_QP$ and
$V-F=-(L+C)^\dagger C F$.
\end{proof}

The first term lets the queries smooth one another's passive
answers. The second lets them change the old field. Even a single
query with affinity column $w$ adds
$\operatorname{diag}(w)-ww^\top/(\one^\top w)$ to the reference
operator. It connects each pair of its neighbours. The third term
moves the zero of each class. A query attached to just one old
vertex can have only this last effect when it arrives alone.

\subsection{Replication, invariance and harmonic collapse}\label{sec:balance}
If every observation acquires the same number of unlabeled copies,
the relative frequencies of the observations are unchanged. Does
this preserve the decisions? We first give a more general condition
under which every Poisson decision survives.

\paragraph{Matched overlap.}
Suppose $W,B,J$ are the corresponding blocks of a common Gram
matrix with fixed features $\psi(x)$ and nonnegative affinities.
Assume some linear combination of the features is identically one
on both sets. A copy has the same feature vector as the original
but receives no label.

Let $\Phi_X$ stack the rows $\psi(x)^\top$ for
$X=R,Q$ and $\Phi$ stack both matrices. Define the degree into the
old sample for \emph{every} row, including queries, by
\[
 d(x)=\psi(x)^\top\Phi_R^\top\one_n,\qquad
 M_X=\sum_{x\in X}\frac{\psi(x)\psi(x)^\top}{d(x)} .
\]

The matrix $M_X$ measures how often coordinates are active together,
with weights inversely proportional to degree into the references.
For indicator features its off-diagonal entries measure overlaps.
Matching the frequency of each indicator alone can miss these
intersections.

\begin{theorem}[Invariance under matched overlap]\label{thm:balance}
Let $g=1+m/n$. If $M_Q=(g-1)M_R$, the empirically centered solution
of \eqref{eq:jointbatch} satisfies, for every centered source $S$,
\begin{equation}\label{eq:batchscale}
 Z_{*,Q}=g^{-2}PF,\qquad
 Z_{*,R}=g^{-1}F-(g-1)g^{-2}D^{-1}WF .
\end{equation}
Consequently the passive and joint decisions agree under a common
tie rule. In particular the result holds for $r$ copies of every
reference with $g=1+r$.
\end{theorem}
\begin{proof}
Put $u=\Phi_R^\top\one_n$. Since $M_Xu=\Phi_X^\top\one_{|X|}$,
the hypothesis makes the joint degree at $x$ equal to $g d(x)$.
Write $p(x)^\top=\psi(x)^\top\Phi_R^\top F/d(x)$, so that
$p_R=D^{-1}WF$ and $p_Q=PF$. The same hypothesis gives
\[
 \Phi_Q^\top p_Q-(g-1)\Phi_R^\top p_R
   =[M_Q-(g-1)M_R]\Phi_R^\top F=0 .
\]
Apply the linear combination representing the constant one to
obtain the corresponding identity for unweighted row sums.
The proposed $Z$ in \eqref{eq:batchscale} therefore has mean zero
and $\Phi^\top Z=\Phi_R^\top F/g$. On a query row the degree
times $Z$ equals $\psi(x)^\top\Phi^\top Z$. On an old row their
difference is $d(x)F_x-d(x)p(x)^\top=S_x$. This proves both block
equations and uniqueness proves the assertion.
\end{proof}

For one copy of each reference the scores are quartered. Even perfect
decision agreement need not preserve a confidence threshold.

\paragraph{Fixed labels under replication.}\label{sec:replicate}
Here the comparison requires only a symmetric nonnegative affinity
$W$ with connected graph and positive degrees. In the enlarged
population every occurrence of $i$ has affinity $W_{ij}$ to every
occurrence of $j$, including $j=i$. Keep each label exactly once.

\begin{theorem}[Replication separates currents from clamps]\label{thm:clampcopies}
Give every reference $g-1$ unlabeled copies, with
integer $g\ge2$. Write $d_i=D_{ii}$ and let
\[
 \pi^\top=\frac{\sum_{i\in A}d_iY_i}{\sum_{i\in A}d_i}.
\]
For fixed connected $W$ the harmonic score of every unlabeled
copy is $\pi^\top+O(1/g)$ uniformly as $g$ grows. If $\pi$ has
a unique largest class, eventually every copy receives that class.
The centered Poisson reader preserves every passive decision for
every $g$.
\end{theorem}
\begin{proof}
Group each original with its copies. Write $U_i$ for the mean of
the $g$ harmonic rows in group $i$ and $I_i$ for the current into
the graph at the original, zero for $i\notin A$. A row with value
$z$ in group $i$ carries current $g(d_i z-(WU)_i)$ because each
pair of groups has constant affinity. Thus every free copy reads
$V_i=(D^{-1}WU)_i$, and summing over each group gives
\[
 g^2 LU=I,\qquad \one^\top I=0,\qquad
 I_i=g d_i(Y_i-V_i)\quad(i\in A).
\]
The maximum principle bounds each coordinate by the extremes of the
labeled data. Hence $I=O(g)$ and, with $\bar u^\top=\one^\top U/n$,
\[
 U=\one\bar u^\top+g^{-2}L^\dagger I
   =\one\bar u^\top+O(1/g).
\]
The same estimate holds for $V$. Current conservation gives
$\sum_{i\in A} d_i V_i=\sum_{i\in A}d_iY_i$, so
$\bar u^\top=\pi^\top+O(1/g)$. For Poisson, the same group
calculation with prescribed current gives $g^2 LU=S$. Centering on
all occurrences gives $\one^\top U=0$, hence $U=F/g^2$ and every
free copy reads $D^{-1}WF/g^2$. This proves the assertion without a
feature assumption on $W$.
\end{proof}

With one pin per class and unequal reference degrees, the class of
the higher-degree pin dominates in the harmonic limit. Equal degrees
give a limiting tie. For the prescribed currents the score differences
also vanish, at order $g^{-2}$, yet their ordering is preserved for
every finite $g$. Vanishing variance alone therefore fails to
characterize collapse of the classification rule.

Appendix~\ref{sec:batchcertificate} bounds the effect of approximate
overlap matching. We next hold the population fixed and ask what
can be inferred from the accuracy of the energy minimization itself.

\subsection{Energy error and classification margins}\label{sec:deadline}
A small energy error controls a classification only relative to its
margin. Let $F_\infty$ denote the exact solution with the boundary fixed.
For any other field with the same boundary define

\[
 \Delta(F)=\tfrac12\{\|F\|_L^2-\|F_\infty\|_L^2\}
          =\tfrac12\|F-F_\infty\|_L^2 .
\]
At a free vertex $i$ let $m_i>0$ be the equilibrium margin and
$R_i=(L_{UU}^{-1})_{ii}$ its resistance to the grounded pins.

\begin{proposition}[Energy threshold for agreement]\label{cor:deadline}
If $\Delta(F)<m_i^2/(4R_i)$, the winner at $i$ agrees with
equilibrium. The bound is sharp for unrestricted real scores.
If $\Delta(F_k)\leq\rho^k\Delta(F_0)$ with $0<\rho<1$ and
$\Delta(F_0)>0$, an equilibrium mistake at $i$ must be repeated for
every
\[
 k>\frac{\log(4R_i\Delta(F_0)/m_i^2)}{\log(1/\rho)} .
\]
\end{proposition}
\begin{proof}
The two columns in a contrast have squared dual norm $2R_i$ for
evaluation of their difference. By Cauchy--Schwarz a change of winner requires $m_i\le\sqrt{2R_i}\sqrt{2\Delta(F)}$. Opposite multiples of $L_{UU}^{-1}e_i$
in the two closest columns attain a tie. Substitute the contraction
bound.
\end{proof}

A faster contraction shortens a positive deadline when the other
quantities are fixed. Changing the population can change all of
them. In particular a very small margin can make the last few
decisions expensive to settle even after most excess energy has
gone. No ordering of accuracies across arbitrary populations follows.

\subsection{A minority subtype under ridge and Poisson learning}\label{sec:minority}
How much evidence is enough to recognize a rare variant? Give each
test observation a labeled partner of the same class and make it
closer to that partner than to any other observation. We ask whether
using the rest of the population preserves this local distinction.

Partition twelve observations into six pairs,
ordered A1, A2, A3, B1, B2, B3. The first three pairs form branch A
and the last three branch B. Both members of each pair have the same
class. Their signs in the indicated order are $(+,-,-,-,+,+)$.
One member of each pair supplies a unit source of that sign, and the
other is withheld. The within-pair signal agrees with the target in all
six cases. The branch majority disagrees in A1 and B1.

Use the unit-diagonal kernel with off-diagonal entries
\[
 K_{ij}=\frac{1}{96}
 \begin{cases}
 79 & \text{within a pair},\\
 7 & \text{between pairs in the same branch},\\
 1 & \text{between branches}.
 \end{cases}
\]

This is a mixture of four co-membership matrices. The singleton,
pair, branch and population partitions have weights $17,72,6,1$
in units of $1/96$. We use $K$ as a covariance and also as a matrix
of conductances, with $L=\operatorname{diag}(K\one)-K$. The
\emph{Green kernel} $L^\dagger$ maps centered sources to the
empirically centered Poisson solution. It is positive semidefinite,
so it too can serve as a covariance.

\begin{theorem}[Recognition of a minority subtype]\label{thm:minority}
On the twelve observations above, ridge regression with covariance
$K$ classifies all six withheld observations correctly for every
$\lambda>0$. Equilibrium Poisson with conductances $K$ misclassifies
both minority observations and no others. With covariance $L^\dagger$,
ridge classifies both minorities correctly for $0<\lambda<43/4$,
ties at $43/4$ and misclassifies both for $\lambda>43/4$.
\end{theorem}
\begin{proof}
Order the six pins and the six withheld observations by their pairs.
Decompose the vector of pin signs as $y=c+d$, where $c$ repeats the
mean in each branch and $d$ is the deviation from that mean. At A1
these components are $-1/3,4/3$ and at A2 and A3 they are
$-1/3,-2/3$. Branch B reverses the signs.

For each covariance $T$, the pin block and the withheld-to-pin
block act diagonally on these two contrasts. Their multipliers are
\[
\begin{array}{c|cc|cc}
 &\multicolumn{2}{c|}{T_{AA}}&\multicolumn{2}{c}{T_{UA}}\\
 T&c&d&c&d\\ \hline
 K&107/96&89/96&90/96&72/96\\
 L^\dagger&17/4&5/4&15/4&3/4
\end{array}
\]
For the first row, sum the entries in a branch and subtract the
sum across branches for $c$, and subtract a within-branch
off-diagonal entry from the diagonal for $d$.
For the second row, the Laplacian eigenvalues for contrasts between
branches, between pairs in a branch and within a pair are
\[
 12/96=1/8,\quad (12+6\cdot6)/96=1/2,\quad
 (12+6\cdot6+2\cdot72)/96=2 .
\]
Indeed a cell of size $m$ with increment $a$ contributes $ma$ on
its mean-zero subspace and zero on constants in that cell.
A source on one member splits equally between its pair mean and
its within-pair contrast. The Green kernel multiplies the means by
$8$ or $2$, respectively, and the contrast by $1/2$. The contrast
enters with opposite signs at the pin and its partner. This gives
the second row.

The ridge score at the withheld member of A1 is therefore
\[
\begin{aligned}
 f^K_\lambda
 &=\tfrac13\left(\frac{288}{89+96\lambda}
              -\frac{90}{107+96\lambda}\right)>0,\\
 f^{L^\dagger}_\lambda
 &=\tfrac13\left(\frac{12}{5+4\lambda}
              -\frac{15}{17+4\lambda}\right)
 =\frac{43-4\lambda}{(5+4\lambda)(17+4\lambda)} .
\end{aligned}
\]
The Poisson field on the withheld rows is
$(L^\dagger)_{UA}y=(15c+3d)/4$. Its A1 value is $-1/4$, also the
limit of $\lambda f^{L^\dagger}_\lambda$. Both components are
negative at A2 and A3 for all three rules. Symmetry gives the
claims on branch B.
\end{proof}

The branch majority and the labeled partner supply conflicting
evidence at A1. The branch contributes $-5/4$ to the
Poisson score and the deviation within the branch contributes $+1$.
The local evidence survives in the field but loses the comparison.
No common threshold recovers both minorities, since the negative
example B1 scores higher than A1.

\paragraph{A change in the order of fitting across resolutions.}
Keep the same pairs, labels and branches. Let $a,b,c_0$ denote the
three off-diagonal affinities in decreasing order. The partition
weights are now $1-a,a-b,b-c_0,c_0$. Averaging the four separate
ridge fits and fitting the average covariance give, respectively,
\[
\begin{aligned}
 f_{\rm separate}
 &=\frac{a-b}{1+\lambda}-\frac{b-c_0}{3+\lambda},\\
 f_{\rm joint}
 &=\frac13\left(\frac{4(a-b)}{1-b+\lambda}
       -\frac{a+2b-3c_0}{1+2b-3c_0+\lambda}\right).
\end{aligned}
\]
At the withheld member of A1 the singleton has no label, the pair has
one positive label, the branch has net target $-1$ and the
population is balanced. The second follows from the same two
contrasts as in Theorem~\ref{thm:minority}. For this comparison
change the affinities to $(6,4,1)/16$ and set $\lambda=1$.
The two A1 scores are $1/64$ and $-1/259$. Both fits use all
resolutions with identical weights.

\paragraph{When does diffusion lose the subtype?}
Return to the original affinities $(79,7,1)/96$.

Consider two ways of spending another step on a Poisson problem.
The first reduces the energy with fixed sources. The second lets
the errors on labeled rows choose new sources. These are analytical
constructions. Section~\ref{sec:measured} measures a third iteration,
communication between clamped trees.

For the first, start at $U_0$ and at each step minimize
$\tr(U^\top LU)/2-\tr(U^\top S)+\|U-U_j\|_F^2/(2\delta)$.
The centered sources $S$ stay fixed. Take $\delta>0$. The previous iterate is feasible,
so the energy drops by at least the squared displacement divided by $2\delta$.
Write $R=(I+\delta L)^{-1}$. Stationarity gives
$U_{j+1}=R(U_j+\delta S)$. Summing successive displacements gives
\begin{equation}\label{eq:clock}
 {U_J=U_0+G_J(S-LU_0)},\qquad
 G_J=\delta\sum_{k=1}^J R^k,\qquad
 g_J(x)=\frac{1-(1+\delta x)^{-J}}x .
\end{equation}
Here $g_J(0)=J\delta$. Thus $G_J=g_J(L)$ is a positive semidefinite
kernel in the spectral calculus of \citet{smola2003kernels}.
One step uses $(L+\delta^{-1}I)^{-1}$. At fixed $\tau=J\delta$,
letting $\delta$ tend to zero gives $\int_0^\tau e^{-sL}\,ds$.
On a connected graph, letting the budget tend to infinity on the
centered subspace gives $L^\dagger$. The constant part of $U_0$ survives.
In particular the zero-anchor limit is empirical Poisson.

The iteration above holds the evidence fixed. Instead suppose a
label receives a wrong answer and can supply a different current
in the next round. Select $m$ pins by $P$, write
$C_m=I-\one\one^\top/m$ and start at $F_0=0$. Define
\begin{equation}\label{eq:residpoisson}
 E_j=C_m(Y-PF_j),\qquad F_{j+1}=F_j+\eta L^\dagger P^\top E_j .
\end{equation}
For $\eta>0$ the first answer is Poisson up to positive scale. This is squared
loss boosting on the Green kernel with the residuals centered on the
pins. Put $H=C_mPL^\dagger P^\top C_m$. Then $E_{j+1}=(I-\eta H)E_j$. Even when each nonzero mode
contracts, their relative contributions can change a classification.

PoissonMBO \citep[Algorithm~2]{calder2020poisson} initializes with a
Poisson field. It repeatedly diffuses with the original forcing and
projects to class assignments with a volume correction. Equation
\eqref{eq:residpoisson} recomputes the forcing from errors on measured
rows. Equation~\eqref{eq:clock} leaves it fixed and stops the diffusion.
All three can use the very same graph.

\begin{theorem}[Loss of a minority subtype along a decreasing energy sequence]\label{thm:twelve}
With zero initial field and $\delta=1$, the first fourteen steps of
\eqref{eq:clock} classify all six withheld observations correctly.
From step fifteen through equilibrium exactly four are correct.
No common threshold on the equilibrium field recovers all six.
Two residual stages in \eqref{eq:residpoisson} with $\eta=4/17$
recover all six.
\end{theorem}
\begin{proof}
Use the three contrasts of Theorem~\ref{thm:minority}, in the same order.

For a spectral filter $g(L)$ acting on the source, the withheld member of A1 has value
\[
 -\tfrac16 g(1/8)+\tfrac23 g(1/2)-\tfrac12 g(2).
\]
Indeed its branch mean source is $-1/6$, its pair mean is $1/2$
and its own source is zero. For A2 and A3 the coefficients are
$-1/6,-1/3,1/2$, giving a strictly negative value for strictly
decreasing $g$. Branch B reverses every sign. Substituting $g_J$
gives the A1 value
\begin{equation}\label{eq:twelvetime}
 m_J=-\tfrac14+\tfrac43\big[(8/9)^J-(2/3)^J\big]+\tfrac14(1/3)^J .
\end{equation}
For $J\ge4$ the bracket decreases since $3(3/4)^J<1$.
The first three values are positive. Direct substitution gives
$0.0017<m_{14}<0.0018$ and $-0.0252<m_{15}<-0.0251$.
Each nonstationary proximal step strictly decreases the energy
by the departure cost or more. At equilibrium A1 scores $-1/4$
and B1 scores $+1/4$, reversing the required order.

For the residual stages use the multipliers for $L^\dagger$ in
Theorem~\ref{thm:minority}. With $\eta=4/17$, stage one fits $c$
exactly at the pins and leaves residual $12d/17$.
At A1 the withheld score changes from $-1/17$ to $31/289$.
At A2 and A3 it changes from $-7/17$ to $-143/289$.
Symmetry finishes the proof.
\end{proof}

Appendix~\ref{app:twelve} realizes the original matrix both by a
distance kernel and by three random cut trees. Nothing in the
argument requires a particular source of the hierarchy.

The local evidence was sufficient throughout. Each extra step with
fixed sources improved the objective, and the fifteenth destroyed
two correct decisions. A different second step, using errors against
known labels, repaired both. A learner facing unlabeled queries
cannot observe those errors. This motivates two design choices.
Retain enough geometry to change the model without replaying the
stream. When correcting predictions, specify which scores may serve
as evidence and bound how far they can move an answer.

\section{Latent kernels}\label{sec:recovery}
Suppose the stream has passed, a query $x$ arrives, and the kernel has yet
to be chosen. The forest has kept a set of boxes, and they can be used in two ways.

A box can carry a weight. Any weights that grow towards the leaves turn the
boxes into a kernel, and one traversal of each tree applies it
(Section~\ref{sec:boxes}). One choice depends on the population. Another
recovers a function of distance exactly in expectation (Section~\ref{sec:laplace}).

A box can also be used without a weight. It then says only which
observations are worth a comparison, and the query is never compared with the whole
sample. Each of 25 trees supplies the smallest box on the route of $x$ that holds at least 32
remembered observations. Among the points of these boxes the ten nearest to $x$
in Euclidean distance are kept. A neighbor at distance $d$ receives the weight
$\exp(-4d^2/r^2)$ of \citet{calder2020poisson}, where $r$ is the distance from $x$ to
the tenth. An edge carries the sum of its two directions. Poisson learning runs on this
graph, and a query averages the potentials of its own ten neighbors with the same
weights. It is not a vertex and affects no other query. We call this reader
\code{localPoisson}. Section~\ref{sec:candidates} compares the two uses of the
same boxes. The graph of ten neighbors returns in Section~\ref{sec:walkcorrect},
where its two directions are kept apart.

Either way the kernel is built without replaying the stream. We call such a kernel
\emph{latent} in the maintained state. The construction combines the cuts of
\citet{guha2016rrcf} with the random partition kernels of
\citet{davies2014random}. The kernel alone is not enough to remember. In
Section~\ref{sec:expiry} two states with the same kernel require opposite decisions
after the same deletion.

\subsection{Retention and evaluation protocol}\label{sec:stream}
A streaming transducer maps an input and the present state to
an output and a new state. All readers must answer from the same
past. For observation $x_t\in\mathbb R^d$ write $z_t$ for a label
revealed after scoring, or $\bot$ if none is revealed. The protocol is
prequential \citep{gama2013evaluating},
\begin{equation}\label{eq:contract}
 \widehat y_{t,j}=g_j(S_{t-1},x_t),\qquad
 S_t=U(S_{t-1},x_t,z_t).
\end{equation}
An evaluator can know the correct label without putting it in
$S_t$. A batch read can use temporary state. Discarding that state
afterward leaves the next stream prediction untouched. The experiments
of Section~\ref{sec:protocol} score a holdout at the end of the stream.

Forgetting is part of the algorithm. Pin each of the $m_t$ revealed
occurrences and keep a uniform reservoir of size at most $s$ from
the others. An eviction deletes the occurrence from every tree.
At a shared location subtract just its contribution. The live
population has size $M_t=m_t+\min(s,t-m_t)$. Each binary tree has
at most $M_t$ leaves and fewer internal vertices. With all boxes
cached, $C$ class totals and a constant number of fields per node,
the forest uses $O(B(d+C)M_t)$ words.

If revelations continue at a fixed positive rate, pins alone can
consume linear space. A separate reservoir of $b$ labeled
occurrences, or a window over the last $b$ revelations, bounds live
mass by $s+b$. On expiry decrement the relevant histogram and
release the pin. Section~\ref{sec:protocol} uses between 10 and $6{,}000$ pins.
The experimental driver also keeps images for shuffling and reserves
arrays for a known horizon.

Age can enter the sampling policy. Once a sample is fixed, the
cut law uses its coordinate widths. In temporal label propagation
\citep{wagner2018temporal} the neighborhood itself can depend on
when records arrived. Recovering a response that uses historical
links may require storing contributions from expired observations.
Such a response need not be recoverable from the current sample.

\subsection{A kernel from weights on boxes}\label{sec:boxes}
Take the trees of Section~\ref{sec:rcf} at a fixed snapshot. A stream
pass processes the input sequence. A \emph{tree-pass}
traverses one retained tree in a specified order. Only the latter is
required to materialize additional models at a fixed snapshot.

\begin{procedure}{Algorithm 1. Single-query classification and stream update}
\textit{State.} Labeled pins, a reservoir, and $B$ cut trees on their
union. Each tree stores cut coordinates and thresholds, leaf
multiplicities and sufficient data to reconstruct the boxes.
\begin{enumerate}\setlength{\itemsep}{2pt}\setlength{\parskip}{0pt}
\item At state $S_{t-1}$ choose the reader. Form its coefficients or
reference field on the current population if no valid cached fit exists.
\item Route $x_t$ through each tree. For ridge, sum the weighted
coefficient totals of the visited nodes as in \eqref{eq:nested}.
For a passive graph prediction, accumulate the weighted field totals
and divide by the corresponding total affinity. Combine tree outputs
according to the chosen pooling rule. Return the maximizing class
or abstain if there is no support.
\item For a query alone, stop. For a stream observation reveal $z_t$
after scoring. Pin the observation if labeled. Otherwise apply the
reservoir policy to decide admission and any eviction.
\item Delete evicted occurrences and insert admitted ones in every
tree. On affected paths update multiplicities, extrema and label
totals. Invalidate derived fits whose inputs changed.
\end{enumerate}
\textit{Initialization.} Before any label is available the classifier
abstains. Only the update steps alter the persistent state.
\end{procedure}

The \emph{common path} of two points consists of the boxes visited
by both under the stored cut comparisons, from the root through
their lowest common ancestor. This definition also applies to
queries outside the sample.

Write $D_v$ for the occurrences under a vertex $v$, $Y_v$ for
the sum of assigned rows $y_i$ over $D_v$, and $R_v$ for the sum of the
coordinate widths of their box. The membership indicators of all
vertices form a feature map before any weights have been specified.
By \eqref{eq:affine} the affine dimension of the population controls how
quickly these boxes localize.

Give each vertex $v$ a nonnegative affinity $\phi_v$ increasing weakly
towards the leaves, with leaf value one and parent value zero above
the root. Put $a_v=\phi_v-\phi_{\parn(v)}$ and let $u_v$ indicate $D_v$.
The common ancestors of two leaves form a path, so
\begin{equation}\label{eq:nested}
 K_{ij}=\phi_{\lca(i,j)},\qquad
 K=\sum_v a_v u_vu_v^\top,\qquad
 \sum_i K(x,i)y_i=\sum_{v\text{ on the route of }x}a_vY_v .
\end{equation}
The outer products prove positive semidefiniteness. For a new query
use the position of its routed leaf. Interchanging the sums then gives
the last equality without materializing a kernel row. For ridge,
assign the fitted dual coefficients to labeled occurrences and zero
to the others. For diffusion, assign the current field values.

Routing matters.
If the tree has one stored point $z$, every query receives $K(x,z)=1$,
however far away it lies. A recovery theorem for two stored points
therefore needs a separate argument before it can apply to queries
outside the sample.

\paragraph{Weighting the shared path.}
For $\phi_v=e^{-R_v/h}$ the sum telescopes to the exponential
evaluated at the last shared box. Restricting the features to leaves
gives the co-membership kernel. The alternative
$\phi_v=(n-|D_v|)/(n-1)$ for $n>1$ distinct unit-mass leaves
measures scale in observations. Each choice is a kernel on any
points routed through the frozen cuts.

For the whole forest, concatenate the box features of its $B$ trees.
Each choice of increments gives a member of the same kernel family,
\begin{equation}\label{eq:forestmap}
 \psi_{bv}(x)=\sqrt{a_{bv}/B}\,\mathbf 1\{x\text{ visits }v\},
 \qquad K_{\mathcal F}(x,z)=\langle\psi(x),\psi(z)\rangle
 =\frac1B\sum_{b=1}^B\phi_{b,\lca_b(x,z)} .
\end{equation}
The last common box suffices for this inner product. Earlier boxes
record the ranges at which the pair could have separated. The recovery
formula in Section~\ref{sec:laplace} uses this additional information.

\paragraph{Which kernels does this produce?}
\citet[Algorithm~1]{davies2014random} sample a supervised tree
and a height in their random forest kernel. Two observations
are similar to the extent that the resulting partition puts them in
the same cell. In \eqref{eq:forestmap}, select a tree uniformly and
draw one threshold uniformly in $[0,1]$. On every path stop at the
first vertex whose affinity reaches that threshold. Two paths stop
together with probability $\phi_{\lca(i,j)}$ conditional on the tree.
Averaging over the trees gives exactly $K_{\mathcal F}$. The stopping
vertices can occur at different depths on different paths.

Thus the normalized ancestry kernel is itself a random partition
kernel. The distribution over partitions can be chosen after the
stream has passed. Proposition~\ref{prop:frontier} characterizes
the available kernels for fixed cuts.
The distinction between this construction and the subsequent use
of the kernel is substantive. For instance, on a connected graph
with at least two vertices, $L^\dagger$ is nonzero and has zero row
sums. It must have a negative entry. No co-membership probability
can equal that entry. Even when the starting kernel is a partition
kernel, the Gram matrices induced by a single correction and by
successive residual fits can violate the partition inequalities
(Proposition~\ref{prop:outside} and Example~\ref{ex:cycle}).

\paragraph{Replication and overlap in a forest.}
The features in \eqref{eq:forestmap} meet the constant-coordinate
condition of Theorem~\ref{thm:balance} whenever one tree has
positive root weight. Identical routes then give identical features
even for different inputs. Within a tree, the product of two box
indicators is the smaller indicator or zero. Across trees the product
measures a genuine intersection. Two populations may therefore
agree on every separate box count and disagree on the overlaps
in $M_X$.

\paragraph{Boxes as hyperedges.}
The box representation yields a sparse factorization. On unit-mass
occurrences a box $v$ of size $m_v$ with indicator $u_v$ and increment
$a_v$ contributes simultaneously to the covariance and to the
agreement energy. Include tree probabilities in $a_v$. Then
\begin{equation}\label{eq:hyper}
 L=\sum_v a_v(m_v\operatorname{diag}(u_v)-u_vu_v^\top),
 \qquad f^\top Lf=\sum_v a_vm_v\sum_{i\in D_v}(f_i-\bar f_v)^2 ,
\end{equation}
where $\bar f_v$ is the box mean. Expand the squares to verify both
identities. Each box is a hyperedge. Its quadratic energy equals that
of its clique expansion \citep{agarwal2006graphs}. The representation
matters computationally. Changing one observation in a large box can
change its relation to every member. A count and a sum suffice to apply
the entire box contribution. Summing up the tree and accumulating the
contributions down it applies $L$ in linear work per tree without
storing the cliques. Across trees the hyperedges overlap. A pooled
field can transmit evidence across those overlaps.

\paragraph{Coverage of a leaf kernel.}
With distinct pinned leaves, the missing-support example of
Section~\ref{sec:coverage} occurs whenever no tree routes the query to
a labeled leaf.

For scale, suppose each of $B$ trees independently routes a query
uniformly among $s+b$ leaves, $b$ of them labeled. The probability
of reaching a label is $1-(s/(s+b))^B$, asymptotic to $Bb/s$ for
fixed $b,B$ as $s$ grows. Actual routes need not be uniform or
independent. More generally, if the marginal chance in each tree
is at most $p$, coverage is at most $Bp$, even under dependence.
A positive root increment restores a connection to every pin, but
its contribution is constant across queries. Coverage and discrimination
must therefore be measured separately.

\paragraph{Population dependence at fixed distance.}
Consider the ordered points $1,2,3$ with targets $+1$ and $-1$ at
$1$ and $3$. For $\phi(R)=4^{-R}$ each pair of adjacent points
separates at range one or two with equal probability. Both expected
affinities to $2$ are $(1/4+1/16)/2=10/64$.
After inserting $0$, the first cut is uniform among the three gaps.
Conditioning on that cut gives the probabilities of separation at
ranges $(1,2,3)$ as $(1/3,1/3,1/3)$ for $(1,2)$ and $(1/2,1/6,1/3)$
for $(2,3)$. Hence
\[
 \E K(2,1)=7/64,\qquad \E K(2,3)=9/64 .
\]
Ridge regression on the mean kernel now assigns a negative score at
$2$. The distance kernel $4^{-|x-z|}$ gives $16/64$ for both pairs
in both populations. This difference persists in the infinite-forest
limit.

\subsection{Recovery of a distance kernel from common ranges}\label{sec:laplace}
For the pair $(1,2)$ in the three-point population, the sequence
of common ranges is $(2)$ or $(2,1)$ with equal probability. Consider
an estimator based only on that sequence, required to have expectation
$4^{-|x-z|}$ on every population. It must assign $1/16$ to $(2)$,
since the same sequence occurs with probability one for a population
of two points at distance two. Unbiasedness for the original pair
then requires the value $7/16$ on $(2,1)$. This is the value at zero
of the line interpolating $(2,1/16)$ and $(1,1/4)$. The next theorem
extends the interpolation argument to arbitrary common paths.

The distinction is in the expectation over fresh cuts on a fixed
population. A finite forest can fluctuate under either rule.
The recovery claim concerns pairs that participated in constructing
the tree. It need not hold for a new point routed to an old leaf.

Fix a finite set and a fresh random cut tree on its distinct locations.
The same arguments apply conditional on a retained set independent of
the cut randomization when the maintained tree has this law
\citep{guha2016rrcf}. At widths $w_j$ choose coordinate $j$ with
probability $c_jw_j/R$, $R=\sum_j c_jw_j$, $c_j>0$, and cut uniformly.
The conditional chance of separating a stored pair $x,z$ is
$\delta/R$, where $\delta=\sum_j c_j|x_j-z_j|$. This conditional
probability determines the interpolation weights.

\begin{theorem}[Recovery from the common ranges]\label{thm:commonranges}
A stored pair at distance $\delta>0$ sees
strictly decreasing positive ranges $r_0,\ldots,r_m$ from the root
through its separating vertex. For a fixed function $f$ on
$[0,\infty)$ with $f(0)=1$, there is a unique deterministic function
of this list alone whose expectation over the cuts is $f(\delta)$
for every choice of the sample. It is
\[
 A_f(r_0,\ldots,r_m)=P_m(0),\qquad
 \deg P_m\le m,\qquad P_m(r_i)=f(r_i)\quad(0\le i\le m).
\]
Give coincident pairs value one. For $f$ continuous at zero and
smooth on $(0,\infty)$, the resulting node values lie in $[0,1]$
and are nondecreasing down every tree if and only if
$(-1)^j f^{(j)}\ge0$ for every $j\ge0$ on $(0,\infty)$.
In that case each realized matrix is positive semidefinite.
\end{theorem}

The proof in Appendix~\ref{app:ranges} uses the conditional probability
of separation at each common range.
For $f(r)=e^{-tr}$ and fixed $t>0$, give each shared box an independent
waiting time $E_j$ of rate $r_j$. While the pair stays together the
separation rate is $r_j(\delta/r_j)=\delta$. Hence uniqueness gives
\[
 A_f(r_0,\ldots,r_m)=\Pr\left\{\sum_{j=0}^m E_j>t\mid T\right\},
 \qquad \E_T A_f=e^{-t\delta}.
\]
This integrates out the waiting times. For each fixed pair the law of
total variance gives $\operatorname{Var}(A_f)\le
e^{-t\delta}(1-e^{-t\delta})$. Conditioning can reduce Monte Carlo
variance without changing the kernel mean. The range affinity in
\citet{companion2026anisotropic} retains the last term alone, giving
$\Pr(E_m>t\mid T)=e^{-tr_m}$. Adding an ancestor above the old root
preserves this last quantity and increases the full survival probability
for distinct old pairs. Updating the cut structure along one path need
not keep all cached affinities current.

\paragraph{Bandwidth mixtures and population dependence.}
For the Laplace kernel, the Mondrian construction of
\citet{balog2016mondrian} uses the nested partitions of
\citet{roy2008mondrian}. One can insert observations online and
search efficiently over lifetimes. At a chosen global lifetime
$t$, expected co-membership is $e^{-t\delta}$ for
$\delta=\|x-y\|_1$. The hierarchy makes the search efficient.
The resulting kernel reads a single bandwidth. Even mixing
lifetimes \citep{oreilly2022stit} according to a population-dependent
law common to all pairs gives
\[
 K_S(x,y)=\int e^{-t\|x-y\|_1}\,d\mu_S(t).
\]
This equality forces a tie in the four-point construction above.
The range kernel distinguishes the two pairs. The distinction is a
property of the functional applied to the partition process. A single
process can support several such functionals.

There are also multiscale forest kernels. For example,
\citet{zafari2020multiscale} average kernels at several tree depths.
Here we retain the geometry that determines \emph{which} scale
belongs to a particular pair. Under a fixed distance kernel,
deletion restricts the Gram matrix to its surviving rows and
columns. Under a range read, the surviving points can share a
smaller box. Section~\ref{sec:expiry} shows why the distinction
matters even at a fixed bandwidth.
\citet{dickens2020interpretable} combine Mondrian trees
\citep{roy2008mondrian,lakshminarayanan2014mondrian} with the
deletion mechanism of robust random cut forests
\citep{guha2016rrcf} to revisit streaming anomaly detection.

\subsection{A deletion example}\label{sec:expiry}
Which information can a streaming algorithm discard once it has
computed the current kernel? A deletion can change a surviving pair's
affinity without changing either endpoint. Appendix~\ref{app:expiry} works through a
snapshot of five points in which the expiry of an unlabeled one reverses two of three decisions. The following pair of
states shows that such a change cannot in
general be inferred from the current affinities, even with
access to the hierarchy and its scalar ranges.

\begin{proposition}[Electrical indistinguishability before deletion]\label{thm:revelation}
There are two populations on five vertices with the same cut
comparisons, node memberships and scalar ranges in two trees. For
every strictly decreasing positive range affinity with value one at
zero, the mean kernels coincide. Hence every common assignment of
boundary values or balanced currents gives identical potentials
under the same gauge and identical edge currents. The coordinates
of the two labeled vertices $p,r$, the query $x$ and the departing
vertex $o$ also agree.

After deletion of $o$, with targets $+1,-1$ at $p,r$, the two
populations give opposite signs at $x$ under each of kernel ridge
for every positive penalty, harmonic extension and empirically
centered Poisson learning.
\end{proposition}
\begin{proof}
Give two points a similarity that depends only on the range of their smallest shared box, the sum of its side lengths, and
average over two trees. In the first tree separate $r$, then
$\{p,o\}$ from $\{x,y\}$. In the second separate $o$, then $p$,
then $r$. Finish by separating the remaining pairs. On deletion suppress the parent of the
departing leaf and update the surviving ranges. Consider two populations indexed by $t\in\{0,2\}$. Their coordinates are
\[
 p=(0,0,2),\quad r=(4,2,2),\quad o=(0,3,2),\quad
 x=(2,0,0),\quad y=(3,t,2-t).
\]
In tree one cut the first coordinate at $3.5$ and then $1$.
In tree two isolate $o$ by cutting the second coordinate at $2.5$,
then cut the first at $1$ and $3.5$. Split $x,y$ at first coordinate
$2.5$ and $p,o$ at second coordinate $1$. Small open intervals about
these cuts work in both populations and have positive probability.
The internal ranges on tree one are $9,8,3,3$ and on tree two
$9,8,6,3$. Thus the old Gram matrices coincide.

Delete $o$. For $z=x,y$, the two ranges shared with $p$ are now
$(5+t,8)$ and those with $r$ are $(8,6)$. For affinity $\phi$,
\[
  2(K(z,p)-K(z,r))=\phi(5+t)-\phi(6).
\]

Equality of the initial Gram matrices gives equality of the initial
Laplacians, and hence of the associated response operators. After
deletion write $a=K(x,p)=K(y,p)$ and $b=K(x,r)=K(y,r)$.
With targets $+1,-1$ and unit diagonal the ridge score at $x$ is $(a-b)/(1+\lambda-K(p,r))$, and its
denominator is positive for every $\lambda>0$. The difference $a-b$ changes sign with $t$, which proves the ridge
assertion. For the harmonic field,
symmetry of the two free vertices gives
\[
 h_x=h_y=\frac{a-b}{a+b}.
\]
The empirical mean over the four survivors is $\bar h=h_x/2$.
The net current of $h$ is $c(e_p-e_r)$ for
$c=h^\top Lh/2>0$. Thus for unit injected current the centered
Poisson potential is $(h-\bar h\one)/c$, with value $h_x/(2c)$
at $x$. All three decisions reverse.
\end{proof}

The two states differ in which surviving point supplies the next
coordinate extreme. Access to every present electrical response cannot
recover that missing information.
For a fixed pairwise kernel the surviving matrix is always
$K_{S\setminus D}=K_S[S\setminus D,S\setminus D]$. A reader of
such a kernel can lose paths through deleted vertices. The forest can
also change an edge between two survivors. Remembering the live points
lets us reconstruct the changed ranges.

Appendix~\ref{sec:limits} describes the restriction imposed by fixed
partitions and shows why decision equivalence can require less
information than kernel equality.

\section{Separating geometry from labels}\label{sec:separate}
Section~\ref{sec:recovery} went from the retained geometry to a kernel. This section takes a fit apart again. What in it comes
from the geometry, and what from the labels? The question is raised by Theorem~\ref{thm:minority}, where
one matrix gave opposite answers.

The answer has the form of an operator applied to a source. Section~\ref{sec:trace} reduces a
fit to the labeled points and finds the part that is the same in every role of the matrix. Section~\ref{sec:kernelcurrent} writes ridge
regression, Poisson learning and kernel means as one formula, in which ridge alone lets the
labeled points set both the source and the penalty. Section~\ref{sec:limitsofridge} obtains Poisson learning and
clamped labels as two limits of ridge on a graph. Section~\ref{sec:certificate} then asks when an answer
is settled.

\subsection{One matrix in two roles}\label{sec:trace}\label{sec:currents}
The deletion example says what to keep between queries. Now fix the state
and the kernel, and ask what a fit needs. In
Theorem~\ref{thm:minority} one matrix led to opposite decisions because it
was used in two different roles. The reduction below separates what the
unlabeled population contributes, which is the same in every role, from
the way labels enter the optimization, which is not.

Freeze the population at the time of a query. Let $A$ index $b$
distinct labeled vertices, called pins, and let $U$ index the
remaining vertices. Order $A$ first. For a symmetric precision
$Q\succeq0$ with $Q_{UU}\succ0$, put
\begin{equation}\label{eq:boundary}
 H=\begin{pmatrix} I_b\\ -Q_{UU}^{-1}Q_{UA}\end{pmatrix},
 \qquad B=H^\top QH=Q_{AA}-Q_{AU}Q_{UU}^{-1}Q_{UA}.
\end{equation}
Given values $V$ on the pins, $HV$ is the least energy extension.
Its energy is $\tr(V^\top BV)/2$. Indeed $QH=(B,0)^\top$ in block
notation, so adding any field zero on $A$ adds just its own
energy. For an electrical network, $B$ is the response at the
terminals, also called the Kron reduction \citep{dorfler2013kron}.
It measures how much current is required to sustain a given voltage.
This is the boundary form of Theorem~\ref{thm:agreement}.

For an invertible covariance $K$ take $Q=K^{-1}$. Then
$H=K_{:A}K_{AA}^{-1}$ and $B=K_{AA}^{-1}$. Thus
\begin{equation}\label{eq:boundaryridge}
 K_{:A}(K_{AA}+\lambda I)^{-1}Y
       =H(I+\lambda B)^{-1}Y.
\end{equation}
For a connected graph take $Q=L$. Fixing values gives $HY$.
Charging for disagreement with $Y$ instead gives the right side of
\eqref{eq:boundaryridge}, now with the electrical $H,B$. In
particular, the same nonnegative affinity $K\succeq0$ can be used as a covariance or as
conductances with $L=\operatorname{diag}(K\one)-K$. The two precisions
need not agree. For singular forest covariances the usual regularized
Gram solve still applies, as does Theorem~\ref{thm:boostkernel}.
Equation~\eqref{eq:boundary} with $Q=K^{-1}$ requires invertibility.

Let $J=I_n-\one_n\one_n^\top/n$ center the population, and interpret
a centered boundary source $S_A$ on all vertices by setting $S_U=0$. For $Q=L$,
\begin{equation}\label{eq:recovercurrent}
 {\quad L^\dagger S=JHB^\dagger S_A
       =\lim_{\lambda\to\infty}\lambda JH(I+\lambda B)^{-1}S_A .\quad}
\end{equation}
Indeed $LH$ has boundary block $B$ and zero interior block.
The nullspace of $B$ consists of constants, so multiplying by
$B^\dagger S_A$ supplies exactly the prescribed currents. Centering
fixes the additive constants. Diagonalizing $B$ on $\one_b^\perp$
gives the limit. Both centering and rescaling matter. Applying a large
penalty to uncentered class targets can leave a dominant constant.

\paragraph{Sufficient statistics for a change of boundary data.}
For one pin per class, order the classes by their pins. Then $Y=I_b$,
so the ordinary harmonic score matrix is $H$. Its unrounded columns
and products with $L$ suffice to form $H^\top LH$. With ten classes,
the remaining solve has dimension nine on the contrast space. This
reduction is available even if the same class maximizes every
unlabeled row of $H$. Storing only the maximizers discards the coordinates required by
\eqref{eq:recovercurrent}. For a passive query, the original stochastic
row acts on the centered reference field. A participating query has
its own row in the joint system. In either case the identity concerns
the graph on which $H$ was computed.

For two pins,
Example~\ref{ex:zero} is the one-dimensional instance of this
reduction. The electrical response determines the positive scale of
the contrast. The choice of zero determines which side of the
decision boundary a query occupies.

\paragraph{Multiple labels within a class.}
For a boundary containing $b$ labeled vertices, the exact matrix $H$
has $b$ columns. If we store only a sum of columns per class, the
resulting matrix need not determine the current at individual pins.
The approximation in Appendix~\ref{sec:stages} allows both the accuracy of the extension and
the number of retained columns to vary.

\subsection{An operator from the geometry and a source from the labels}\label{sec:kernelcurrent}
For a fixed forest and labeled set $A$, kernel ridge regression
evaluates an arbitrary query batch $B$ by the matrix product

\[
 G_B=K_{BA}(K_{AA}+\lambda I)^{-1}Y_A,\qquad \lambda>0.
\]
Appending a query appends a row to $G_B$ while preserving every
previous prediction. An observation admitted to the stream can change
both kernel blocks. The issue under scarce supervision is the dual role
of the labeled sample. It determines the directions receiving label
signal and the empirical quadratic penalty on those directions. A source
formulation allows the unlabeled population to determine the latter.

\paragraph{Quadratic penalties on the historical population.}
Let $\Phi$ evaluate feature coefficients on the retained population,
$K=\Phi\Phi^\top$, and $D_A$ be the diagonal indicator of the pins.
Write $Y$ with zeros off $A$. Expanding squared loss in ridge gives,
up to a constant, a quadratic cost with matrix $D_A$ on the values
and a linear term supplied by $Y$. We can keep the kernel, replace
$Y$ by the centered current $S$ of Section~\ref{sec:transduction},
and choose a different cost on the values. The construction combines
the two penalties of manifold regularization \citep{belkin2006manifold}
with the source prescription of \citet{calder2020poisson}.

\begin{proposition}[A kernel for prescribed currents]\label{prop:kernelcurrent}
Let $Q\succeq0$ be a cost on the retained rows, $T$ a source matrix,
and $\lambda>0$. The unique minimizer in feature coefficients $U$ of
\[
 \frac{\lambda}{2}\|U\|^2+
 \frac12\tr((\Phi U)^\top Q\,\Phi U)-\langle T,\Phi U\rangle_F
\]
has values $F=K_Q T$ and a passive read at $x$ given by
\begin{align*}
 K_Q&=K^{1/2}(\lambda I+K^{1/2}QK^{1/2})^{-1}K^{1/2},\\
 f(x)&=K_{xR}(\lambda I+QK)^{-1}T .
\end{align*}
These formulas include singular $K$. Ordinary ridge uses $(Q,T)=(D_A,Y)$.
With $(Q,T)=(\eta L,S)$, $\eta>0$, the field tends as $\lambda\downarrow0$
to the minimum feature-norm solution of the graph energy problem
restricted to $\operatorname{range}K$. It solves $\eta LF=S$ exactly
in this limit if and only if this range contains a solution.
\end{proposition}
\begin{proof}
The normal equation is
$(\lambda I+\Phi^\top Q\Phi)U=\Phi^\top T$.
Moving $\Phi^\top$ across the inverse gives
$U=\Phi^\top(\lambda I+QK)^{-1}T$. Multiplying by $\Phi$ and moving
$K^{1/2}$ across gives the symmetric expression. The inverses exist
since $\lambda>0$ and the nonzero eigenvalues of $QK$ are those of
$K^{1/2}QK^{1/2}$. For graph energy, any null direction of
$\Phi^\top L\Phi$ evaluates to a constant on the connected graph.
Its inner product with the centered source vanishes. Diagonalization
therefore gives the minimum-norm limit, with zero coefficient on
the null directions. An attainable unrestricted minimizer solves
the restricted problem, and any other minimizer differs only by
constant columns in its values.
\end{proof}

\paragraph{Limiting operators.}
For invertible $K$ the graph equation is
$(\lambda K^{-1}+\eta L)F=S$. Its small-$\lambda$ limit selects
$\one^\top K^{-1}F=0$, obtained by summing the equation over rows.
This need not be empirical centering. Subtract the empirical mean
to recover $L^\dagger S/\eta$ in that convention. A leaf kernel
that identifies two pins cannot realize a required difference between
their values. Conversely, at $\eta=0$ we get $KS/\lambda$.
For two classes this is proportional, column by column up to sign,
to the difference of their kernel means \citep{gretton2012kernel}.
The labeled Gram inverse of ordinary ridge has disappeared.

With centered linear features, $Q=I/n$ and $T=S/|A|$, the same rule
applies the inverse regularized population covariance to a class
contrast. It uses total covariance. A discriminant rule using
within-class covariance generally gives a different answer.
All these choices can be made on history alone. We use the formula to explain the readers and do not
evaluate its general case. No experiment below fits the graph-regularized source model.

\subsection{Ridge, Poisson and clamps as limits}\label{sec:limitsofridge}
On the graph the three rules of Section~\ref{sec:transduction} are settings of one. Take $Q=L$ in \eqref{eq:boundary}, start from zero and fit a ridge
regression with penalty $\lambda$ to the residual on the pins, $j$ times. With $T=(I+\lambda B)^{-1}$ the field after $j$ rounds is
\[
 F_j=H\big(I-(I-T)^j\big)Y ,
\]
and $j=1$ is ridge itself, \eqref{eq:boundaryridge}.

\begin{corollary}[Two limits of ridge]\label{cor:twolimits}
Let $S_A=Y-\one_b\bar y^\top$ with $\bar y^\top=\one_b^\top Y/b$. Then
\[
 \lim_{\lambda\to\infty,\ j/\lambda\to0}\frac{\lambda}{j}\,JF_j=L^\dagger S,
 \qquad
 \lim_{j\to\infty}F_j=HY\quad(\lambda\ \text{fixed}).
\]
The first is the Poisson field, the second the clamped one.
\end{corollary}
\begin{proof}
In an eigenbasis of $B$ the round $j$ multiplies the direction of eigenvalue $s$ by
$g(s)=1-\big(\lambda s/(1+\lambda s)\big)^j$. At fixed $\lambda$ it tends to one, which gives the second limit. For $s>0$ and $j/\lambda\to0$,
$(\lambda/j)g(s)\to1/s$. The null direction $\one_b$ carries the mean $\bar y$, extends to $\one_n$ and is
removed by $J$. Hence $(\lambda/j)JF_j\to JHB^\dagger S_A$, and \eqref{eq:recovercurrent} identifies the limit.
\end{proof}

A few strongly penalized rounds, centered and rescaled, recover prescribed currents.
Enough rounds at any fixed penalty recover the clamped
field. The five vertices of Example~\ref{ex:zero} give opposite answers in the two limits.
The distinction uses graph energy. Ordinary ridge on the box covariance
has a different precision.

\paragraph{How few columns does the source need?}
The boundary has one column for each label. A fit can keep one column for each class instead. It then gives every group of labels the
right total and may give single labels too much or too little. The residual within a group shows this,
prices it, and says which group to split first. Appendix~\ref{sec:stages} proves that the error in the training objective falls with
every refinement of the extension, for ridge and for currents alike, and
Appendix~\ref{sec:newcoordinate} bounds what a split saves. These are statements about the objective. Theorem~\ref{thm:twelve} is a
reminder that accuracy need not follow. The rules that take one source for each class, among them the walk of
Section~\ref{sec:walkcorrect}, need no grouping.

\subsection{When an answer is settled}\label{sec:certificate}
An answer can be uncertain because the solve is not finished, or because it hangs on one label. Both can be decided for
each answer.

\paragraph{More computation cannot change it.}
When may a solver stop? A small residual does not say, since the smallest
margin decides. The forest answers this for its own kernel in
\eqref{eq:forestcertificate}, because the Laplacian of each tree has an
exact inverse. The same argument applies to a graph built by any other
method. It needs one spanning tree of that graph.

\begin{proposition}[A tree certifies a decision]\label{prop:treecertificate}
Let $L$ be the Laplacian of a connected graph with positive conductances
and $L_{\mathcal T}$ that of a spanning tree $\mathcal T$ with the same
conductances $c_e$. Fix a balanced source $S$ and weights $\pi\ge0$ of sum
one, and let $G_*$ solve $LG_*=S$ with $\pi^\top G_*=0$. Let $F$ be any field
with $\pi^\top F=0$ and put $R=S-LF$. Root $\mathcal T$, and for an edge $e$
let $D_e$ be the vertices below it. For a vertex $i$ and classes $c,c'$ put
\[
 \rho_i=\sum_{e\in\mathcal T}\frac{(\mathbf 1\{i\in D_e\}-\pi(D_e))^2}{c_e},
 \qquad
 q_{cc'}=\sum_{e\in\mathcal T}\frac1{c_e}
 \Big(\sum_{j\in D_e}(R_{jc}-R_{jc'})\Big)^2 .
\]
If $F_{ic}-F_{ic'}>\sqrt{\rho_iq_{cc'}}$ for every $c'\ne c$, then $c$ is the
unique winner at $i$ in the exact solution $G_*$.
\end{proposition}
\begin{proof}
The difference $L-L_{\mathcal T}$ is the Laplacian of the remaining edges,
hence positive semidefinite. Both matrices are positive definite on
$\one^\perp$, so $L^\dagger\preceq L_{\mathcal T}^\dagger$ there. Put
$z_i=e_i-\pi$ and $r=R_{\cdot c}-R_{\cdot c'}$, both orthogonal to $\one$.
Since $L(G_*-F)=R$ and $\pi^\top(G_*-F)=0$, the contrast of $G_*-F$ at $i$ is
$z_i^\top L^\dagger r$. By Cauchy--Schwarz its square is at most
$(z_i^\top L_{\mathcal T}^\dagger z_i)(r^\top L_{\mathcal T}^\dagger r)$. A balanced source
$x$ sends the flow $x(D_e)$ through edge $e$ of a tree, which gives
$x^\top L_{\mathcal T}^\dagger x=\sum_e x(D_e)^2/c_e$. The two sums are $\rho_i$ and
$q_{cc'}$.
\end{proof}

One upward and one downward pass over $\mathcal T$ compute every $\rho_i$, and one
upward pass computes all $q_{cc'}$. The two flows are subtracted before they are squared. With
the squares expanded, two nearly equal columns can cancel and give the bound zero. Neither uses the unknown solution. The
choice $\pi=\one/n$ is the convention of the readers on the forest kernel, and $\pi$
proportional to degree is that of \citet{calder2020poisson} and of our readers on
nearest neighbors. The certificate concerns
the specified model. It says that further computation cannot change the
answer, and nothing about whether the answer is right. The implementation computes the
residual in double precision and does not bound the rounding of that computation.

\paragraph{No single label can change it.}\label{sec:onelabel}
With the geometry in the operator, each label acts on its own. Poisson
learning is linear in its labels. Let $A$ hold $m\ge2$ labeled vertices with
target rows $y_a\ge0$ of sum one, and put $n_c=\sum_ay_{ac}$. Let $g_{ia}$ be the
potential at $i$ of a unit current entering at $a$ and leaving evenly, the entry
$(i,a)$ of $L^\dagger$, and write
\[
 s_{ic}=\sum_{a\in A}g_{ia}y_{ac},\qquad s_i=\sum_{a\in A}g_{ia},
 \qquad F_{ic}=s_{ic}-s_i\,\frac{n_c}{m}.
\]

\begin{proposition}[One solve for every altered label]\label{prop:onelabel}
\emph{(i)} Without the label at $a$ the exact scores are
\[
 F^{-a}_{ic}=s_{ic}-g_{ia}y_{ac}-(s_i-g_{ia})\,\frac{n_c-y_{ac}}{m-1}.
\]
\emph{(ii)} If the label at $a$ is replaced by class $b$ they are
\[
 F^{a\to b}_{ic}=s_{ic}+g_{ia}\big(\mathbf 1\{c=b\}-y_{ac}\big)
 -s_i\,\frac{n_c-y_{ac}+\mathbf 1\{c=b\}}{m}.
\]
\emph{(iii)} Let the columns $g_{\cdot a}$ be computed inexactly, with residuals
$R_{\cdot a}$, and let $\rho_i$ and $q_{aa'}$ be as in
Proposition~\ref{prop:treecertificate}, the columns now indexed by $A$. In either
altered problem, with class counts $n'_c$, the error of the contrast of $c$ and $c'$
at $i$ is at most
\[
 (n'_c+n'_{c'})\,\Big(\rho_i\max_{a,a'\in A}q_{aa'}\Big)^{1/2}.
\]
\end{proposition}
\begin{proof}
Removing or replacing a label changes the source and leaves $L$ alone. Substitute the
altered rows and their mean into $F=L^\dagger S$. For (iii), let $y'$ be the altered
rows, on $m'$ labels. The contrast is $\sum_a\alpha_ag_{ia}$ with
$\alpha_a=(y'_{ac}-y'_{ac'})-(n'_c-n'_{c'})/m'$, and $\sum_a\alpha_a=0$. Such a vector
is a combination of differences $e_a-e_{a'}$ with nonnegative weights of sum
$\|\alpha\|_1/2$. The source of each difference is balanced, so
Proposition~\ref{prop:treecertificate} bounds its error at $i$ by
$(\rho_iq_{aa'})^{1/2}$. Finally
$\|\alpha\|_1\le\sum_a|y'_{ac}-y'_{ac'}|+|n'_c-n'_{c'}|\le2(n'_c+n'_{c'})$.
\end{proof}

The cost is one solve with a column for each label in place of one for each
class. Every altered problem is then a sum over the classes at each query. A query
that is not a vertex averages the columns, and the $\rho_i^{1/2}$, of the vertices
through which it is read.

We say that an answer \emph{holds without any one label} if its class wins in
$F^{-a}$ for every $a$, and that it \emph{holds under any one error} if it wins in
$F^{a\to b}$ for every $a$ and $b$. Both are properties of one answer in one run. Neither
uses a true label, a second draw or a probability model. Part (iii) makes each verdict
a proof about the exact solution. Proposition~\ref{prop:treecertificate}
says that more computation cannot change an answer. These two say what else cannot.
They do not say that the answer is right.

If a class has a single label, no answer in that class holds without it. The scores of
a class without labels vanish, and those of the others sum to zero, so one of the others
wins unless all scores vanish. With one label per class the question therefore has the
same reply for every query. Two labels are the least for which it separates answers.

Part (i) also ranks the labels. The number of answers that change without the label at
$a$ is the effect of $a$ on the batch, and it can be read before any test label is known.
It is the counterpart, for labels, of the displacement by which a random cut forest scores
an observation \citep{guha2016rrcf}. There the observation leaves the geometry. Here the
geometry keeps the observation and loses what was said about it.

Few labels are known to leave label propagation open to deliberate errors
\citep{liu2019poisoning}. For graph neural networks, exact certificates against
relabeling have been obtained by integer programming \citep{sabanayagam2025exact}.
Proposition~\ref{prop:onelabel} concerns a single label and a linear method, where one
solve suffices.

\paragraph{What the next section keeps.}
In this section a source has been a matrix of labels, and the operators have been symmetric. The next section gives up both. It keeps
the form, an operator from the geometry applied to a source. The source becomes the answers of a classifier,
and the operator becomes a walk along arrows. Part (iii) of Proposition~\ref{prop:directed} is the way back.

\section{Correcting any classifier}\label{sec:batch}
Once a fit is an operator applied to a source, the source need not be labels. It can be the answers of any classifier. This
section ends with \code{RCFDirected}, which takes a classifier and returns one. It sends the answers of the classifier at the
remembered observations along a directed walk to the query. In Section~\ref{sec:agree} eleven of thirteen classifiers that were
$17$ to $30$ points apart with 100 labels per class come within $0.5$ to $3.4$ points of one another after a walk of ten steps on average.

We build up to it. A correction has to say who may correct an answer, how far an answer may travel, and what the
computation needs.
\begin{enumerate}\setlength{\itemsep}{2pt}\setlength{\parskip}{0pt}
\item \emph{The exchange} (Sections~\ref{sec:returns} to~\ref{sec:algorithm}). The other queries of a batch correct an answer, and an answer travels
one step. This needs a batch and no solve. It comes first because it is the simplest case: every row has a closed
form, and the effect of an error can be read from it.
\item \emph{\code{RCFDirected}} (Section~\ref{sec:walkcorrect}). The remembered observations correct an answer, and an answer travels many
steps. This needs no other query. It needs a solve, and a certificate for it.
\end{enumerate}

The two should not be read as a rule about the number of steps. On the return graph of the exchange, further
steps lower the accuracy (Section~\ref{sec:exchangeexperiment}). On the graph of neighbors, walks of ten and of a hundred steps
raise it for most classifiers (Section~\ref{sec:agree}). Yet the exchange, however often it is repeated, and the walk both return a weighted
average of the original answers. The two corrections differ in the weights, from boxes or from
distances, in the points that are asked, queries or remembered observations, and in whether known labels stand
at the labeled points. The experiments do not separate these.

\paragraph{The question.}
In Theorem~\ref{thm:minority}, the historical labels suffice to
recognize both minority subtypes. The error arises from how their
influence is combined with that of the surrounding population.
Theorem~\ref{thm:twelve} shows why monitoring the decrease in energy
does not resolve this difficulty. Even if we knew the exact
minimizer, we would still have to decide whether another prediction
should influence the answer to a query.

The exchange makes that decision in the boundary conditions. Each query has
a historical score, obtained separately, and an answer to be
determined. The historical scores stay fixed throughout a correction.
Two queries can affect one another's answers only through evidence
they share directly. Each tree supplies conductances for this boundary
problem. Gluing the answer vertices across trees gives one optimization
with a closed form for every row. This construction limits the effect
of a batch even when the historical classifier was trained independently
of the forest.

The balance equation in Theorem~\ref{thm:glue} gives an exact expression for the influence
of an error in the original scores. The effect of that error stops
at queries that share evidence directly. At equilibrium it can
extend throughout a connected component. We give conditions for
preserving a class decision in either case. A guarantee of improved
accuracy would require further information about the withheld labels.

\subsection{Repeated queries and the return kernel}
\label{sec:returns}

Multiplicity has different statistical meanings in the stream and in
a query batch. Repeated observations contribute to the empirical
distribution. A retry of a request at a fixed state should leave every
prediction unchanged. The distinction is available at the interface
between updates and queries.

Write $f_S(x;B)$ for a deterministic answer about $x$ in a batch $B$
at a fixed state $S$. If extending a batch must preserve every earlier
answer, applying the requirement to $\{x\}\subseteq B$ gives
$f_S(x;B)=f_S(x;\{x\})$. Genuine joint prediction therefore requires a
choice about influence. We require that a repeated request have no
additional effect. We give a bound for distinct requests and a separate
option to preserve decisions.

\paragraph{Influence through the historical graph.}
The single-query reduction of Section~\ref{sec:participation} already
shows the effect of duplication. For $m$ copies with no edges between
them and the same weights $a$ to the references, the extra historical
Laplacian is $m\{\operatorname{diag}(a)-aa^\top/(\one^\top a)\}$.
For example, if two historical scores prefer $1$ and $-1$ and
each query touches both with unit weight, the objective after
identifying equal query scores $z$ is
\[
 (x-1)^2+(y+1)^2+m\{(x-z)^2+(y-z)^2\}.
\]
The minimizer has $z=0$ and $x=-y=1/(1+m)$. Thus duplication alone
can attenuate historical contrasts arbitrarily.

\paragraph{Distribution of the highest ancestor visited.}
Freeze the historical trees and give each distinct query one row.
The depth escape calculation of \citet{companion2026anisotropic} gives every
tree edge unit conductance and starts a walk
at a virtually attached leaf and asks whether it reaches the root
before returning. At attachment depth $d$, the probability of reaching
the $j$th ancestor before returning is $1/j$ for $1\le j\le d$.
Side branches carry no net current for this hitting problem.
The probability of returning with highest ancestor exactly $j$ is
therefore
\[
 \frac1j-\frac1{j+1}=\frac1{j(j+1)},\qquad 1\le j<d.
\]
Escape accounts for the remaining $1/d$. Assign each return to that
ancestor's historical box, using the historical child at the new
fork. Average over virtual attachments. In particular, attachment
beside the historical node of depth $i$ has $d=i+1$, and return at
height $j$ uses the box at depth $i+1-j$.
For a stored leaf of depth $i$ and historical multiplicity $m$, use
the effective length $i+\ell$, $\ell=\log_2(1+m)$. Assign $1-1/\ell$
to the leaf and the differences
$1/(\ell+j)-1/(\ell+j+1)$ to its successive ancestors starting
with the leaf, $0\le j<i$. This is the local depth correction before
score damping and display normalization.

Let $Z_{xv}$ be this return probability divided by the number of trees,
with one column per tree and box. Let $u_x$ be the mean escape
probability. The row $Z_{x\cdot}$ depends only on $x$ and the
historical state. Batch dependence enters through $b=Z^\top\one$.
With the convention of
omitting empty columns, define
\begin{equation}
 A=Z\operatorname{diag}(b)^{-1}Z^\top,\qquad
 D=\operatorname{diag}(\one-u),\qquad L_R=D-A .
 \label{eq:returnkernel}
\end{equation}
A column supported on a single query contributes only to the
diagonal of $A$ and cancels from $L_R$. The factorization applies to
all class columns and all classifiers on the same batch using two
sparse matrix products, without constructing the pairwise matrix.

\begin{theorem}[Return and consistency]\label{thm:return}
For a field $G$ obtained by scoring each query separately against fixed history, put
\[
 F_* = \arg\min_F J(F),\qquad
 J(F)=\|F-G\|_F^2+\tr(F^\top L_R F).
\]
Then $A\one=\one-u$, and
\[
 F_*=(I+L_R)^{-1}G,\qquad
 \tfrac12 I\preceq(I+L_R)^{-1}\preceq I.
\]
Writing $s_x=\sum_{y\ne x}A_{xy}$, start at $F^0=G$ and iterate
\begin{equation}
 F_x^{k+1}=\frac{G_x+\sum_{y\ne x}A_{xy}F_y^k}{1+s_x}.
 \label{eq:returnstep}
\end{equation}
The contraction factor in maximum row Euclidean norm is at most
$\rho=\max_x s_x/(1+s_x)\le1/2$. A singleton retains its answer.
Repeating any request leaves all answers unchanged when copies share
their row.
\end{theorem}
\begin{proof}
Summing a row cancels the column normalizers and gives its return
probability. In particular $s_x=1-u_x-A_{xx}<1$ since the finite
trees have positive escape probability. The factorization gives
$A\succeq0$ and nonnegative entries. Hence $0\preceq L_R\preceq D\preceq I$. Differentiation
gives the stated inverse. Removing the diagonal of $A$ from both
sides gives \eqref{eq:returnstep}. Its row sum in the variable terms
gives the contraction. The last two claims follow from $s_x=0$ for
one request and the construction on distinct rows.
\end{proof}

The fixed reference in a propagation step has precedents in graph
regularization and personalized PageRank
\citep{zhou2004learning,gasteiger2019predict}. Here the same
historical walk determines how much mass can leave a query and
at which boxes it can pass to another. The half bound follows from
the return law and the unit fidelity penalty. It controls scores.
A classification can change after an arbitrarily small score change.

\subsection{Characterization, correction and consistency}\label{sec:c3}

Let $G_i$ be the vector of class scores assigned to query $i$ using
the historical state alone. The correction problem is to estimate
$F_i$ using the $G_j$ of related queries. The distinction between
$G_j$ and $F_j$ determines which dependencies the estimator permits.
For instance, if $i$ and $k$ each share a box with $j$ but share
none with each other, using $F_j$ in place of $G_j$ can transmit
information from $k$ to $i$.

We distinguish three operations ($C^3$). \emph{Characterization}
computes $G$ independently for each query. \emph{Correction} fits
each $F_i$ to its own historical score and to the historical scores of
its neighbors, with the latter held fixed. \emph{Consistency} requires
the revised scores to satisfy the update equations jointly. Here
consistency refers to a fixed point of the update, distinct from
invariance to duplicate requests.

In the correction problem each query has two roles. Its original score
is boundary data for other predictions, while its revised score is an
unknown. All trees contribute to estimating that unknown. Since no
revised score enters the boundary data, all estimates can be computed
simultaneously. This explains why one exchange suffices and identifies
the weights with which to combine the individual tree solutions.

\begin{theorem}[One exchange by gluing]\label{thm:glue}
Let $W$ be $A$ in \eqref{eq:returnkernel} with its diagonal removed,
$S_d=\operatorname{diag}(W\one)$ and $M=I+S_d$. Thus $L_R=S_d-W$.
Write $W=\sum_t\alpha_t W_t$ for the mean of the corresponding
per-tree weights, $\alpha_t>0$, $\sum_t\alpha_t=1$. Given any
historical score matrix $G$, let tree $t$ charge
\[
 C_t(F\mid G)=\|F-G\|_F^2+
       \sum_{i,j}W_t(i,j)\|F_i-G_j\|^2 .
\]
Identify the answer terminals for each query across trees. Keep
the historical terminals fixed. The unique minimizer of
$C=\sum_t\alpha_t C_t$ is the first iterate of \eqref{eq:returnstep},
\[
 {F^1=M^{-1}(I+W)G.}
\]
If $F_t^1$ minimizes $C_t$ and $s_{ti}=\sum_jW_t(i,j)$, then
\[
 F_i^1=\frac{\sum_t\alpha_t(1+s_{ti})F_{ti}^1}
                 {\sum_t\alpha_t(1+s_{ti})}.
\]
\end{theorem}
\begin{proof}
As in the forest network construction of \citet{companion2026anisotropic},
each tree has its own box vertices. Their interior block is block
diagonal, so the reduced conductances add when the terminals are
identified. Here we use the resulting off-diagonal weights to link
two copies of the queries, one for sources and one for answers.
Each answer is connected to its own fixed source with conductance
one, and to the other fixed sources with conductances $W_{ij}$.
The only unknown on these incident edges is $F_i$. Its balance
equation is $(1+s_i)F_i=G_i+\sum_j W_{ij}G_j$. Summing the analogous
per-tree equations with weights $\alpha_t$ proves the second formula.
The positive self weight gives uniqueness.
\end{proof}

\paragraph{How much of an error can cross the boundary?}
Let $E$ be a perturbation of the historical scores with the geometry
fixed. Theorem~\ref{thm:glue} gives the exact change
\[
 \delta F_i^1=\frac{E_i+\sum_j W_{ij}E_j}{1+s_i}.
\]
If only the other rows are in error and each has Euclidean error
at most $\epsilon$, the error at $i$ is at most
$\epsilon s_i/(1+s_i)<\epsilon/2$ for $\epsilon>0$. This is sharp
for the given $s_i$, since all neighboring errors may point in
the same direction. A first-exchange margin greater than
$\sqrt{2}\epsilon s_i/(1+s_i)$ therefore survives these errors.
No score at a vertex with $W_{ij}=0$, $j\ne i$, can contribute to
this perturbation. This locality depends on keeping the original
boundary values fixed.

\paragraph{The coupled objective.}
To allow revised predictions to influence other revisions, optimize
over both copies with the same historical fidelity penalty,
\[
 \mathcal H(X,Y)=\|X-G\|_F^2+\|Y-G\|_F^2+
                  \sum_{i,j}W_{ij}\|X_i-Y_j\|^2.
\]
Fixing $Y=G$ gives $C(X\mid G)$. With both copies free, symmetry
and strict convexity force $X=Y$ at the minimum. Since
$\mathcal H(X,X)=2J(X)$, both equal $F_*$ of Theorem~\ref{thm:return}.
Alternately minimizing over the two copies produces the successive
exchanges. Thus the first exchange finishes one optimization and
begins another. Completing the square gives their exact disagreement,
\[
 C(F_*\mid G)-C(F^1\mid G)
 =\|F_*-F^1\|_M^2
 =\|M^{-1/2}W(F_*-G)\|_F^2.
\]
The last equality follows by subtracting their balance equations.
Neither objective uses test labels.

\subsection{Currents, recoverability and the decision rule}\label{sec:invert}
Writing $F_*$ for the consistency limit, the balance equations become
\begin{equation}\label{eq:twocharges}
 M(G-F^1)=L_R G,\qquad G-F_*=L_R F_* .
\end{equation}
Thus the correction responds to the currents induced by the
historical scores. The consistency solution responds to the currents
induced by its own scores. The source of the disagreement is different
even when the affinities and historical classifier are identical.

\begin{theorem}[Recoverability of the historical scores]\label{thm:invert}
On the distinct rows of a fixed batch, let $P_1G=F^1$ and $P_*G=F_*$
for the unrestricted return kernel with unit fidelity. Both operators
are invertible. Uniformly over batch sizes,
\[
 \operatorname{spec}(P_1)\subseteq[1/3,1],
 \qquad \operatorname{spec}(P_*)\subseteq[1/2,1].
\]
In particular $G$ can be recovered from either score matrix and
the return geometry.
\end{theorem}
\begin{proof}
Theorem~\ref{thm:return} gives $0\preceq L_R\preceq I$ and the
claim for $P_*$. The inequality
$(v_i-v_j)^2\le 2(v_i^2+v_j^2)$ gives $L_R\preceq2S_d$.
Taking two thirds of the first upper bound and one third of the
second gives $L_R\preceq 2M/3$. Hence
\[
 M^{1/2}P_1 M^{-1/2}=I-M^{-1/2}L_RM^{-1/2}
 \succeq I/3 .
\]
This symmetric matrix is also bounded above by $I$. The inverse
formulas are $G=(I+W)^{-1}MF^1$ and $G=(I+L_R)F_*$.
\end{proof}

The first bound is in the $M$ inner product. Both operators preserve
the full score information, conditional on the geometry. Taking a row
maximum is a many-to-one map, and its value as a classification rule
depends on the placement of the decision boundaries. In particular
$P_1$ preserves the $M$-weighted column sums and $P_*$ preserves the
ordinary column sums, by \eqref{eq:twocharges}. The following example
shows that the distinction can affect a decision after just one more
exchange.
\paragraph{Propagation beyond direct overlap.}
Take edges $12$ and $23$ of weight $1/8$ each. These are the mean
weights of two return stars, one for each pair, when the two members
each supply $1/2$ to their common box in its tree and the remaining
query has no shared box. Use binary score differences
$G=(-1,16,-100)^\top$ and true signs $(+,+,-)$. Dividing all scores
by 100 leaves every decision unchanged.
\[
\begin{array}{c|rrrr}
 &G& F^1 & F^2 & F_*\\ \hline
 \text{score at query 1}&-1&8/9&-53/90&-5/11\\
 \text{correct among the three}&2&3&2&2
\end{array}
\]
The negative score at vertex 3 reduces the contribution of vertex 2
from $16$ to $27/10$ at the next update. Although this contribution
retains its sign, it falls below the threshold needed to change the
decision at vertex 1. More generally, expanding $(I-M^{-1}W)^{-1}M^{-1}$
as a convergent series shows that the consistent answer has positive
weight on every source in its connected component.

\paragraph{Absorbing the correction into ridge prediction.}
For a fixed batch $B$, put $P_B=M^{-1}(I+W)$. A linear read of
features commutes with this averaging. In particular the exact
correction of the raw ridge scores is
\[
 P_B G_B=(P_B K_{BA})(K_{AA}+\lambda I)^{-1}Y_A .
\]
Replace the query features by their $P_B$-weighted means and keep
the labeled features. This gives a valid joint Gram matrix by
congruence with $\operatorname{diag}(I_{|A|},P_B)$ on the stacked
list of pins and queries. The fit is unchanged. The feature of a
query now depends on its companions. This identity holds before
any nonlinear normalization of individual scores. If a reader first
normalizes its output, the exchange acts on that reported vector,
as it does in our experiment.

\begin{proposition}[Correction can leave the partition kernel class]\label{prop:outside}
There is a unit-diagonal random partition kernel for which the
joint Gram matrix of pins and corrected queries above cannot be a
random partition kernel, even after normalizing all its vectors to
unit length.
\end{proposition}
\begin{proof}
Let the two pins have unit feature vectors $u,v$ with
$\langle u,v\rangle=a<1$. Take two distinct requests with those
same features, one per pin. Suppose the requests share a return
box, so their off-diagonal weight $w$ is positive. For instance,
take the leaf kernel on a tree with two sibling leaves below a
nonroot parent, and query the two stored locations. Their leaf
features are orthogonal and each has positive return probability
at the common parent.

The first corrected query has feature
$z=(1-t)u+tv$, where $t=w/(1+w)\in(0,1)$.
Its squared norm is $1-2t(1-t)(1-a)<1$. The joint Gram matrix
therefore already fails the unit-diagonal requirement. Even if we
normalize this feature to $\widehat z=z/\|z\|$, we obtain
\[
 \langle u,\widehat z\rangle+\langle\widehat z,v\rangle
 =\frac{1+a}{\|z\|}>1+a.
\]
For any partition the two co-membership indicators on the left sum
to at most one plus the co-membership indicator of the two pins.
Taking expectations gives the reverse weak inequality.
\end{proof}

The corrected feature can retain a fraction of the evidence at
each of two incompatible cells. A partition must assign the query
to one cell in each realization. The example concerns the Gram
representation of the corrected read. It does not exclude another
model giving the same winning classes. Normalization here is a test
of representability, separate from Algorithm~2.

\subsection{A common correction algorithm}\label{sec:algorithm}
\begin{procedure}{Algorithm 2. Correction at a fixed historical state}
\textit{Input.} Queries, a forest at a fixed snapshot and a classifier
returning $C$ finite scores per query.
\begin{enumerate}\setlength{\itemsep}{2pt}\setlength{\parskip}{0pt}
\item Assign one row to each distinct query vector and retain the
map from requests to rows. Use Algorithm~1 without updating to obtain
$G$, or supply the historical scores of an external classifier.
\item On each tree route every distinct query by virtual insertion.
Compute the return weights $Z_{iv}$ of \eqref{eq:returnkernel};
tree identifiers distinguish boxes. Discard zero weights.
\item Accumulate $b_v=\sum_i Z_{iv}$ and $q_v=\sum_i Z_{iv}G_i$.
For each row compute the external score and mass
\[
 m_i=\sum_{v:Z_{iv}>0}\frac{Z_{iv}}{b_v}(q_v-Z_{iv}G_i),
 \qquad s_i=\sum_{v:Z_{iv}>0}Z_{iv}(1-Z_{iv}/b_v).
\]
\item Return $(G_i+m_i)/(1+s_i)$ in the original request order.
Discard the batch state when the last classifier has been evaluated.
\end{enumerate}
\end{procedure}

The third step computes $WG$ and $W\one$ without constructing $W$.
For $p$ nonzero return entries, $v$ active boxes and $m$ distinct
queries, the work after routing and historical scoring is
$O((p+m+v)C)$ and temporary storage is $O(p+(m+v)C)$, apart from
input vectors and the request map. This cost depends on the batch.
A bound on persistent storage alone does not bound the working memory
for arbitrary joint inference. The same sparse routes can serve each
classifier in turn.

\paragraph{Control of a decision.}
The first exchange uses common boxes. The next can transmit information
between two queries sharing no return box if each shares one with
a third query. A convex mixture of the original box kernels still
has zero in that position. Thus a second exchange changes which pairs
can communicate even though every box and weight remains fixed.
For the unrestricted iteration, if $R$ is the largest within-column
range of $G$, every score at $x$ stays within $R s_x/(1+s_x)$ of
its starting value by convexity. A winning margin exceeding twice
this number protects the decision at every stage.

\begin{proposition}[Protecting a decision]\label{prop:returnguard}
For each row with unique historical winner $c$, project the right
side of \eqref{eq:returnstep} in Euclidean distance onto
\[
 \left\{z:\ z_c-z_j\ge (G_{xc}-G_{xj})/2\quad(j\ne c)\right\}.
\]
Fix tied rows at $G_x$. The resulting iteration has the same
contraction bound, minimizes $J$ over these constraints at its limit,
and preserves every historical decision at every step.
\end{proposition}
\begin{proof}
Projection onto each closed convex set is nonexpansive. The update
minimizes the quadratic in a single row with the others held fixed.
At a fixed point the row optimality inequalities sum to the global
variational inequality on the product set. Strict convexity gives
uniqueness. The margin inequalities preserve the winner.
\end{proof}

\begin{corollary}[Lower bound on retained variation]
Let $H$ subtract the mean row on the $n$ distinct requests and set
$V(F)=\|HF\|_F^2/n$. At either limit $U$, unrestricted or projected,
\[
                  V(U)\ge \tfrac14 V(G).
\]
\end{corollary}
\begin{proof}
The starting field $G$ is feasible. Testing the optimality inequality
at $G$ gives
$\|G-U\|_F^2\le\langle L_R U,G-U\rangle_F$.
Since $L_R\one=0$ and $\|L_R\|_2\le1$, we have
$\|G-U\|_F\le\|HU\|_F$. The triangle inequality gives
$\|HG\|_F\le2\|HU\|_F$.
\end{proof}

This distinguishes two kinds of collapse. A nonconstant field cannot
become constant at either of these limits, regardless of batch size.
A field with considerable variation can still prefer the same class
everywhere. We therefore measure score variance.

The decision guarantee is relative to the chosen historical reader, separately
for harmonic and Poisson scores. It permits score changes and precludes
top-one gains as well as losses. The unrestricted reader records both.
For either iteration the remaining maximum row error after step $k$
is at most $\rho\|F^k-F^{k-1}\|_{\infty,2}/(1-\rho)$. This is a
test for agreement with the limit, independent of the test for
agreement with history.

\paragraph{A conditional guarantee for changed decisions.}
If a proposed answer changes even one decision, hidden labels agreeing
with every old decision defeat an unconditional accuracy guarantee.
An energy assumption makes a different test possible. On distinct
rows let $M$ be the proposed one-hot decisions minus the historical
ones, $Y$ the unknown one-hot truth and $P=I+L_R$. For any stated
bound $J(Y)\le E$,
\[
 \langle M,Y\rangle_F\ge
 \langle M,F_*\rangle_F-
 \sqrt{(E-J(F_*))\tr(M^\top P^{-1}M)} .
\]
Indeed $J(Y)-J(F_*)=\|Y-F_*\|_P^2$ by completing the square.
Apply Cauchy--Schwarz in that norm. The left side counts the net
gain in correct answers. The same operator can therefore price a
change by taking the proposed differences as its right-hand side.
The bound on truth requires independent justification, including the
choice of score units. The runs below impose no such assumption.

\subsection{RCFDirected: the answers of a classifier along a walk}\label{sec:walkcorrect}
The exchange lets concurrent queries correct one another. The observations the forest remembers
can correct a query as well, and then no query needs another. We describe the walk first with the labels as its
source, and then put a classifier in their place.

\paragraph{Mass leaves by ten and arrives from any number.}\label{sec:directed}
Being among the ten nearest is not a symmetric relation. A point chooses ten others and
may be chosen by none or by hundreds. The graph of Section~\ref{sec:recovery} hides this when it adds the two
directions of an edge. Keep them apart instead. Let $p_{ij}\ge0$ be the weight that $i$
gives to $j$ divided by the sum of its ten weights, so the rows of $P=(p_{ij})$ sum
to one, and let $0<\gamma<1$. Every point emits mass one. Mass at $i$ moves to the points that
$i$ chose in the proportions $p_{ij}$, and a share $1-\gamma$ of it is lost at each step. Let $b_{ic}$ be the
label row of a labeled point less the mean label row, and zero at the other points.
Put
\begin{equation}\label{eq:directed}
 z=\mathbf 1+\gamma P^\top z,\qquad u_c=b_c+\gamma P^\top u_c,\qquad
 s_{ic}=u_{ic}/z_i .
\end{equation}
Here $z_i$ is all the mass that arrives at $i$, its own included, and $u_{ic}$ is the same mass
with the source $b_c$ at its origin as weight. A query averages the $s_{ic}$ of its own
ten neighbors with their weights and answers with the largest class. We write this reader as
\rcfself. The word \texttt{self} says that no other classifier takes part: only the labels are sent.
A classifier takes its place below. The mean number of steps is $1/(1-\gamma)$, and we name it where it matters.

\begin{proposition}[Mass that arrives certifies the answer]\label{prop:directed}
\emph{(i)} The score $s_{ic}$ is a weighted mean of $b_{1c},\dots,b_{nc}$. The weight of
$b_{jc}$ is the fraction of the mass arriving at $i$ that started at $j$.

\emph{(ii)} Let $\hat u_c$ and $\hat z$ be any vectors with
$\|b_c-(I-\gamma P^\top)\hat u_c\|_\infty\le\varepsilon_c$ and
$\|\mathbf 1-(I-\gamma P^\top)\hat z\|_\infty\le\delta<\tfrac12$. Then $\hat z>0$, and
$\hat s_{ic}=\hat u_{ic}/\hat z_i$ satisfies
\[
 |\hat s_{ic}-s_{ic}|\le\frac{\varepsilon_c+\delta\,|\hat s_{ic}|}{1-2\delta}.
\]

\emph{(iii)} If $P$ is replaced by the walk $D^{-1}W$ of a connected symmetric graph with
weights $W$ and degrees $D$, then as $\gamma\to1$ the scores divided by $1-\gamma$ converge
to a positive multiple of the potentials of Poisson learning on that graph.
\end{proposition}
\begin{proof}
Put $G=(I-\gamma P^\top)^{-1}=\sum_{t\ge0}\gamma^t(P^\top)^t$. Its entries are
nonnegative, $z=G\mathbf 1\ge\mathbf 1$ and $u_c=Gb_c$, so
$s_{ic}=\sum_jG_{ij}b_{jc}/\sum_jG_{ij}$. This is (i). For (ii),
$|\hat u_c-u_c|\le G(\varepsilon_c\mathbf 1)=\varepsilon_cz$ entrywise, and
$|\hat z-z|\le\delta z$ in the same way. Hence $\hat z\ge(1-\delta)z>0$. Write
\[
 \hat s_{ic}-s_{ic}=\frac{\hat u_{ic}-u_{ic}}{\hat z_i}+s_{ic}\,\frac{z_i-\hat z_i}{\hat z_i}.
\]
With $e=|\hat s_{ic}-s_{ic}|$ this gives
$(1-\delta)e\le\varepsilon_c+\delta|s_{ic}|\le\varepsilon_c+\delta|\hat s_{ic}|+\delta e$.
For (iii), $P^\top=WD^{-1}$. With $u_c=Dh_c$ the second equation of \eqref{eq:directed}
becomes $(D-\gamma W)h_c=b_c$. The columns of $P^\top$ sum to one and those of $b$ to zero, so $\mathbf 1^\top Dh_c=0$
for every $\gamma$, and $h_c$ converges to the solution of $(D-W)h_c=b_c$ with that
normalization. These are the potentials of Poisson learning. The limit of $(1-\gamma)z$ is
stationary for $P$ and has sum $n$, so $(1-\gamma)z_i$ converges to $nD_{ii}/\sum_jD_{jj}$, and
$s_{ic}/(1-\gamma)=D_{ii}h_{ic}/\big((1-\gamma)z_i\big)$.
\end{proof}

Part (ii) needs no symmetry, no spanning tree and no bound on a resistance. It needs one
more column, the mass itself. A query averages scores, so the same average bounds its error,
and an answer is certified when its lead exceeds the bounds of the two classes.
Part (iii) says what the reader changes. In the symmetric case with little loss it is
\code{localPoisson} again.

The arriving mass $z$ has two uses. It normalizes the evidence at a vertex, and by
part (ii) it is also the scale on which the error of that evidence is measured. The bound is
a comparison: $z$ is a positive solution of the same system with every source one.
The normalization changes no winner at a vertex, because it divides every class
by the same number. It can change the answer of a query, which averages ten vertices, since it
sets their relative weight. Centering changes neither when every labeled point has one class
and every class has equally many: the mean label row is then constant and the same amount
leaves every class. It is needed for the limit in (iii).

The walk in \eqref{eq:directed} is that of personalized PageRank. Learning from labels on
directed graphs and with PageRank has a history
\citep{zhou2005directed,avrachenkov2012generalized,cohen2016reach}. The combination used
here is a directed graph read from the trees of a stream, division by the mass that arrives
and the certificate which that division gives.

\paragraph{Any classifier as the source.}
Let a classifier give the row
$q_i$ of $C$ class scores at every remembered point $i$, less the mean of the row. At a labeled
point put the label row, treated alike, in place of $q_i$. Use these rows as the sources $b_i$ of
\eqref{eq:directed}, on the same ten neighbors, and read a query as before. Only the source has changed,
so $z$, the solve and the certificate of
Proposition~\ref{prop:directed} are those of \rcfself, and
the answer to a query is the same alone or in any batch. The classifier is asked about
remembered points only. What it would say of the query itself is not used.
We write \rcfd{$f$} for the classifier that corrects $f$ in this way, so \texttt{RCFDirected} is an operator that takes a classifier and returns one. The forest directs: its cuts route a point and propose the candidates. The
distances stay distances: which ten candidates are kept, and with what weight, is decided by the exact metric.

The operator separates the two sources. Let $L$ be the labeled points, $y$ their rows, and $\omega_{ij}$ the weights of
part (i) of the proposition. With equally many labels in each class,
\[
 \rcfd{f}_i=\rcfself_i+\sum_{j\notin L}\omega_{ij}\,q_j,\qquad
 \rcfself_i=\sum_{j\in L}\omega_{ij}\,y_j .
\]
The first term is the same for every classifier. Two corrected classifiers can differ only by an average, over unlabeled
points, of the difference between their answers.

The step maps scores to mass, moves the mass along the arrows and divides by the mass that
arrives. By part (i) of the proposition the corrected row at $i$ is
$\sum_j\omega_{ij}q_j$ with $\omega_{ij}\ge0$ and $\sum_j\omega_{ij}=1$, so it stays within
the range of the given answers. It is also their centroid: for every Bregman divergence $D_\varphi$ whose domain
contains the rows, it minimizes $\sum_j\omega_{ij}D_\varphi(q_j,\,\cdot\,)$
\citep{banerjee2005bregman}. The walk supplies the weights, and nothing here asks them to be symmetric.

\section{Empirical evaluation under sparse supervision}\label{sec:protocol}

The code for the experiments is in the \code{kernelRCF} examples of the random cut forest library \citep{rcfcode}.
The experiments separate three effects that a single accuracy
comparison would confound. First, changing reservoir capacity alters
which labels a query can reach at each resolution. Second, changing
the boundary conditions or pooling rule changes the solution on a fixed
forest. Third, a batch can affect a prediction either through a joint
fit or by correction of existing scores. We report the two batch
experiments separately because their initial conditions and objectives
differ. The later sections measure how much the draw of the labels decides, and what \code{RCFDirected} does to a
classifier from one label per class to 600. Within each comparison the representation and label sequence
remain fixed.

\subsection{Datasets, representations and reveal schedules}
We used the official splits of MNIST \citep{lecun1998gradient},
Fashion-MNIST \citep{xiao2017fashion} and Kuzushiji-MNIST
\citep{clanuwat2018kuzushiji}. Each dataset contains ten classes,
$60{,}000$ training images and $10{,}000$ test images. The first experiments use two
representations, the 784 pixel values and the 32 posterior means
of a variational autoencoder (VAE) fitted to the training images.
Every input vector is scaled to unit Euclidean norm in both
representations. The encoder has access to the full training population
before streaming begins. All streaming claims condition on the
representation.

We shuffled the training set with seeds 17 through 26. The first experiments revealed
the first $k$ labels of each class for $k=1,3,5$. This balanced
protocol requires an oracle to decide which labels to reveal.
The 25 trees in each run shared a uniform reservoir of $s$ unlabeled
observations and 10, 30 or 50 pinned labels. We varied $s$ over
256, 1024, 4096 and 16384. Capacity affects sample membership,
partitions, ranges and bandwidth.
Matching seeds across capacities does not require nested forests.
Each reader sees the same test images. No prediction becomes a label.

Sections~\ref{sec:draws}, \ref{sec:candidates}, \ref{sec:directions}, \ref{sec:sweep} and~\ref{sec:agree} use
the 20 posterior means of another autoencoder for each dataset, also fitted to the training images. The reservoir there
holds $16{,}384$ or $32{,}768$ observations, and Sections~\ref{sec:sweep} and~\ref{sec:agree} reveal up to 600
labels of each class.

In the first experiments the $4\cdot6\cdot3\cdot10=720$ runs each contribute their final
holdout evaluation. We measure the percentage correct over all the
queries, including abstentions in the denominator. This measures
reuse after a stream, separately from the score before an update in
\eqref{eq:contract}. Each of the 18 combinations of input and label
budget receives equal weight. Seed comparisons pair runs by input,
budget and shuffle. They describe sensitivity to the run, with repeated
use of the same test set. Four tables report on these inputs and address distinct comparisons.
Table~\ref{tab:reach} varies the available resolutions, Table~\ref{tab:energyclock}
varies the duration of harmonic diffusion and Tables~\ref{tab:c3}
and~\ref{tab:c3readers} evaluate Algorithm~2. The last two of the four use
five labels per class throughout.

The path models use $\phi_v=\exp(-R_v/h)$ with leaf affinity one
and $h$ equal to 0.05 times the median positive root range.
A tree reader solves on each tree and combines the results, and a
pooled reader solves once on the mean of the trees. Both read a query passively.
Seed-level statistics for the four tables accompany this paper, and
\code{paper_tables.py} in \code{kernelRCF/scripts} computes the tables from them.

\subsection{Label coverage across resolutions}
Use ridge penalty $0.1$ in all five rows of Table~\ref{tab:reach}.
The first three fit once on the mean kernel. Change only the features
from leaf membership to membership at the first crossing of affinity
$1/2$ to the entire path with the bandwidth above. The last two fit
separately by tree or by tree and resolution. These are multiscale
comparisons. No fitted residual is fed to a subsequent stage.
The corresponding output names in row order are \code{leafRidge},
\code{pooledMedianRidge1}, \code{pooledRidge1}, \code{treeRidge1}
and \code{scaleRidge1}.

\begin{table}[!htbp]
\centering
\caption{Ridge accuracy and coverage in percent. Each pair gives the
fraction correct (Acc.) and the fraction receiving an answer (Cov.).
The whole path restores coverage even as the leaves lose it.}
\label{tab:reach}
\small\setlength{\tabcolsep}{4.4pt}
\begin{tabular}{@{}lrrrrrrrr@{}}
\toprule
&\multicolumn{2}{c}{256}&\multicolumn{2}{c}{1024}&\multicolumn{2}{c}{4096}&\multicolumn{2}{c}{16384}\\
\cmidrule(lr){2-3}\cmidrule(lr){4-5}\cmidrule(lr){6-7}\cmidrule(l){8-9}
Features and fit & Acc. & Cov. & Acc. & Cov. & Acc. & Cov. & Acc. & Cov.\\
\midrule
Leaf, pooled & 29.62 & 80.09 & 17.07 & 43.01 & 6.76 & 14.53 & 2.17 & 4.01\\
Half affinity, pooled & 29.66 & 80.14 & 17.24 & 43.23 & 6.99 & 14.82 & 2.34 & 4.23\\
Path, pooled & 37.19 & 100.00 & 36.06 & 100.00 & 36.98 & 100.00 & 37.83 & 100.00\\
Path, per tree & 37.31 & 100.00 & 36.12 & 100.00 & 36.99 & 100.00 & 37.83 & 100.00\\
Average scale fits & 37.22 & 100.00 & 36.03 & 100.00 & 36.86 & 100.00 & 37.62 & 100.00\\

\bottomrule
\end{tabular}
\end{table}

Pooled path ridge exceeds each single-resolution control in all
720 comparisons. Averaging over all three label budgets, only
$4.01\%$ of queries still reach evidence at a leaf
at the largest capacity. Coverage is similarly low at the half-affinity threshold. All three uses of the entire path answer every query,
and their mean accuracies differ by at most $0.22$ percentage points
at any one capacity. The large difference here is in which scales
are available. The order of fitting and averaging matters much less.

Coverage alone cannot explain the accuracy difference. On MNIST
pixels with $s=256$ and five labels per class, the half-affinity
reader answers $97{,}268$ of $100{,}000$ decisions and correctly classifies $44{,}809$ of them. The path correctly classifies $50{,}391$. Even assigning it full credit
on the other reader's $2{,}732$ abstentions leaves at least
$50{,}391-2{,}732-44{,}809=2{,}850$ additional correct answers on
common support. This lower bound is positive separately in each seed.

\paragraph{Participation and sample size.}
Between capacities 256 and 16384, the accuracy of the passive pooled
harmonic classifier decreased in all 180 paired runs, from a mean of
$36.48\%$ to $12.66\%$. Pooled Poisson improved in 179 runs, from
$43.79\%$ to $53.68\%$. Including all test images as vertices of
\eqref{eq:jointbatch}, with the same cuts and bandwidth, gave $51.32\%$ at capacity 16384. This comparison concerns
the additional effect of the batch after the stream has been sampled.
The matched-overlap theorem gives a sufficient condition for exact
decision agreement. These means alone do not test that condition.

\subsection{Harmonic accuracy along the optimization trajectory}\label{sec:measured}

To separate convergence of the harmonic solver from accuracy of its
intermediate predictions, we recorded the fields in a second sweep at
capacities 256, 1024 and 4096, using the same six inputs, three label
budgets and ten seeds. The 540 runs reuse the official test sets.
They do not add independent test images. No holdout answer enters
a stage or chooses a stopping time.

\paragraph{Initialization and iteration.}
Let $W_t$ be the affinity in tree $t$, $d_{ti}$ its row sum at
vertex $i$, and $f_t$ the clamped harmonic solution for that tree.
Start each free vertex at
\[
 X_0(i)=\frac{\sum_t d_{ti} f_t(i)}{\sum_t d_{ti}}.
\]
This is the degree-weighted extension in
Appendix~\ref{sec:stages}. It uses whole rows, so a passive leaf
read can differ from the earlier per-tree control. One stage replaces
every free value synchronously by its pooled weighted neighbor
average, retaining the diagonal and restoring the pins. A passive
query reads the old reference values in that step and contributes
to no sum. Joint queries enter those sums. At each prefix the
joint calculation starts afresh. The underlying forest stays fixed.
The terminal column solves the clamped equations directly. Here we
read the largest entry of $X_k$ itself. Neither the electrical
correction \eqref{eq:compressedcurrent} nor the residual fits
\eqref{eq:twoclocks} were used in this sweep.

\paragraph{Fixed queries with varying batch size.}
Keep the first 100 queries fixed at capacity 4096. With 100,
1,000 and 10,000 participants their first-step accuracies are
$43.04$, $42.18$ and $41.17$ percent. The corresponding equilibrium
accuracies are $20.03$, $16.96$ and $12.92$ percent. Adding companions
changes the answers even when the queries being scored do not change.

\begin{table}[!htbp]
\centering\small
\caption{All 10,000 queries participate. Each row averages 180 runs.
The first four columns give harmonic accuracy in percent. The next two
give the percentage of initial excess energy remaining, averaged after
normalizing within each run. The last two count runs where step one
beats initialization and equilibrium respectively.}
\label{tab:energyclock}
\begin{tabular}{@{}r rrrr rr rr@{}}
\toprule
&\multicolumn{4}{c}{Accuracy}&\multicolumn{2}{c}{Energy left}&\multicolumn{2}{c}{Step one wins}\\
\cmidrule(lr){2-5}\cmidrule(lr){6-7}\cmidrule(l){8-9}
Capacity & 0 & 1 & 2 & $\infty$ & 1 & 64 & vs.\ 0 & vs.\ $\infty$\\
\midrule
256  &38.47&38.86&32.24&11.46&16.90&0.0074&90&180\\
1024 &39.16&40.75&36.32&12.22&22.63&0.0105&122&180\\
4096 &38.92&39.95&37.24&12.02&30.96&0.0341&110&180\\
\bottomrule
\end{tabular}
\end{table}

\paragraph{Comparison with initialization and equilibrium.}
The first harmonic step was more accurate than equilibrium in all
540 full joint runs. Relative to initialization it improved accuracy in
322 runs, tied in one and reduced accuracy in 217. At capacity 4096,
the highest mean accuracy across seeds occurred at initialization in
eight of the 18 input and label settings, at step one in seven and
at step two in three. All three settings favoring step two used
Fashion-MNIST VAE (32), where step two exceeded step one in 22 of
30 runs. On Fashion-MNIST pixels (784), initialization had the
highest mean at every budget. This comparison is retrospective and
does not provide a stopping rule available at prediction time.

\paragraph{Energy error and disagreement.}
At capacity 4096 with the full batch, the mean fraction of initial
excess energy remaining after 64 steps was $0.0341\%$. Nevertheless
$35.68\%$
of decisions still disagree with equilibrium. In 68 of the 180 runs
the equilibrium field assigns all 10,000 queries to a single class.
Step one never does. The margin and resistance in
Proposition~\ref{cor:deadline} explain why energy alone cannot certify
a class. Table~\ref{tab:energyclock} also separates two effects.
At fixed batch size, increasing capacity from 256 to 4096 leaves more
excess energy after one exchange. The accuracy loss on the next
exchange falls from $6.62$ to $2.71$ percentage points.

\subsection{The draw of the labels}\label{sec:draws}
An average over draws of the labels is a fair way to compare methods. It
is not what a user receives. A deployed classifier has one set of labels,
and each query has one answer. Table~\ref{tab:draws} fixes the method and
changes only the draw. In its first block the graph, the test images and
the solver are the same in all ten draws, and every answer is certified by
Proposition~\ref{prop:treecertificate} to be that of the exact solution.
What remains is the choice of the labeled images. It moves the accuracy on
KMNIST by $16.8$ points with five labels per class, and on Fashion by
$25.4$ points with one. More draws would sharpen the estimate of the mean
and leave this spread as it is.

\begin{table}[t]
\centering\small
\begin{tabular}{@{}llrrrrrr@{}}
\toprule
& & \multicolumn{2}{c}{MNIST} & \multicolumn{2}{c}{Fashion} & \multicolumn{2}{c}{KMNIST}\\
\cmidrule(lr){3-4}\cmidrule(lr){5-6}\cmidrule(l){7-8}
\multicolumn{2}{@{}l}{Labels per class} & 1 & 5 & 1 & 5 & 1 & 5\\
\midrule
All $70{,}000$ images & mean  & 93.9 & 96.1 & 58.1 & 69.4 & 46.2 & 66.5\\
are vertices          & s.d.  &  1.6 &  0.5 &  6.9 &  1.7 &  3.7 &  5.6\\
                      & worst & 91.5 & 95.3 & 40.4 & 66.8 & 39.8 & 56.2\\
                      & best  & 95.8 & 96.7 & 65.8 & 71.4 & 51.5 & 73.0\\
\midrule
$32{,}768$ remembered,  & mean  & 91.4 & 95.1 & 57.5 & 69.4 & 45.1 & 65.4\\
test images read        & s.d.  &  2.1 &  0.9 &  6.5 &  1.8 &  3.8 &  5.4\\
afterwards              & worst & 87.9 & 93.3 & 40.7 & 66.2 & 37.2 & 56.0\\
                        & best  & 94.4 & 96.0 & 65.9 & 71.5 & 50.2 & 71.5\\
\midrule
$16{,}384$ remembered,  & mean  & 89.0 & 94.5 & 57.4 & 69.0 & 44.0 & 63.7\\
test images read        & s.d.  &  2.8 &  0.7 &  6.4 &  2.2 &  4.1 &  5.5\\
afterwards              & worst & 84.3 & 93.2 & 41.4 & 64.7 & 36.4 & 54.2\\
                        & best  & 93.2 & 95.2 & 64.5 & 71.8 & 49.6 & 69.9\\
\bottomrule
\end{tabular}
\caption{Poisson learning on a graph of ten nearest neighbors, accuracy on the
$10{,}000$ test images over seeds 17 to 26. The features are the 20 posterior
means of one autoencoder per dataset, fitted to the training images. In the first
block only the labeled images differ between seeds. In the other two a uniform
reservoir is taken from the stream and the trees propose the neighbors
(\code{localPoisson}), so the seed also changes the order of arrival and what is
remembered.}
\label{tab:draws}
\end{table}

All three blocks use the same weights and solver. A graph in several pieces is joined by the closest pairs between them, and the solve
stops when every answer is certified, or after 5000 steps.
In the lower blocks the trees propose the neighbors, as in Section~\ref{sec:recovery}. With $32{,}768$ remembered observations and the test images outside the
graph, its mean accuracy is at most $2.5$ points below that of the graph on all
$70{,}000$ images, in which the test images are vertices.

\subsection{Boxes as candidates and boxes as weights}\label{sec:candidates}
The boxes of Section~\ref{sec:recovery} propose neighbors. The same boxes can instead supply the conductances, as in Section~\ref{sec:boxes}.
Table~\ref{tab:propose} compares the two uses at a fixed state. The sample, the
features, the labels and the trees agree in every pair of runs. With range weights and the trees
pooled, the mean falls by $5.1$ to $30.0$ points. A box is therefore a better
source of candidates than of weights here. The two graphs differ in distance, scale and the
number of neighbors at once, and their readers in the centering of the solution. The
table does not attribute the loss to one of these.

\begin{table}[t]
\centering\small
\begin{tabular}{@{}lrrrrrr@{}}
\toprule
& \multicolumn{2}{c}{MNIST} & \multicolumn{2}{c}{Fashion} & \multicolumn{2}{c}{KMNIST}\\
\cmidrule(lr){2-3}\cmidrule(lr){4-5}\cmidrule(l){6-7}
Labels per class & 1 & 5 & 1 & 5 & 1 & 5\\
\midrule
Boxes propose, distances weigh (\code{localPoisson}) & 91.39 & 95.11 & 57.54 & 69.39 & 45.11 & 65.44\\
Boxes weigh, trees pooled (\code{pooledPoisson})     & 61.39 & 77.96 & 51.90 & 64.30 & 29.65 & 48.16\\
Boxes weigh, one solve per tree (\code{poisson})     & 32.45 & 54.43 & 32.03 & 48.14 & 19.71 & 32.70\\
\bottomrule
\end{tabular}
\caption{Three uses of the same boxes, mean accuracy over seeds 17 to 26 with
$32{,}768$ remembered observations and the features of Table~\ref{tab:draws}. All
three readers see the same state.}
\label{tab:propose}
\end{table}

\subsection{Correction of historical predictions}\label{sec:exchangeexperiment}

In the harmonic experiment the unknowns include scores on the
historical graph. In the correction experiment the historical classifier
is fixed. Only its predictions for concurrent queries enter the exchange,
so the classifier can be trained independently of the forest. We compare
the first correction against the historical prediction, a uniform
control and subsequent iterations of the consistency update.

We used the six inputs and ten shuffles above with five labels per
class, capacities 256, 1024 and 4096 and the full official holdout
at the end of the stream. Each of these 180 runs supplied twelve score
matrices on the same $10{,}000$ images. We used the original class
vectors of the three path ridge readers, the clamped reader and
LightGBM, and the signed scores of the two Poisson readers.
The remaining five readers are the forest and exhaustive versions
of one-neighbor and inverse-distance four-neighbor voting, and
\code{nearClass1}. The latter takes the nearest labeled example
of each class and normalizes reciprocal distances over classes.
Exact matches take precedence. Its initial winner agrees with
exhaustive one-neighbor voting. The forest versions vote among the labeled points of the
smallest box on each route that holds at least $2\sqrt M$ of the $M$ points in the tree. LightGBM \citep{ke2017lightgbm} is fitted to the 50 labels with
31 leaves, learning rate $0.1$, at most 200 rounds and a nominal minimum of 20 examples per leaf.

A one-hot vote has a lead of one. The external mass $s_i<1$ cannot
overturn it, even if all other votes oppose it. We keep these two
controls separate. The remaining ten readers give 600 paired
comparisons per capacity. They share labels, trees or test images,
and some readers nearly coincide. Counts describe the breadth of
the observation and do not represent independent replications.

\begin{table}[!htbp]
\centering\small
\caption{Correction and consistency on the same score vectors.
Left, changes in accuracy in percentage points. Right, counts out of
600. A win means strictly higher accuracy. The energy column counts
strict decreases in $J$ from the first to the last reported stage.}
\label{tab:c3}
\begin{tabular}{@{}rrrrrrr@{}}
\toprule
 &\multicolumn{2}{c}{Mean change}&\multicolumn{3}{c}{First exchange wins against}&\\
\cmidrule(lr){2-3}\cmidrule(lr){4-6}
Capacity & $0\to1$ & $1\to32$ & History & Uniform & Stage 32 & $J$ falls\\
\midrule
256  & $+1.262$ & $-0.538$ &499&594&600&600\\
1024 & $+1.427$ & $-0.501$ &515&598&597&600\\
4096 & $+1.399$ & $-0.412$ &518&599&583&600\\
\bottomrule
\end{tabular}
\end{table}

\paragraph{Geometry versus uniform weighting.}
The uniform control assigns each query the same total external
weight $s_i$ as the first exchange, divided equally among
the other distinct queries. The forest correction was more accurate
in 1,791 of 1,800 comparisons with this control. Relative to the
historical prediction it improved accuracy in 1,532 comparisons, tied
in one and reduced accuracy in 267. The comparison against history
therefore measures a separate effect from the choice of weights.

\paragraph{Changes between correction and convergence.}
The reported margin bound after 32 exchanges certifies all decisions
against the limit of \eqref{eq:returnstep} in every comparison.
The first exchange exceeds stage 32 in 1,780 comparisons and ties it twice. All 18 losses
are on Fashion-MNIST in the VAE representation. Across comparisons,
119,084 correct decisions at stage one become wrong and
31,986 wrong ones become correct. The variance across queries
decreases in every comparison. For the eight readers reporting
probability vectors, the mean squared distance to the one-hot truth
increases in 1,401 of 1,440 comparisons from stage one to stage 32.
The energy in Table~\ref{tab:c3} rewards agreement with the
other answers. The test labels enter neither energy.

\begin{table}[!htbp]
\centering\small
\caption{Gain from the first forest exchange over the historical
reader, in percentage points. Each mean uses 60 runs. The last column
counts strict improvements over all three capacities.}
\label{tab:c3readers}
\begin{tabular}{@{}lrrrr@{}}
\toprule
Historical reader & 256 & 1024 & 4096 & Wins of 180\\
\midrule
Tree ridge       & 2.22&1.76&1.78&180\\
Separate scales  & 2.33&1.77&1.70&180\\
Pooled ridge     & 2.39&1.89&1.78&180\\
Tree clamp       & 1.95&2.33&1.79&167\\
Tree Poisson     & 1.48&1.89&2.09&178\\
Pooled Poisson   & 1.17&1.89&1.14&155\\
LightGBM         & 0.91&1.19&1.28&179\\
Nearest per class& 0.67&1.20&1.45&122\\
Four, exhaustive & $-0.25$&0.17&0.47&95\\
Four, forest     & $-0.25$&0.18&0.51&96\\
\bottomrule
\end{tabular}
\end{table}

\paragraph{Reservoir size and ridge correction.}
Table~\ref{tab:c3readers} distinguishes the effect of a larger
reservoir from the effect of correction at a fixed capacity. Every
paired ridge comparison favors correction.

Across capacities the mean historical pooled ridge accuracies are
$43.93$, $41.02$ and $42.16$ percent. The corresponding corrected
accuracies are $46.33$, $42.92$ and $43.94$. The decline and partial
recovery are already present before the queries interact.
Corrected pooled Poisson, in contrast, reaches $51.39$, $52.98$
and $56.91$ percent. Changing the reservoir can change both the
historical characterization and the correction. With LightGBM the
historical fit is independent of the reservoir. Its corrected
accuracy rises in the mean at both increases in capacity.

\paragraph{Scope of the correction.}
At capacity 4096, accuracy on KMNIST pixels after correction was $27.59\%$
for pooled ridge and $45.29\%$ for the nearest example per class.
The latter retains scores for the alternatives even though its
original winner agrees with one-neighbor voting. On MNIST in VAE
coordinates, corrected pooled Poisson and exhaustive four-neighbor
voting achieved $65.47\%$ and $70.70\%$ at capacity 256, and
$73.97\%$ and $71.49\%$ at capacity 4096. The comparisons distinguish
a common correction rule from the choice of historical classifier.

The historical LightGBM model uses only the labeled examples.
Its accuracy improved in 179 of 180 comparisons after the first
exchange. Exhaustive four-neighbor voting improved in 95. The
differences between these readers preclude an unconditional
improvement claim. The experiments hold the representation and
the label schedule fixed within each pair and do not establish
a time advantage over refitting.

\subsection{The walk of the labels in one direction and in both}\label{sec:directions}
We begin with \rcfself, the walk without a classifier (\code{directedPoisson} in the code). Separate pieces of the graph are not joined here. The
systems \eqref{eq:directed} are solved by stabilized biconjugate gradients until Proposition~\ref{prop:directed} certifies every
answer, or for 2000 steps. A query that no label can reach gets no answer.

\begin{table}[t]
\centering\small
\begin{tabular}{@{}llrrrrrr@{}}
\toprule
& & \multicolumn{2}{c}{MNIST} & \multicolumn{2}{c}{Fashion} & \multicolumn{2}{c}{KMNIST}\\
\cmidrule(lr){3-4}\cmidrule(lr){5-6}\cmidrule(l){7-8}
\multicolumn{2}{@{}l}{Labels per class} & 1 & 5 & 1 & 5 & 1 & 5\\
\midrule
$32{,}768$ & \code{localPoisson}    & 91.39 & 95.11 & 57.54 & 69.39 & 45.11 & 65.44\\
remembered & \quad s.d.             &  2.14 &  0.87 &  6.45 &  1.76 &  3.83 &  5.35\\
           & \quad worst            & 87.91 & 93.28 & 40.71 & 66.20 & 37.24 & 56.02\\
           & \quad best             & 94.38 & 96.01 & 65.85 & 71.50 & 50.19 & 71.50\\
           & \rcfself & 93.49 & 94.78 & 56.10 & 71.76 & 45.96 & 67.77\\
           & \quad s.d.             &  1.52 &  0.75 &  7.53 &  1.40 &  4.22 &  4.05\\
           & \quad worst            & 90.82 & 93.86 & 36.68 & 69.54 & 38.63 & 58.99\\
           & \quad best             & 94.96 & 95.98 & 62.05 & 73.66 & 51.21 & 71.85\\
           & change                 & $+2.10$ & $-0.33$ & $-1.44$ & $+2.37$ & $+0.84$ & $+2.33$\\
           & standard error         & 0.52 & 0.22 & 1.41 & 0.34 & 0.69 & 0.92\\
           & seeds better, of 10    & 9 & 3 & 4 & 10 & 7 & 9\\
\midrule
$16{,}384$ & \code{localPoisson}    & 89.03 & 94.53 & 57.39 & 69.01 & 44.02 & 63.70\\
remembered & \quad s.d.             &  2.76 &  0.67 &  6.36 &  2.16 &  4.15 &  5.52\\
           & \quad worst            & 84.26 & 93.22 & 41.39 & 64.72 & 36.39 & 54.22\\
           & \quad best             & 93.17 & 95.15 & 64.49 & 71.78 & 49.64 & 69.93\\
           & \rcfself & 91.70 & 94.34 & 56.72 & 70.89 & 44.69 & 65.80\\
           & \quad s.d.             &  2.62 &  0.64 &  6.08 &  2.23 &  4.04 &  4.23\\
           & \quad worst            & 88.26 & 93.46 & 41.29 & 66.73 & 38.01 & 57.91\\
           & \quad best             & 95.20 & 95.58 & 61.21 & 73.41 & 50.53 & 71.14\\
           & change                 & $+2.67$ & $-0.19$ & $-0.67$ & $+1.89$ & $+0.67$ & $+2.10$\\
           & standard error         & 0.58 & 0.29 & 1.23 & 0.34 & 0.32 & 0.75\\
           & seeds better, of 10    & 9 & 3 & 4 & 10 & 8 & 8\\
\bottomrule
\end{tabular}
\caption{One graph read in both directions together and in one. Accuracy over seeds 17 to
26, the mean and below it the spread, with $\gamma=0.997$ and the features of Table~\ref{tab:draws}. Both readers use the same
sample, labels and neighbors, so the change and its standard error are taken seed by seed.
In every other seed \code{localPoisson} was the better. All $10{,}000$ answers of
\rcfself{} were certified in each of the 120 runs.}
\label{tab:directed}
\end{table}

Table~\ref{tab:directed} compares the two readers on the same state. The mean over the
seeds is given with their standard deviation and range. A seed draws the labels, the order of
arrival and what is remembered, and it moves either reader further than the choice between
them does. With five labels per class on
KMNIST and $32{,}768$ observations the ten seeds of \code{localPoisson} span $15.5$ points,
and the readers differ by $2.3$ on average. The difference is visible because it is taken
seed by seed. The worst seed is also better under the directed walk in ten of the twelve
columns, by up to $4.0$ points, and the two exceptions are Fashion with one label.
 With five labels per
class the directed walk gains $1.9$ to $2.4$ points on Fashion and KMNIST, and with one label
$2.1$ and $2.7$ on MNIST. The loss on MNIST with five labels and on Fashion with one is
at most $1.5$ standard errors at either capacity. The gain on KMNIST with one label is small.
At $32{,}768$ observations and five labels the mean also exceeds that of
Poisson learning on all $70{,}000$ images in Table~\ref{tab:draws}, by $2.4$ points on Fashion and
$1.2$ on KMNIST. In the other four columns it is $0.2$ to $2.0$ points below.

Two cautions apply. The comparison changes the direction of the walk and adds the loss $1-\gamma$, and
these runs do not separate their effects. The value of $\gamma$ was fixed before
these runs in smaller trials on MNIST and Fashion that scored the same test images. KMNIST was not
used to choose it.

\subsection{RCFDirected at five labels per class}\label{sec:walkruns}
\paragraph{One run.} A mean over seeds describes a protocol. A learner on a stream sees one
order of arrival and one set of labels, and has no second run to average with. We therefore
report the worst and the best of the ten seeds beside the mean, before and after the walk. Two questions
matter for a single run: whether the walk helped in that run, which is counted seed by seed,
and whether its worst seed is above the best seed of the classifier without it. A smaller range is a third
question. The walk averages the answers of a classifier over a neighborhood, which removes
errors that are scattered and keeps those that are shared, so the range can also grow.

Table~\ref{tab:walkcorrect} has the runs of Section~\ref{sec:exchangeexperiment} at capacity
4096 in the VAE representation, with $\gamma=0.99$, a hundred steps on average. That value was chosen in
smaller trials on MNIST and Fashion that scored the same test images, with features of
other encoders. KMNIST was not used to choose it. The row
\rcfself{} sends the labels and no classifier. It is the reference for every other row: a
classifier that ends below it has been lifted by the graph and has added nothing to the labels.

\begin{table}[!htbp]
\centering\small
\begin{tabular}{@{}llrrrrrrr@{}}
\toprule
 & & \multicolumn{3}{c}{Its own answers} & \multicolumn{3}{c}{After the walk} & Better\\
\cmidrule(lr){3-5}\cmidrule(lr){6-8}
 & Method & mean & worst--best & range & mean & worst--best & range & of 10\\
\midrule
KMNIST & Tree ridge & 27.01 & 22.46--30.60 & 8.14 & 54.29 & 46.78--62.52 & 15.74 & 10\\
 & Pooled ridge & 26.98 & 22.43--30.57 & 8.14 & 54.22 & 46.76--62.50 & 15.74 & 10\\
 & Tree clamp & 31.05 & 26.37--34.87 & 8.50 & 50.81 & 43.46--59.33 & 15.87 & 10\\
 & Tree Poisson & 31.08 & 25.07--35.70 & 10.63 & 47.68 & 41.03--56.41 & 15.38 & 10\\
 & Pooled Poisson & 40.45 & 33.82--44.33 & 10.51 & 57.14 & 48.84--63.02 & 14.18 & 10\\
 & LightGBM & 29.30 & 24.94--33.37 & 8.43 & 37.75 & 30.62--50.22 & 19.60 & 10\\
 & Nearest per class & 40.72 & 34.14--45.21 & 11.07 & 58.35 & 51.16--64.99 & 13.83 & 10\\
 & Four, exhaustive & 39.96 & 34.46--45.38 & 10.92 & 54.09 & 46.54--60.71 & 14.17 & 10\\
 & \code{localPoisson} & 59.59 & 50.41--64.43 & 14.02 & 57.64 & 49.68--64.52 & 14.84 & 2\\
 & \rcfself & -- & -- & -- & 59.71 & 49.46--65.10 & 15.64 & --\\
\midrule
Fashion & Tree ridge & 47.38 & 42.85--50.31 & 7.46 & 66.01 & 61.17--69.20 & 8.03 & 10\\
 & Pooled ridge & 47.37 & 42.89--50.34 & 7.45 & 65.98 & 61.08--69.15 & 8.07 & 10\\
 & Tree clamp & 52.96 & 44.86--57.07 & 12.21 & 62.84 & 57.20--67.53 & 10.33 & 10\\
 & Tree Poisson & 49.14 & 38.58--53.16 & 14.58 & 61.42 & 50.47--65.93 & 15.46 & 10\\
 & Pooled Poisson & 62.67 & 59.10--65.28 & 6.18 & 68.21 & 63.71--70.97 & 7.26 & 10\\
 & LightGBM & 46.51 & 41.59--51.30 & 9.71 & 60.96 & 55.24--66.22 & 10.98 & 10\\
 & Nearest per class & 55.88 & 51.98--59.12 & 7.14 & 67.49 & 62.76--70.33 & 7.57 & 10\\
 & Four, exhaustive & 56.88 & 50.28--60.41 & 10.13 & 66.23 & 60.28--69.38 & 9.10 & 10\\
 & \code{localPoisson} & 67.44 & 64.56--69.75 & 5.19 & 67.52 & 64.25--70.94 & 6.69 & 4\\
 & \rcfself & -- & -- & -- & 68.43 & 65.54--70.72 & 5.18 & --\\
\midrule
MNIST & Tree ridge & 47.43 & 43.83--50.67 & 6.84 & 87.46 & 85.13--90.36 & 5.23 & 10\\
 & Pooled ridge & 47.41 & 43.88--50.64 & 6.76 & 87.42 & 85.05--90.33 & 5.28 & 10\\
 & Tree clamp & 56.21 & 53.16--59.79 & 6.63 & 82.06 & 75.73--86.23 & 10.50 & 10\\
 & Tree Poisson & 56.50 & 51.75--61.98 & 10.23 & 83.90 & 76.55--89.64 & 13.09 & 10\\
 & Pooled Poisson & 71.55 & 68.21--74.32 & 6.11 & 89.00 & 86.45--90.64 & 4.19 & 10\\
 & LightGBM & 56.32 & 53.08--61.66 & 8.58 & 81.06 & 74.58--88.10 & 13.52 & 10\\
 & Nearest per class & 66.36 & 62.86--70.31 & 7.45 & 89.43 & 87.56--90.71 & 3.15 & 10\\
 & Four, exhaustive & 68.02 & 64.17--72.59 & 8.42 & 88.04 & 84.98--89.73 & 4.75 & 10\\
 & \code{localPoisson} & 89.57 & 87.31--90.35 & 3.04 & 89.37 & 85.89--91.28 & 5.39 & 5\\
 & \rcfself & -- & -- & -- & 89.76 & 87.68--90.87 & 3.19 & --\\
\bottomrule
\end{tabular}
\caption{A classifier before and after \code{RCFDirected}. Accuracy in percent over seeds 17 to
26, five labels per class, 4096 remembered observations. The last column counts the seeds in which the walk raised the accuracy.}
\label{tab:walkcorrect}
\end{table}

\paragraph{What a single run gets.} Set \code{localPoisson} aside at first, since it reads this graph already.
Twelve readers remain, the eight in the table, the two one-neighbor votes, four-neighbor voting in the forest and the separate
scales. On three data sets and ten seeds the walk raised the accuracy in all 360 paired comparisons. In 31 of the 36
combinations of reader and data set the worst seed after the walk is above the best seed before it. The exceptions are LightGBM on
KMNIST and, on Fashion, the tree and pooled Poisson readers and the two four-neighbor votes. The readers
share labels, samples and test images, so these counts are not independent. For the ten readers of
Table~\ref{tab:c3readers} on the same runs, one exchange gains $1.3$ points on KMNIST, $1.8$ on Fashion and $3.0$ on
MNIST in the mean, and the walk $18.9$, $12.9$ and $27.9$. The two corrections differ in their graph, in whose answers they use and in how far
these travel, and the comparison does not separate the three.

The walk moves the level of a run and does not make runs alike. The range over the seeds is narrower in 12 of the 36
combinations, nine of them on MNIST and none on KMNIST. There that of the tree ridge grows from $8.1$ to $15.7$ points while its mean doubles.
\rcfself{} has a range of $15.6$ points on KMNIST, with no classifier involved, so a spread of this
size comes with the draw of the labels and the sample.

\paragraph{What the classifier adds.} \rcfself{} has the highest mean in the table on every data set. The closest corrected readers are
$1.4$ points below on KMNIST, $0.2$ on Fashion and $0.3$ on MNIST. With five labels per class the gain therefore
comes from the graph and the labels, and no classifier here adds to them. The correction has a use where a
classifier is given and cannot be refitted, or where only its answers are available. It should not
be applied to a reader that uses the graph already: \code{localPoisson} lost $2.0$ points on KMNIST, with
eight of ten seeds worse, and stayed within $0.2$ on the other two.

\subsection{From one label per class to a tenth of the stream}\label{sec:sweep}
With one label per class the graph carries nearly all the information, and with every label
known it carries little that the labels do not. Between them the order of the methods can change.
Table~\ref{tab:sweep} follows six of them from 1 label per class to 600, which is a tenth of
the stream, at a reservoir of $16{,}384$. We stop there. A stream on which most
arrivals come labeled is a different problem. Under each mean is the range over the ten seeds, since how much
one draw of the labels decides also depends on their number.

Two methods use the labeled points alone. One is LightGBM as above. The other is ridge regression
with the kernel $\exp(-2d^2/m)$, $m$ the median squared distance between labeled
points, and ridge $0.1$. Neither value was tuned. It is included because the ridge readers of the forest are not
the strongest form of ridge once labels are many.

\begin{table}[!htbp]
\centering\small
\begin{tabular}{@{}llccccc@{}}
\toprule
 & Labels per class & 1 & 5 & 20 & 100 & 600\\
 & Share of the stream & $0.02\%$ & $0.08\%$ & $0.33\%$ & $1.7\%$ & $10\%$\\
\midrule
KMNIST & Pooled ridge & 18.48 & 27.60 & 36.45 & 48.27 & 69.51\\
 & & {\scriptsize 14.6--23.4} & {\scriptsize 25.1--29.7} & {\scriptsize 34.2--38.7} & {\scriptsize 46.7--49.5} & {\scriptsize 69.0--70.5}\\
 & Gaussian ridge & 24.32 & 44.30 & 63.03 & 78.29 & \textbf{87.50}\\
 & & {\scriptsize 17.8--32.6} & {\scriptsize 39.3--50.2} & {\scriptsize 60.1--65.8} & {\scriptsize 76.9--79.8} & {\scriptsize 86.5--88.1}\\
 & LightGBM & 10.00 & 30.40 & 51.88 & 68.81 & 81.26\\
 & & {\scriptsize 10.0--10.0} & {\scriptsize 25.1--34.0} & {\scriptsize 49.2--53.7} & {\scriptsize 66.9--70.6} & {\scriptsize 80.5--82.0}\\
 & Four, exhaustive & 24.58 & 41.47 & 60.25 & 76.06 & 85.53\\
 & & {\scriptsize 18.5--32.6} & {\scriptsize 36.0--45.2} & {\scriptsize 58.2--62.7} & {\scriptsize 74.6--78.1} & {\scriptsize 84.6--86.4}\\
 & \code{localPoisson} & 44.02 & 63.70 & 74.05 & 79.03 & 80.51\\
 & & {\scriptsize 36.4--49.6} & {\scriptsize 54.2--69.9} & {\scriptsize 72.4--76.2} & {\scriptsize 75.2--80.6} & {\scriptsize 79.5--81.8}\\
 & \rcfself & \textbf{44.69} & \textbf{65.80} & \textbf{76.59} & \textbf{82.42} & 85.44\\
 & & {\scriptsize 38.0--50.5} & {\scriptsize 57.9--71.1} & {\scriptsize 75.2--78.0} & {\scriptsize 80.1--84.0} & {\scriptsize 84.2--86.4}\\
\midrule
Fashion & Pooled ridge & 30.74 & 44.07 & 53.09 & 62.47 & 77.13\\
 & & {\scriptsize 26.8--34.0} & {\scriptsize 42.5--47.0} & {\scriptsize 51.9--55.2} & {\scriptsize 61.5--63.7} & {\scriptsize 76.7--77.6}\\
 & Gaussian ridge & 39.21 & 58.72 & 71.75 & \textbf{79.19} & \textbf{83.68}\\
 & & {\scriptsize 29.4--43.9} & {\scriptsize 56.6--62.8} & {\scriptsize 69.7--73.6} & {\scriptsize 78.6--79.8} & {\scriptsize 83.4--84.1}\\
 & LightGBM & 10.00 & 46.39 & 64.98 & 77.19 & 82.70\\
 & & {\scriptsize 10.0--10.0} & {\scriptsize 42.4--48.9} & {\scriptsize 63.4--66.8} & {\scriptsize 76.2--77.9} & {\scriptsize 82.4--83.0}\\
 & Four, exhaustive & 39.65 & 56.52 & 68.39 & 76.68 & 81.06\\
 & & {\scriptsize 30.1--44.6} & {\scriptsize 54.0--59.1} & {\scriptsize 67.1--69.4} & {\scriptsize 76.1--77.2} & {\scriptsize 80.4--81.4}\\
 & \code{localPoisson} & \textbf{57.39} & 69.01 & 73.22 & 77.30 & 78.11\\
 & & {\scriptsize 41.4--64.5} & {\scriptsize 64.7--71.8} & {\scriptsize 71.7--75.1} & {\scriptsize 76.0--79.0} & {\scriptsize 77.6--78.8}\\
 & \rcfself & 56.72 & \textbf{70.89} & \textbf{75.17} & 78.01 & 80.05\\
 & & {\scriptsize 41.3--61.2} & {\scriptsize 66.7--73.4} & {\scriptsize 73.8--76.6} & {\scriptsize 77.1--78.9} & {\scriptsize 79.6--80.7}\\
\midrule
MNIST & Pooled ridge & 30.29 & 44.85 & 54.68 & 66.33 & 86.80\\
 & & {\scriptsize 26.8--34.8} & {\scriptsize 43.4--47.2} & {\scriptsize 53.5--57.0} & {\scriptsize 65.5--67.7} & {\scriptsize 86.2--87.2}\\
 & Gaussian ridge & 43.82 & 73.57 & 88.85 & 94.99 & \textbf{97.46}\\
 & & {\scriptsize 38.5--49.3} & {\scriptsize 69.5--76.7} & {\scriptsize 87.8--89.7} & {\scriptsize 94.5--95.4} & {\scriptsize 97.3--97.5}\\
 & LightGBM & 9.80 & 53.67 & 77.70 & 89.94 & 95.11\\
 & & {\scriptsize 9.8--9.8} & {\scriptsize 48.4--59.4} & {\scriptsize 75.4--79.0} & {\scriptsize 89.7--90.5} & {\scriptsize 94.8--95.3}\\
 & Four, exhaustive & 44.07 & 68.84 & 84.46 & 92.64 & 95.96\\
 & & {\scriptsize 39.1--49.8} & {\scriptsize 65.7--73.5} & {\scriptsize 83.4--86.2} & {\scriptsize 92.0--93.0} & {\scriptsize 95.8--96.3}\\
 & \code{localPoisson} & 89.03 & \textbf{94.53} & \textbf{95.65} & \textbf{95.87} & 96.06\\
 & & {\scriptsize 84.3--93.2} & {\scriptsize 93.2--95.2} & {\scriptsize 95.4--95.9} & {\scriptsize 95.6--96.3} & {\scriptsize 95.8--96.3}\\
 & \rcfself & \textbf{91.70} & 94.34 & 95.32 & 95.57 & 95.87\\
 & & {\scriptsize 88.3--95.2} & {\scriptsize 93.5--95.6} & {\scriptsize 94.9--95.7} & {\scriptsize 95.1--96.3} & {\scriptsize 95.7--96.0}\\
\bottomrule
\end{tabular}
\caption{Accuracy in percent as labels are added, the mean over seeds 17 to 26 and below it the worst and the best seed.
Reservoir of $16{,}384$ and the features of Table~\ref{tab:draws}. The highest mean for each data set and number of labels is in bold.}
\label{tab:sweep}
\end{table}

\paragraph{Who is ahead.} With 1, 5 and 20 labels per class a reader of the graph has the highest mean on every data set, and
with 600 the Gaussian ridge has. At 5 and 20 labels the worst seed of \rcfself{} is above the best of the Gaussian ridge
on all three sets, and at 600 the reverse holds. The order changes between 20 and 100 labels on Fashion and between 100 and 600
on KMNIST and MNIST. With $1{,}000$ labels, under two percent of the stream, the graph still leads on KMNIST by $4.1$ points.
LightGBM passes \rcfself{} only on Fashion and only at 600. At 600 the four-neighbor vote is level with
\rcfself{} on KMNIST and MNIST, within $0.1$ point, and above it on Fashion.

The graph readers gain little from late labels. From 100 to 600 labels per class \rcfself{} gains $3.0$, $2.0$ and $0.3$ points on
KMNIST, Fashion and MNIST, and the Gaussian ridge $9.2$, $4.5$ and $2.5$. Both graph readers fix the strength of each source
in advance. Ridge fits the coefficients of all labels together, so it can correct one label by another.

\paragraph{Boxes and distances.} The pooled ridge is behind the Gaussian ridge in every column. With 600 labels per class the gap is
$18.0$ points on KMNIST, $6.6$ on Fashion and $10.7$ on MNIST. The vote of the four nearest labeled points by exact distance has no
solve at all, and it closes $16.0$, $3.9$ and $9.2$ of these points. Two points that share a box look equally close to a box kernel wherever they
lie in it. The remaining $2.0$, $2.6$ and $1.5$ points come with the smooth kernel and the joint solve, which these runs do not
separate. The forest is a good source of candidates and a coarse measure of distance. The bandwidth of
neither kernel was tuned.

\paragraph{Directions and draws.} The lead of \rcfself{} over \code{localPoisson} on KMNIST grows with the labels, from $0.7$ points with one
to $4.9$ with 600. On Fashion it is $0.7$ to $2.0$ from five labels on, and on MNIST it is slightly negative from five on. The range over the seeds falls quickly.
That of \rcfself{} is $12.5$, $19.9$ and $6.9$ points on KMNIST, Fashion and MNIST with one label per class, and $2.8$, $2.8$ and
$0.8$ with twenty. Two hundred labels in a stream of $60{,}000$ thus remove most of the dependence on which labels were drawn.

\subsection{After the walk the classifiers nearly agree}\label{sec:agree}
We now send every reader through \code{RCFDirected} at every number of labels, on the runs of Table~\ref{tab:sweep}. Thirteen readers do not use
the neighbor graph, among them LightGBM and the Gaussian ridge, which do not use the forest. The walk takes ten steps on average,
$\gamma=0.9$, or a hundred, $\gamma=0.99$. We report both lengths and select neither. They were fixed before the sweep, after smaller trials on
MNIST and Fashion that scored the same test images.

\begin{table}[!htbp]
\centering\small
\begin{tabular}{@{}llrrrrr@{}}
\toprule
 & Labels per class & 1 & 5 & 20 & 100 & 600\\
\midrule
\multicolumn{7}{@{}l}{\emph{Highest mean less lowest mean, eleven readers}}\\
KMNIST & its own answers & 18.7 & 18.5 & 26.9 & 30.1 & 18.1\\
 & ten steps & 12.4 & 16.1 & 7.8 & 3.4 & 4.3\\
 & a hundred steps & 10.5 & 15.4 & 7.5 & 3.7 & 5.0\\
Fashion & its own answers & 40.7 & 19.7 & 19.4 & 17.1 & 6.9\\
 & ten steps & 11.1 & 10.4 & 2.0 & 2.2 & 3.1\\
 & a hundred steps & 8.2 & 8.3 & 1.2 & 2.6 & 3.2\\
MNIST & its own answers & 49.0 & 30.7 & 34.8 & 28.9 & 10.8\\
 & ten steps & 25.8 & 13.7 & 1.7 & 0.5 & 0.6\\
 & a hundred steps & 20.9 & 5.6 & 0.8 & 0.5 & 0.8\\
\midrule
\multicolumn{7}{@{}l}{\emph{All thirteen readers, ten steps against their own answers}}\\
\multicolumn{2}{@{}l}{Paired runs improved, of 390} & 372 & 380 & 390 & 390 & 356\\
\multicolumn{2}{@{}l}{Standard deviation smaller, of 39} & 0 & 8 & 18 & 34 & 31\\
\multicolumn{2}{@{}l}{Mean above \rcfself, of 39} & 0 & 0 & 1 & 19 & 15\\
\bottomrule
\end{tabular}
\caption{What \code{RCFDirected} does to the differences between classifiers, in percentage points, and to single runs. The upper part omits the tree clamp and the tree
Poisson reader, see the text. The last line compares with the better of the two lengths for \rcfself.}
\label{tab:agree}
\end{table}

\begin{table}[!htbp]
\centering
\setlength{\tabcolsep}{3.2pt}\scriptsize
\begin{tabular}{@{}lrrr@{\hspace{7pt}}rrr@{\hspace{7pt}}rrr@{\hspace{7pt}}rrr@{\hspace{7pt}}rrr@{}}
\toprule
 & \multicolumn{3}{c}{1} & \multicolumn{3}{c}{5} & \multicolumn{3}{c}{20} & \multicolumn{3}{c}{100} & \multicolumn{3}{c}{600}\\
\cmidrule(lr){2-4}\cmidrule(lr){5-7}\cmidrule(lr){8-10}\cmidrule(lr){11-13}\cmidrule(lr){14-16}
 & own & 10 & 100 & own & 10 & 100 & own & 10 & 100 & own & 10 & 100 & own & 10 & 100\\
\midrule
\multicolumn{16}{@{}l}{KMNIST}\\
Tree ridge & 18.5 & 27.9 & 33.7 & 27.6 & 51.6 & 58.5 & 36.5 & 70.4 & 73.7 & 48.6 & 80.9 & 80.8 & 69.6 & 86.6 & 85.3\\
Pooled Poisson & 28.7 & 35.8 & 41.6 & 45.8 & 59.7 & 63.1 & 55.8 & 73.6 & 74.3 & 64.1 & 80.3 & 79.3 & 74.3 & 83.3 & 81.6\\
Nearest per class & 24.6 & 31.2 & 37.3 & 42.7 & 58.1 & 63.6 & 59.8 & 74.5 & 76.7 & 75.4 & 82.9 & 83.0 & 85.0 & 87.6 & 86.6\\
Four, exhaustive & 24.6 & 29.8 & 34.0 & 41.5 & 54.0 & 58.3 & 60.3 & 72.9 & 73.6 & 76.1 & 81.8 & 81.2 & 85.5 & 86.9 & 85.8\\
LightGBM & 10.0 & 40.2 & 44.0 & 30.4 & 43.5 & 48.3 & 51.9 & 66.8 & 69.2 & 68.8 & 79.6 & 79.9 & 81.3 & 86.5 & 85.3\\
Gaussian ridge & 24.3 & 30.6 & 36.3 & 44.3 & 55.1 & 58.6 & 63.0 & 72.8 & 73.7 & 78.3 & 82.1 & 81.3 & 87.5 & 87.3 & 85.9\\
\code{localPoisson} & 44.0 & 44.4 & 45.2 & 63.7 & 63.8 & 63.1 & 74.1 & 73.6 & 71.3 & 79.0 & 77.9 & 74.4 & 80.5 & 79.4 & 75.9\\
\rcfself & -- & 40.2 & 44.0 & -- & 60.3 & 65.6 & -- & 73.6 & 76.9 & -- & 82.4 & 83.2 & -- & 87.6 & 86.7\\
\midrule
\multicolumn{16}{@{}l}{Fashion}\\
Tree ridge & 30.7 & 43.7 & 50.7 & 44.1 & 63.2 & 67.6 & 53.1 & 74.3 & 75.4 & 62.6 & 79.8 & 79.0 & 77.1 & 82.3 & 80.9\\
Pooled Poisson & 50.7 & 54.7 & 57.5 & 63.3 & 68.2 & 69.6 & 68.9 & 74.9 & 74.7 & 75.2 & 78.4 & 77.0 & 78.4 & 79.9 & 78.2\\
Nearest per class & 39.7 & 46.1 & 51.9 & 55.5 & 64.6 & 68.9 & 66.1 & 74.7 & 75.9 & 74.0 & 79.5 & 79.4 & 78.7 & 82.5 & 81.3\\
Four, exhaustive & 39.7 & 45.3 & 49.7 & 56.5 & 64.5 & 66.8 & 68.4 & 74.7 & 75.0 & 76.7 & 79.9 & 79.1 & 81.1 & 82.5 & 81.2\\
LightGBM & 10.0 & 51.2 & 55.2 & 46.4 & 57.9 & 61.3 & 65.0 & 73.7 & 74.7 & 77.2 & 79.8 & 79.0 & 82.7 & 82.8 & 81.3\\
Gaussian ridge & 39.2 & 45.1 & 50.1 & 58.7 & 64.7 & 67.2 & 71.8 & 75.7 & 75.9 & 79.2 & 80.6 & 79.6 & 83.7 & 82.9 & 81.4\\
\code{localPoisson} & 57.4 & 57.5 & 58.0 & 69.0 & 69.0 & 69.1 & 73.2 & 72.8 & 71.8 & 77.3 & 75.9 & 73.0 & 78.1 & 76.5 & 73.0\\
\rcfself & -- & 51.2 & 55.2 & -- & 64.9 & 70.1 & -- & 72.8 & 75.5 & -- & 78.5 & 79.0 & -- & 82.4 & 81.3\\
\midrule
\multicolumn{16}{@{}l}{MNIST}\\
Tree ridge & 30.3 & 54.8 & 72.0 & 44.9 & 86.3 & 93.3 & 54.8 & 94.1 & 95.2 & 66.6 & 95.9 & 95.8 & 86.8 & 96.7 & 96.3\\
Pooled Poisson & 58.8 & 76.6 & 86.9 & 75.1 & 92.0 & 93.9 & 79.9 & 95.3 & 95.4 & 85.9 & 95.9 & 95.5 & 92.2 & 96.3 & 95.7\\
Nearest per class & 44.1 & 60.8 & 76.0 & 68.4 & 89.9 & 94.0 & 82.4 & 95.1 & 95.7 & 90.8 & 96.0 & 96.1 & 94.9 & 96.8 & 96.5\\
Four, exhaustive & 44.1 & 57.3 & 69.6 & 68.8 & 88.7 & 93.1 & 84.5 & 95.2 & 95.6 & 92.6 & 96.3 & 95.9 & 96.0 & 96.8 & 96.4\\
LightGBM & 9.8 & 80.2 & 90.5 & 53.7 & 78.3 & 88.4 & 77.7 & 93.6 & 94.9 & 89.9 & 96.1 & 95.8 & 95.1 & 96.9 & 96.4\\
Gaussian ridge & 43.8 & 59.7 & 74.1 & 73.6 & 89.1 & 93.3 & 88.9 & 95.3 & 95.4 & 95.0 & 96.4 & 95.9 & 97.5 & 96.9 & 96.4\\
\code{localPoisson} & 89.0 & 89.8 & 90.2 & 94.5 & 94.8 & 94.4 & 95.7 & 95.8 & 95.2 & 95.9 & 95.9 & 95.1 & 96.1 & 96.0 & 95.1\\
\rcfself & -- & 80.2 & 90.5 & -- & 90.7 & 94.0 & -- & 94.0 & 95.5 & -- & 95.5 & 95.9 & -- & 96.8 & 96.5\\
\bottomrule
\end{tabular}
\caption{Mean accuracy in percent over seeds 17 to 26, by labels per class: a classifier's own answers, and after \code{RCFDirected} with ten and with a hundred steps.
Reservoir of $16{,}384$.}
\label{tab:steps}
\end{table}

\paragraph{The choice of classifier.} Before the walk the means of eleven readers are $17$ to $35$ points apart with 20 labels per class, and also with 100. After ten
steps they are within $7.8$, $2.0$ and $1.7$ points with 20 labels on KMNIST, Fashion and MNIST, and within $3.4$, $2.2$ and $0.5$ with 100
(Table~\ref{tab:agree}). Table~\ref{tab:steps} lists the means. A ridge on boxes that had $48.6\%$ on KMNIST ends at $80.9\%$, and a Gaussian ridge that had $78.3\%$ ends at
$82.1\%$. The two readers left out are those that end lowest: after ten steps one of them is last in 14 of the 15 combinations of data set and number of labels. They were not the weakest before it, and leaving them out was decided after seeing
the results. The tree Poisson reader stays behind on KMNIST and Fashion, and with all thirteen the gap after ten steps with 100 labels is $15.2$, $8.5$ and $1.9$ points.
On MNIST with one and five labels the walk makes the tree clamp worse. A correction by averaging cannot repair answers that are wrong in the same way over a
whole neighborhood.

\paragraph{Improvement and its limit.} Ten steps improve all 780 paired runs with 20 and 100 labels, and 1{,}888 of 1{,}950 in the sweep. Apart from the tree clamp with few labels, the main exception is the best
classifier with the most labels: at 600 per class the Gaussian ridge loses $0.2$ to $0.8$ points. Adding its own answer to that of the
walk at equal weight changes this to $+0.5$ on KMNIST, $+0.2$ on Fashion and $-0.04$ on MNIST. That variant is no general remedy.
A nearest-neighbor vote is all or nothing, and the walk added to it at equal weight never changes the winner.
\code{localPoisson}, which reads the same graph already, gains less than a point at best and loses up to $1.6$ with ten steps.

\paragraph{One run.} With one label per class the walk of ten steps raises the standard deviation over the seeds in all 39 combinations of reader and data set. The accuracy is higher
and depends on which labels were drawn. With 100 labels it is smaller in 34 of 39, and with 600 in 31.

\paragraph{What the classifier adds.} The agreement has two sources. With one and five labels no corrected reader exceeds \rcfself{} after ten steps. After a hundred one does, the pooled
Poisson reader on Fashion with one label, by $57.5\%$ to $55.2\%$. With so few labels the graph and the labels decide. With 100 labels 19 of 39 exceed it after ten steps, and
with 600, 15 of 39. There the classifier contributes, and the Gaussian ridge after ten steps is the best such reader on Fashion and MNIST with 100. On KMNIST
\rcfself{} still leads.

\paragraph{The length of the walk.} A hundred steps have the higher mean in 36, 38 and 38 of 39 combinations with 1, 5 and 20 labels, and in 5 and 1 with 100 and 600. When labels
are rare, evidence has to travel. When they are near, a long walk averages across the boundary between classes. This also qualifies Table~\ref{tab:sweep}, whose walk takes 333 steps:
with 600 labels, \rcfself{} with ten steps reaches $87.6\%$ on KMNIST, level with the Gaussian ridge, and $82.4\%$ and
$96.8\%$ on Fashion and MNIST, $1.3$ and $0.7$ below it.

\paragraph{The neighbors.} The agreement rests on the short distances of the representation. We replaced the learned features by twenty Haar
coefficients of the pixels, those of largest variance on the first 4096 images, and ran \rcfself{} with 333 steps on five of
the seeds. With 100 labels per class it has $68.0\%$ on KMNIST, $71.9\%$ on Fashion and $87.7\%$ on MNIST, where LightGBM on the same
coefficients has $63.2\%$, $76.0\%$ and $89.1\%$. The walk falls below the classifier on two of the three. We did not
run \rcfd{$f$} with a classifier there. A representation can be kept, but its nearest neighbors should be ones that can be trusted.

\section*{AI use statement}
Multiple AI assistants were used in this work.

\appendix
\section{Shared ranges and representability}\label{app:ranges}
\subsection{Proof of Theorem~\ref{thm:commonranges}}
\begin{proof}
At range $r_i$ the separation probability is $\delta/r_i$.
Generate a potential path by sampling a nonseparating cut from its
conditional law at each box of range greater than $\delta$. Follow
the child containing the pair and stop at range $\delta$.
This takes finitely many steps since each continuation removes a
point. Then stop at the first successful independent separation
trial along that path. This gives the original law of the stopped
ranges. Write $r_k=\delta$ for the last potential range and
$P_{-1}=0$. Conditional on this potential path the expected answer is
\[
 \sum_{i=0}^k\left[\prod_{j<i}(1-\delta/r_j)\right]
       (P_i(0)-P_{i-1}(0))
 =\sum_{i=0}^k(P_i(\delta)-P_{i-1}(\delta))=f(\delta).
\]
Indeed $P_i-P_{i-1}$ is a multiple of $\prod_{j<i}(x-r_j)$.
For uniqueness put the points $0,r_m,\ldots,r_0$ on a line in
weighted units and follow $0,r_m$. The full list occurs with
positive probability by peeling off the largest point each time.
Every other list is shorter. Induction from two points forces the
answer on the full list.

The increment at step $i$ is
$(-1)^i(\prod_{j<i}r_j)f[r_0,\ldots,r_i]$, with brackets denoting
a divided difference. The mean value theorem for divided differences
gives the required sign, including the last increment to one upon
adjoining zero by continuity. Conversely every decreasing list
occurs on a line, so coalescing its positive arguments gives the
derivative signs. Summing the nonnegative increments times the
outer products of descendant indicators proves the matrix claim.
\end{proof}

\subsection{Representable kernels on fixed partitions}\label{sec:limits}

Fix the cuts and allow arbitrary nonnegative increments subject
to a unit diagonal. A frontier meets every root-to-leaf
path exactly once. Write $Q_\pi(i,j)=\one\{i,j\text{ share a cell of }\pi\}$.
\begin{proposition}[Convex hull of frontier kernels]\label{prop:frontier}
On a fixed tree the attainable kernels are precisely the convex hull
of its frontier matrices $Q_\pi$. For trees of prescribed probabilities
$p_b$, take the weighted sum of their respective convex hulls. If
the probabilities may also be chosen, take the convex hull of the
union. Every such $K$ has $d_{ij}=1-K_{ij}$ a pseudometric.
\end{proposition}
\begin{proof}
Draw one uniform threshold on $[0,1]$ and stop each path at the
first affinity reaching it. The chance that $i,j$ stop together is
$\phi_{\lca(i,j)}$. Conversely a frontier places unit increments
at its cells and zero elsewhere. Convex combinations preserve
nonnegativity and unit path sums. Each $1-Q_\pi(i,j)$ is the
indicator of separation by a partition, hence satisfies the triangle
inequality. Take expectations.
\end{proof}

\paragraph{Decision equivalence under kernel approximation.}
On a star with three leaves let $K$ have diagonal one, center-to-leaf
affinities $1/2$ and zero leaf-to-leaf affinities. It is positive
definite by the Schur complement $1-3/4>0$, and $1-K$ satisfies all
triangle inequalities. Yet every partition mixture $Q$ satisfies
\[
 \sum_{i=1}^3 Q_{0i}-\sum_{1\le i<j\le3}Q_{ij}\le1 .
\]
If $r$ leaves share the center's cell, the left side for that partition
is at most $r-\binom r2$. Taking expectations proves the inequality.
The value for $K$ is $3/2$, so even the best uniform approximation
has error at least $1/12$.

Now choose one leaf uniformly to share the center's cell and put the
others in singletons. These partitions are available, for instance,
on $0,e_1,e_2,e_3$ by cutting off the other two leaves first.
For affinity $W$ define its graph Laplacian by
$L_W=\operatorname{diag}(W\one)-W$. Then $Q=(2K+I)/3$ and
$L_Q=2L_K/3$.
Every clamped harmonic answer agrees exactly. Centered Poisson
potentials are rescaled by $3/2$ and give identical classifications.
The information needed to reproduce an operator's decisions can be
strictly less than that needed to reproduce its kernel.

\subsection{A snapshot in which an expiry changes decisions}\label{app:expiry}
Consider a snapshot containing
\[
 p=(0,0),\quad x=(1,0),\quad y=(2,0),\quad r=(4,0),\quad o=(0,2).
\]
Only $p$ and $r$ carry labels, respectively $+1$ and $-1$.
We evaluate the scores at $x,y$ before and after the unlabeled
observation $o$ expires.
A box has range equal to the sum of its side lengths. Give two points
similarity $2^{-R}$ if their smallest shared box has range $R$.
Average across two trees. In the first tree separate $r$, then
$\{p,o\}$ from $\{x,y\}$. In the second separate $o$, then $p$,
then $r$. Finish by separating the remaining pairs. These are
possible random cuts. On deletion suppress the parent of the
departing leaf and update the surviving ranges.

\begin{center}
\small
\begin{tabular}{@{}lcccc@{}}
\toprule
&\multicolumn{2}{c}{Shared ranges with $(p,r)$}
&\multicolumn{2}{c}{Mean affinities, times 128}\\
\cmidrule(lr){2-3}\cmidrule(l){4-5}
For either $x$ or $y$ & Tree 1 & Tree 2 & $p$ ($+1$) & $r$ ($-1$)\\

\midrule
Before expiry & $(4,6)$ & $(4,3)$ & 8 & 9\\
Restrict the old kernel & --- & --- & 8 & 9\\
Read the surviving boxes & $(2,4)$ & $(4,3)$ & 20 & 12\\
\bottomrule
\end{tabular}
\end{center}

Before expiry these affinities give the network of
Example~\ref{ex:zero}. There the harmonic decision at $x$ is positive
and the centered Poisson decision is negative. After the boxes are
updated the harmonic value at both $x$ and $y$ is
$(20-12)/(20+12)=1/4$, and subtracting the population mean leaves
$1/8$. Both decisions are now positive.

With targets $+1,-1$ and unit diagonal, kernel ridge at $z$ gives
\[
 \frac{K(z,p)-K(z,r)}{1+\lambda-K(p,r)}.
\]
The denominator is positive for every $\lambda>0$. Restricting the
old Gram matrix leaves both scores negative. Updating the surviving
ranges makes both positive, at the same bandwidth and for every
positive penalty. Proposition~\ref{thm:revelation} shows that one cannot in
general infer such a change from the current affinities.

\section{Quadratic reduction and pooling}\label{app:agreement}

\subsection{Constrained quadratic fits}\label{sec:agreement}

A shared prediction across trees and a shared value for two children
of a box are instances of the same constraint. Eliminating the remaining
variables first expresses its cost entirely in terms of the reported
coordinates.

Write $\|x\|_H^2=x^\top Hx$. All spaces below are finite dimensional.
Remove fixed coordinates and choose a gauge for any null directions
before forming $H$. For a graph with no ground this means working
modulo constants on each connected component and using balanced
sources. A change of gauge for classification must be reported
separately.

\begin{theorem}[Cost of agreement]\label{thm:agreement}
Let $x_*$ minimize a quadratic $E$ with positive definite Hessian $H$.
Let $A$ have independent rows. For an imposed answer $Ax=y$, put
$V=AH^{-1}A^\top$ and $d=y-Ax_*$. Then
\begin{equation}\label{eq:agreement}
 x_y=x_*+H^{-1}A^\top V^{-1}d,\qquad
 2\{E(x_y)-E(x_*)\}=\|d\|_{V^{-1}}^2 .
\end{equation}
For several problems with answers of the same dimension, write
$y_b=A_b x_{b,*}$ and $V_b=A_bH_b^{-1}A_b^\top$.
With positive weights $p_b$ summing to one, the least increase in
twice the mean energy when the answers must agree is
\begin{equation}\label{eq:sharecost}
 \sum_b p_b\|y_b-y_*\|_{V_b^{-1}}^2,\qquad
 \left(\sum_b p_b V_b^{-1}\right)y_*
 =\sum_b p_b V_b^{-1}y_b .
\end{equation}
It vanishes exactly when the original answers agree.

For several demands with the same Hessians and readouts, place one preferred answer per column
of $Y_b$ and write $Y_*$ for their common optimum computed column
by column. Put $W_b=V_b^{-1}$ and $\bar W=\sum_b p_bW_b$.
The associated Gram matrix is
\begin{equation}\label{eq:gramprice}
 \sum_b p_b Y_b^\top W_b Y_b-Y_*^\top\bar W Y_*
 =\sum_b p_b(Y_b-Y_*)^\top W_b(Y_b-Y_*)\succeq0 .
\end{equation}
Each diagonal entry prices one demand. The off-diagonal entries
measure how the disagreements on two demands align.
\end{theorem}
\begin{proof}
The displayed correction in \eqref{eq:agreement} has image $d$ under
$A$ and is $H$-orthogonal to $\ker A$. Any other feasible correction
adds a vector in that kernel. Pythagoras gives the minimum and its
cost since $2(E(x)-E(x_*))=\|x-x_*\|_H^2$. Minimize the sum of the
resulting quadratics in the common answer to obtain
\eqref{eq:sharecost}. Expand the last sum in \eqref{eq:gramprice}
and use $\sum_b p_b W_b Y_b=\bar W Y_*$.
\end{proof}

For a scalar observation $a^\top x$ the same calculation reads
\begin{equation}\label{eq:freedom}
 V_a=a^\top H^{-1}a
 =\sup_{\|z\|_H\le1}|a^\top z|^2 .
\end{equation}
For $V_a>0$, imposing a displacement of size $\epsilon$ in this
coordinate costs $\epsilon^2/(2V_a)$ in the quadratic objective with
Hessian $H$. For multiple score columns the costs add. Consistent
redundant constraints may be removed before the reduction. In the
application below the constrained coordinates are the fitted values
on the labeled occurrences.

\subsection{Pooling before and after ridge regression}
Use $P$ to select the $m$ labeled occurrences, including repetitions.
All kernels include the same query rows. Give unlabeled rows zero
weight in the loss.
On a common population let $K_b$ be the kernel of a tree, a
resolution, or any positive semidefinite feature family. Bars denote
the weighted average with weights $p_b$. For example, taking
$\phi_v=\exp(-R_v/h)$ in \eqref{eq:nested} and averaging the trees
gives the multiscale forest kernel. Write
$G_b=PK_bP^\top$, $H_b=G_b+\lambda I$ with $\lambda>0$.
The ridge field of tree $b$ is $B_b Y$ where
$B_b=K_bP^\top H_b^{-1}$. Fitting the mean kernel replaces $K_b$
and $H_b$ by their means. Averaging the fitted fields gives
$\bar B Y$.

\begin{corollary}[Effect of pooling on a query]\label{cor:pool}
Take a target column $y$ and query $x$. Use $S_b=PB_b$,
$k_b=PK_b e_x$, $w_b=H_b^{-1}k_b$, $f_b=w_b^\top y$ and
$V_b=K_b(x,x)-k_b^\top w_b$. A star denotes the corresponding
quantity for the mean kernel. Then
\begin{equation}\label{eq:pool}
 {\begin{pmatrix}
 \lambda^{-1}y^\top(S_*-\bar S)y & \bar f-f_*\\
 \bar f-f_* & V_*-\bar V
 \end{pmatrix}
 =\sum_b p_b Z_b^\top H_b Z_b\succeq0,}
 \qquad Z_b=\big[(H_b^{-1}-\bar H^{-1})y,\ w_b-w_*\big].
\end{equation}
In particular
\begin{equation}\label{eq:cross}
 |f_*-\bar f|^2\le
 \lambda^{-1}y^\top(S_*-\bar S)y\, (V_*-\bar V).
\end{equation}
\end{corollary}
\begin{proof}
In \eqref{eq:gramprice} require agreement on the whole vector
($A_b=I$) and use two demands $[y,k_b]$ with Hessian $H_b$.
Their preferred answers are $H_b^{-1}[y,k_b]$, and the common ones
are $\bar H^{-1}[y,\bar k]$. The upper left entry uses
$S_b=I-\lambda H_b^{-1}$. The lower right is the common-weight
term in the Kriging variance of \citet{companion2026anisotropic}. The
off-diagonal is the change in score. Take the determinant.
\end{proof}

A change in the score requires variation across trees in both the
dual coefficients fitting $y$ and the weights reconstructing $x$.
Even when both vary, the two deviations may be orthogonal. For classification take $y$ to be the difference
of two target columns. If each positive winning margin of the
separate fit exceeds its bound in \eqref{eq:cross} after taking
the square root, pooling preserves the winner. The statement
holds for incomplete labels and noncommuting matrices. It does
not order the corresponding test risks.

\paragraph{Sharpness for a three-leaf tree.}
Keep the query column
$k_b=(1,1)^\top/4$ fixed in both trees. Use unit diagonal, unit
penalty, equal tree weights and mutual pin affinities $1/4$ and
$3/4$. At mutual affinity $t$ the score for two positive pins is
$(1/2)/(2+t)$.
For $y=(1,1)^\top$ the second column of $Z_b$ is one quarter of
the first. Equality holds in \eqref{eq:cross} and the prediction
gap is $20/99-1/5=1/495$. At $y=(1,-1)^\top$ the first column
lies in the contrast direction and the second in the constant
direction. Each $H_b$ preserves those directions. The change
vanishes even though both diagonal terms are positive.

\paragraph{Averaging over scales.} For a single partition the fitted value in each cell is its target
sum divided by its labeled count plus $\lambda$. A uniform threshold
in $[0,1]$ applied to the increasing $\phi_v$ chooses a partition.
Averaging its kernel gives \eqref{eq:nested}, since two leaves share
a cell for a fraction $\phi_{\lca(i,j)}$ of thresholds. Averaging
the cell fits gives $\sum_{v\ni x}a_vY_v/(\lambda+\ell_v)$, where
$\ell_v$ counts labels in the box. This is exactly the same choice
of pooling, now across scales in one tree.
\paragraph{Matrix products with the pooled kernel.}
To compute the joint fit, use the $B$ trees with equal weights.
For a vector $r$ on labeled occurrences, sum its entries at their
leaves. An upward tree-pass forms $s_v=\sum_{i:v(i)\in D_v}r_i$.
A downward tree-pass accumulates $a_vs_v$ along each path. At labeled
row $i$ it returns
\[
 (G_b r)_i=\sum_{v:\,v(i)\in D_v}a_vs_v
\]
by \eqref{eq:nested}. Here $v(i)$ denotes the canonical leaf of
occurrence $i$. Average over $b$ and add $\lambda r$.
A conjugate gradient step on $(\bar G+\lambda I)\alpha=y$ now costs
$O(\sum_b(|T_b|+m))$ for one right-hand side. Reusable work arrays
need $O(m+\max_b|T_b|)$ space when processing trees in sequence.
A residual $r=y-(\bar G+\lambda I)\widehat\alpha$ bounds the score
error at a query with kernel column $k$ by
$\|k\|_2\|r\|_2/\lambda$. This follows by applying the inverse to $r$.
The iteration count and the cost of forming the current node
affinities still matter. No dense matrix is needed.

\paragraph{Storage between tree-passes.}
For a frozen tree, build the bounding boxes in postorder from all
occupied leaves. At a parent merge the coordinatewise minima and
maxima, emit the scalar range $R_v$ and reuse the two child buffers.
One scalar per node suffices for all later bandwidth choices in the
range family. The routing comparisons and parent links are retained
separately. Once the affinities are available, kernel products,
Laplacian products and the tree inverses use scalar weights and
subtree sums. None requires another pass over the input coordinates.

An entire subtree may receive no label and no query. Its geometric
extent can still determine an ancestor's weight. Its mass can still
enter the diffusion. An empty source sum permits us to skip a sum,
never to infer an empty box. Even a zero source sum need not imply a
zero field. For a joint batch the new routes change participating
masses while the retained boxes stay fixed.

\subsection{Kernel representation of successive residual fits}\label{sec:game}
Pooling constrains the coefficients across trees within a single
fit. Repeated residual fitting changes the response across stages.
For a fixed, possibly pooled, kernel $K$, selector $P$ and penalty
$\lambda$, set $G=PKP^\top$ and $M=P^\top P$. Starting at $F_0=0$, iterate
\[
 F_{j+1}=F_j+KP^\top(G+\lambda I)^{-1}(Y-PF_j).
\]
This is squared-loss boosting with a fixed smoother
\citep{buhlmann2003boosting}. Subtraction on the selected rows gives
$Y-PF_j=[\lambda(G+\lambda I)^{-1}]^jY$.
\begin{theorem}[Equivalent kernel of residual fitting]\label{thm:boostkernel}
Starting at zero, $J$ squared-loss residual corrections with $K$
give exactly one ridge fit with the same penalty on the kernel
\begin{equation}\label{eq:boostkernel}
 K_J=\sum_{j=1}^J \binom{J}{j}\lambda^{1-j}K(MK)^{j-1}.
\end{equation}
Equality holds on every routed row, including unlabeled queries.
\end{theorem}
\begin{proof}
Each summand before scaling is
$K^{1/2}(K^{1/2}MK^{1/2})^{j-1}K^{1/2}$, hence positive semidefinite.
Define $q(t)=\sum_{j=1}^J\binom{J}{j}(t/\lambda)^{j-1}$.
Then $K_JP^\top=KP^\top q(G)$ and
$Gq(G)+\lambda I=\lambda(I+G/\lambda)^J$.
The scalar identity
\[
 \frac{q(t)}{\lambda+tq(t)}
 =\frac1{\lambda+t}\sum_{i=0}^{J-1}
          \left(\frac{\lambda}{\lambda+t}\right)^i
\]
holds also at zero. Apply it to $G$ and multiply by $KP^\top$ and
$Y$ on the two sides. The sum is precisely the sequence of fits
above.
\end{proof}

At $J=2$, $K_2(x,z)=2K(x,z)+\lambda^{-1}\sum_{i\in L}K(x,i)K(i,z)$,
where $L$ lists labeled occurrences. For the forest kernel choose independently two
partitions whose co-membership matrices have expectation $K$, as
in Proposition~\ref{prop:frontier}. For a forest draw the tree independently
as well. The sum counts in expectation the labels connected to $x$
in the first partition and to $z$ in the second. Reusing the same
partition instead counts labels in the common block, zero if
$x,z$ are separated. This is a percolation interpretation of the
kernel before inversion. It requires no elapsed stream time.

\begin{example}[Two residual fits on a cycle]\label{ex:cycle}
Arrange six labeled vertices in cyclic order. Choose with equal
probability one of the two partitions into alternating adjacent
pairs, either $(12,34,56)$ or $(23,45,61)$. With $A$ the adjacency
matrix of the cycle the resulting partition kernel is $K=I+A/2$.
All six vertices appear once among the pins, so
$K_2=2K+K^2/\lambda$ by Theorem~\ref{thm:boostkernel}. Its diagonal,
adjacent and distance-two entries are respectively
\[
 d=2+\frac{3}{2\lambda},\qquad
 a=1+\frac{1}{\lambda},\qquad b=\frac{1}{4\lambda}.
\]
Every co-membership kernel $Q$ satisfies
$Q_{12}+Q_{23}\le 1+Q_{13}$ by transitivity within each partition.
For $Q=K_2/d$ we have instead
\[
 Q_{12}+Q_{23}-1-Q_{13}
 =\frac{2a-d-b}{d}=\frac{1}{4\lambda d}>0 .
\]
Thus even a common rescaling to unit diagonal cannot represent
this equivalent kernel by a distribution over partitions. The
term $K^2$ permits a path through vertex 2 using two different
partitions. Neither partition puts all three vertices together.
This is a statement about the equivalent kernel, independent of
the targets and of whether some other kernel duplicates the decisions.
\end{example}

The second round changes a labeled mode of eigenvalue $t$ by a
multiplier $\lambda t/(\lambda+t)^2$, largest at $t=\lambda$.
If $G=cI$, every query score vector is merely rescaled by the same
positive number. With different positive eigenvalues a single
penalty generally cannot mimic the change. Matching one mode needs
$\lambda'=\lambda^2/(t+2\lambda)$. This suggests measuring the
spectrum and changed decisions together. Holding the kernel fixed
is essential. A new pruning chosen from residuals can change it.

\subsection{Fitting in stages}\label{sec:stages}
The exact boundary reduction requires solving an extension problem
for every retained coordinate. An approximate extension is useful
if its effect on the reduced objective can be certified. Let $P$ be
a $b$ by $r$ membership matrix assigning each pin to one of $r$
nonempty groups. Start with any $X_0$ satisfying $(X_0)_A=P$.
For the graph case require $X_0\one_r=\one_n$. One choice is the
degree-weighted mean of the separate harmonic extensions on the
trees. Improve all columns together by
\begin{equation}\label{eq:traceupdate}
 (X_{k+1})_A=P,\qquad
 (X_{k+1})_U=(X_k)_U-M^{-1}(QX_k)_U,\qquad C_k=X_k^\top QX_k,
\end{equation}
where $0\prec Q_{UU}\prec 2M$ and $M$ is symmetric. For the graph
use $M=D_{UU}$, $D=\operatorname{diag}(W\one)$, with $W\succeq0$ the
forest affinity including its diagonal. Then $L_{UU}\preceq D_{UU}$.
Each free row takes one shared weighted average. No change is made
to the stored trees. For a general precision the iteration describes
an approximation to the extension. It need not be the least expensive
implementation of the Gram solve.

\begin{theorem}[Monotonicity under boundary-preserving refinement]\label{thm:trace}
Write $\|F\|_Q^2=\tr(F^\top QF)$. Under the conditions above,
$X_k\to HP$ and
\[
 C_k=P^\top BP+\left(X_k-HP\right)^\top Q\left(X_k-HP\right),
 \qquad C_k\succeq C_{k+1}\succeq P^\top BP .
\]
The same coordinates give the following two monotone approximations.

\emph{Ridge.} For $\lambda>0$, let $F_*$ minimize
$\mathcal R(F)=\tfrac12\|F_A-Y\|_F^2+\tfrac\lambda2\|F\|_Q^2$.
Put $T=P^\top Y$, $D_k=P^\top P+\lambda C_k$. Then
\begin{align}
 F_k&=X_kD_k^{-1}T, \label{eq:compressedridge}\\
 2\{\mathcal R(F_k)-\mathcal R(F_*)\}
 &=\tr\!\left[Y^\top(I+\lambda B)^{-1}Y-T^\top D_k^{-1}T\right].
 \label{eq:ridgegap}
\end{align}

\emph{Current.} For $Q=L$ connected and $\one_b^\top S_A=0$ put
$Z=P^\top S_A$ and $G_*=L^\dagger S$. Then
\begin{align}
 G_k&=JX_k C_k^\dagger Z,\label{eq:compressedcurrent}\\
 \|G_*-G_k\|_L^2
 &=\tr\!\left[S_A^\top B^\dagger S_A-Z^\top C_k^\dagger Z\right].
 \label{eq:currentgap}
\end{align}
Both errors are nonincreasing in $k$. For $P=I_b$ both tend to zero.
For a fixed grouping the limits are the best fits with boundary
values constant within each group.
\end{theorem}
\begin{proof}
Put $V_k=X_k-HP$. Its boundary vanishes, giving the first identity
by orthogonality. In $M^{1/2}$ coordinates each interior column is
multiplied by $I-M^{-1/2}Q_{UU}M^{-1/2}$. The eigenvalues are
strictly inside $(-1,1)$. In the same eigenbasis the energy is a
positive weighted sum of squares. Apply this contraction to $V_k a$
for every $a$ to get the matrix ordering.

Substituting $F=X_k V$ into $\mathcal R$ gives Hessian $D_k$ and
linear term $T$ in the reduced problem. Completing the square gives
\eqref{eq:ridgegap} by comparison with $H$ and $P=I_b$.
For currents minimize
$\tfrac12\|G\|_L^2-\tr(G^\top S)$ on $G=JX_k V$. Centering leaves
both terms unchanged. The reduced Hessian is $C_k$ and the linear
term is $Z$. Since $X_k\one_r=\one_n$ and $P$ has full column
rank, $\ker C_k=\operatorname{span}\{\one_r\}$. Also $\one_r^\top Z=0$.
Completing the square on the contrast space gives
\eqref{eq:currentgap}. Inversion reverses the matrix order on the
respective positive definite spaces. The limit follows from
\eqref{eq:boundary}.
\end{proof}

The spaces spanned by successive $X_k$ need not be nested. The
fixed boundary is what allows comparison. The result orders errors
in the stated objectives. It gives no ordering of test accuracy.
Smoothing a basis before solving a smaller problem also occurs in
algebraic multigrid \citep{xu2017amg}. Here the boundary identifies
what one coordinate must continue to mean as the basis changes.

\paragraph{Basis refinement and residual fitting.}
A stage may improve the extension through \eqref{eq:traceupdate} or
fit the residual while holding the current basis $X_k$ fixed.
Set $A_k=X_kD_k^{-1}P^\top$ and $T_k=PD_k^{-1}P^\top$. With unit
steps from zero, $j$ residual fits give
\begin{equation}\label{eq:twoclocks}
 F_{k,j}=A_k\sum_{\ell=0}^{j-1}(I-T_k)^\ell Y,\qquad
 Y-(F_{k,j})_A=(I-T_k)^jY .
\end{equation}
Subtract one fitted response to verify the recurrence. Since
$0\preceq T_k\preceq I$, the residual contracts on its range.
If two labels need opposite corrections within a group, their
contrast is in $\ker P^\top$ and survives every round. With
$P=I_b$ and the exact covariance extension this is precisely the
multistage ridge of Theorem~\ref{thm:boostkernel}. Improving a
basis, repeating a fit and adding a coordinate are three ways to spend
additional computation.

\begin{corollary}[Currents along the ridge path]\label{cor:ridgecurrent}
Take $Q=L$ and $S_A=Y-\one_b\bar y^\top$ with
$\bar y^\top=\one_b^\top Y/b$. Fix any extension stage $k$,
including equilibrium, and any grouping $P$. For the residual
ridge fits \eqref{eq:twoclocks} with penalty $\lambda$,
\begin{equation}\label{eq:penaltylimit}
 {\quad
 \lim_{\lambda\to\infty,\ j/\lambda\to0}
       \frac{\lambda}{j} J F_{k,j}=G_k ,
 \qquad
 \lim_{j\to\infty} F_{k,j}=X_k(P^\top P)^{-1}P^\top Y
 \quad(\lambda\ \text{fixed}).\quad}
\end{equation}
Here $j\ge1$. The first limit gives the electrical correction,
including when the groups have unequal sizes. At a strict winning
margin it eventually gives the same decision. The second extends
the group means.
\end{corollary}
\begin{proof}
Write $N=P^\top P$, $V=PN^{-1/2}$ and $B'=N^{-1/2}C_kN^{-1/2}$.
Then $V^\top V=I$ and
\[
 F_{k,j}=X_kN^{-1/2}g_{\lambda,j}(B')V^\top Y,\qquad
 g_{\lambda,j}(s)=1-\left(\frac{\lambda s}{1+\lambda s}\right)^j .
\]
This follows by summing \eqref{eq:twoclocks} on the columns of $V$.
At fixed penalty the multiplier tends to one. For $s>0$ and
$j/\lambda\to0$, $(\lambda/j)g_{\lambda,j}(s)\to 1/s$.
The null vector $N^{1/2}\one_r$ is extended to $\one_n$ and
removed by $J$. The target mean lies entirely in this direction.
For the remaining term $v=N^{-1/2}(B')^\dagger N^{-1/2}Z$ solves
$C_kv=Z$ since $\one_r^\top Z=0$. It can differ from $C_k^\dagger Z$
only by constant columns, also removed by $J$ after extension.
\end{proof}

\subsection{Error from combining labels within a class}\label{sec:newcoordinate}
For one-hot labels put $P=Y$. At equal counts $m$ per class,
$S_A=Y-\one_b\one_c^\top/c$ gives
$Z=m(I_c-\one_c\one_c^\top/c)$. The winning class in
\eqref{eq:compressedcurrent} can therefore be read from $JX_kC_k^\dagger$.
With $c=10$ the response has ten rows even if thousands of labels
are available. The resulting approximation error measures the cost of this reduction.

At convergence write $G=G_\infty$ for the grouped solution
and $R=S-LG$. Then
\begin{equation}\label{eq:unexplained}
 R_U=0,\qquad P^\top R_A=0.
\end{equation}
The first assertion is harmonicity. The second follows from the
reduced normal equations. A group can receive its prescribed total
current even if individual pins receive too much or too little.
The residual within a group determines the reduction in energy
available from separating a subset of its pins.
\begin{corollary}[Energy reduction from splitting a group]\label{cor:splitcharge}
Let $D$ be a nonempty proper subset of one group of pins and
$r_D=\sum_{i\in D}R_i$ a row vector. Set $h=H\one_D$, with
$\one_D$ indexed by pins. Splitting the group at $D$ and refitting
reduces the Poisson objective by at least
\[
 \frac{\|r_D\|_2^2}{2h^\top L h}
 \ \geq\ \frac{\|r_D\|_2^2}{2\sum_{i\in D}d_i}.
\]
\end{corollary}
\begin{proof}
The enlarged space contains $G+Jha^\top$ for every vector $a$.
The linear gain is $r_Da$ by \eqref{eq:unexplained} and the
quadratic cost is $h^\top Lh\,\|a\|_2^2/2$. Optimize over $a$.
Extending the indicator by zero at all unlabeled vertices costs
the cut of $D$ in squared energy. The harmonic extension costs
no more, and the cut is at most the sum of the degrees.
\end{proof}

Intersect the pins of one group with every box of a tree. For
fixed residuals and degrees, one bottom-up tree-pass adds the two
quantities in the upper bound. Only a selected split needs a new
extension. If the boxes distinguish all pins down to singletons,
a nonzero residual exposes a profitable split. At most $b-r$
splits recover the uncompressed boundary. If two pins always
share a route, a box may be unable to expose their disagreement.

The corresponding ridge calculation uses
$R^{\rm rid}_A=Y-F_A-\lambda(QF)_A$ at the grouped optimum.
A split along $h$ saves at least
\[
 \frac{\|\sum_{i\in D}R^{\rm rid}_i\|_2^2}
 {2(|D|+\lambda h^\top Qh)}.
\]
This follows by the same scalar minimization, now including the
squared loss at the pins. The degree bound above uses a graph
Laplacian and need not hold for a general inverse covariance.

Section~\ref{sec:kernelcurrent} treats the related case where the
unlabeled population determines the quadratic penalty and only the
linear source is supplied by labels. Appendix~\ref{sec:sources}
derives a residual certificate from individual tree inverses and
gives its computational cost.

\section{Source models and computational certificates}\label{app:sources}

\subsection{Multimodality of a class mean}\label{sec:modes}
A kernel mean is the source formula of Proposition~\ref{prop:kernelcurrent} without a penalty on values. It treats every label of a class alike.
Write $\phi$ for the feature map of $K$. A class mean $\mu_c$ in
feature space gives the score
\[
 \langle\phi(x),\mu_c\rangle
 =\frac{1}{|A_c|}\sum_{i\in A_c} K(x,x_i).
\]
A localized kernel can produce two peaks from this one vector. For
example, let two disjoint boxes have orthogonal unit feature vectors and
let a class have nine labels in one box and one in the other.
The scores in the two boxes are $9/10$ and $1/10$. The rare style
survives, but its frequency discounts its evidence. A forest box
similarity need not integrate to one in input space, so we use the
score as a similarity without assuming a probability density.

If we split the class into groups with means $\mu_{cm}$, averaging
with the observed proportions recovers exactly the same vector.
A split matters if we change what a group can contribute. For example,
with positive weights summing to one within a class, use
\[
 g_c(x)=\tau\log\sum_m \pi_{cm}
       \exp\big(\langle\phi(x),\mu_{cm}\rangle/\tau\big),\qquad \tau>0.
\]
As $\tau$ grows this tends to the weighted mean score. As $\tau$
decreases to zero it tends to the largest inner product. Nearest
prototype in squared distance additionally requires subtracting
$\|\mu_{cm}\|^2/2$ from each inner product, unless the norms agree.
This is one possible change of readout. Appendix~\ref{sec:newcoordinate}
asks when the currents themselves need another coordinate. No experiment here uses it.

\subsection{Residual certificates from tree-passes}\label{sec:sources}
The common field requires a pooled solve. Each constituent tree,
however, admits an exact inverse. This gives a way to bound the
error of the pooled answer from the same data structure.
Fix one tree. Its distinct live vectors $i$ have multiplicities $n_i$,
a vertex $v$ has mass $M_v=\sum_{i\in D_v}n_i$, and $a_v\ge0$ is the
increment of \eqref{eq:nested}. Put
\[
 \eta_v=\sum_{u\succeq v}a_uM_u ,
\]
the sum over $v$ and its ancestors. Give each vector a source
$\sigma_i\in\R^C$ with $\sum_i\sigma_i=0$, write
$S_v=\sum_{i\in D_v}\sigma_i$ and $\bar s_v=S_v/M_v$, and for
$\kappa\ge0$ consider
\begin{equation}\label{eq:sourceenergy}
 \mathcal E_\sigma(f)=\frac14\sum_{i,j}n_in_jK_{ij}\|f_i-f_j\|^2
 +\frac\kappa2\sum_in_i\|f_i\|^2-\sum_i\sigma_i^\top f_i .
\end{equation}
Its stationarity condition is $n_i\big((L_K+\kappa)f\big)(i)=\sigma_i$,
with $(L_Kf)(i)=\sum_jn_jK_{ij}(f_i-f_j)$. Sources enter on the right
and no value is prescribed anywhere.

\begin{proposition}[The source field of one tree]\label{prop:sourcefield}
Suppose $\kappa>0$, or $\kappa=0$ and $\eta_v>0$ at every internal
vertex and at every leaf holding two or more distinct vectors. Then
$\mathcal E_\sigma$ has a minimizer, unique when $\kappa>0$ and unique
up to an additive constant when $\kappa=0$. Fix the constant by
$\sum_in_if_i=0$. Its $n$-weighted box means $F_v$ satisfy
\begin{equation}\label{eq:sourcemeans}
 F_{\rm root}=\bar s_{\rm root}/\kappa\ \ (\text{zero if }\kappa=0),\qquad
 F_v=F_{\parn(v)}+\frac{\bar s_v-\bar s_{\parn(v)}}{\eta_{\parn(v)}+\kappa},
\end{equation}
For a singleton leaf $a$ use $f_i=F_a$. Otherwise use $f_i=F_a+(\sigma_i/n_i-\bar s_a)/(\eta_a+\kappa)$.
One upward tree-pass for $(M_v,S_v)$ and one downward tree-pass for
$(\eta_v,F_v)$ compute the field in $O(C|T|)$ work, counting attached rows in $|T|$.
\end{proposition}

\begin{proof}
A box $u$ contributes $a_uM_u(f_i-F_u)$ to $(L_Kf)(i)$ for each
$i\in D_u$, by \eqref{eq:nested}. A contrast constant on the two
children of $v$, zero outside $v$ and of weighted mean zero on $v$,
therefore sees only $v$ and its ancestors. Its eigenvalue is
$\eta_v$. Nested contrasts are orthogonal because the larger is
constant on the smaller, and disjoint contrasts have disjoint
support. Together with constants and the within-leaf mean-zero
spaces they span by successively subtracting child and parent
averages. The latter spaces have eigenvalue $\eta_a$ at leaf $a$.
Divide each component of $\sigma_i/n_i$ by its eigenvalue plus
$\kappa$ and add the successive differences of means along the path.
This gives \eqref{eq:sourcemeans}. A singleton leaf needs no final
contrast. Counting both vertices and their observation rows gives
the work bound.
\end{proof}

Route a passive query $q$ to leaf $s$. It can take the leaf mean
or average the field with its own affinities.

\begin{corollary}[A source field read on one route]\label{cor:sourceroute}
For $\eta_s>0$ the passive read and the box read of the field of
Proposition~\ref{prop:sourcefield} at $q$ are
\begin{equation}\label{eq:sourceread}
 f(q)=\frac{1}{\eta_s}\sum_{u\text{ on the route to }s}a_uM_uF_u,
 \qquad F_s .
\end{equation}
Both depend only on $M_u$, $S_u$ and $a_u$ at the vertices of the route.
On a maintained tree that keeps the mass and class sums of each box, a read costs
$O(C\,\mathrm{depth})$ beyond the ranges of the route's boxes, and
with node-local increments, an update affects only the changed paths. A bandwidth shared by all nodes may require recomputing weights on other routes. No field is stored.
\end{corollary}
\begin{proof}
The star energy of the free vertex is minimized at
$f(q)=\sum_in_iK(q,i)f_i/\sum_in_iK(q,i)$. Exchanging the sums gives
$\sum_in_iK(q,i)f_i=\sum_ua_u\sum_{i\in D_u}n_if_i=\sum_ua_uM_uF_u$,
and $\sum_ua_uM_u=\eta_s$. By \eqref{eq:sourcemeans}, $F_u$ uses
$\bar s$ and $\eta$ at $u$ and its ancestors alone.
\end{proof}
\subsection{Coupling through a common field}

On common unit-mass rows let each $L_b$ be the Laplacian of a connected graph and
work on $\one^\perp$. For a balanced column $s$ write
$f_b=L_b^\dagger s$, $f_*=\bar L^\dagger s$. Requiring the fields
themselves to agree in \eqref{eq:sharecost}, with Hessians $L_b$
and common linear term $-s^\top f$, gives
\begin{equation}\label{eq:sourcepool}
 s^\top\left(\sum_b p_b L_b^\dagger-\bar L^\dagger\right)s
 =\sum_b p_b\|f_b-f_*\|_{L_b}^2 .
\end{equation}
Here the inverse appears with a positive sign. In \eqref{eq:pool}
the fitted operator contains a negative inverse. The same theorem
explains the two orders. The fast separate inverses remain useful
as a preconditioner for the common field.
\paragraph{A stopping criterion for refinement.}
Even before the extension has converged we have an upper bound.
Let $R=S-LG_k$ on \emph{all} vertices. For $L=\sum_t p_t L_t$ with
each constituent connected on the same vertices,
\begin{equation}\label{eq:forestcertificate}
 \|G_*-G_k\|_L^2
   =\tr(R^\top L^\dagger R)
   \leq\sum_t p_t\tr(R^\top L_t^\dagger R)=:U_k .
\end{equation}
On $\one^\perp$ the left side is the maximum over $V$ of
$2\tr(R^\top V)-\|V\|_L^2$. Letting each tree take its own maximum
gives the bound. The tree inverses use the Haar calculation of
Appendix~\ref{sec:sources}. If $G_k$ has margin $m_i$ at vertex $i$,
put $z_i=Je_i$. Cauchy--Schwarz certifies agreement with the
full Poisson decision whenever
\[
 m_i^2>2U_k \sum_t p_t z_i^\top L_t^\dagger z_i .
\]
Indeed evaluation of a class contrast has squared dual norm
$2z_i^\top L^\dagger z_i$ and the same variational bound applies.
The bound certifies agreement with the specified model. It provides
no bound on that model's error relative to unobserved labels.

\paragraph{Computational cost at a fixed state.}
For $n$ participating vertices and $r$ columns, storing a field
takes $O(nr)$ numbers. A block multiply takes $O(r)$ work per
visited vertex or tree node, including the route entries in each
tree. Forming $C_k$ from $X_k,LX_k$ costs $O(nr^2)$ by direct
summation, and a dense contrast solve costs $O(r^3)$. For an
interior iteration the product $LX_k$ is already available.
Small eigenvalues of the response can amplify roundoff. Fix the
constant explicitly, check the residual on the original graph and
report an unresolved decision if the required accuracy is unavailable.
All statements concern a frozen forest. Changing the population may
invalidate the extension, the reduced solve and its certificate.

\section{Approximate participation and hierarchical realizations}

\subsection{Stability under approximate overlap matching}\label{sec:batchcertificate}

Exact matching can be stringent. Suppose each reference occupies
a distinct leaf in every tree and all leaf increments are positive.
Two leaves from different trees that point to different references
have zero overlap on $R$. By nonnegativity they must have zero
overlap on a matching batch. Every query must then follow one
reference in all the trees, and matching the diagonal entries
forces equal replication. A label-specific question can require
much less. With $\Delta=M_Q-(g-1)M_R$, the proof needs only
\[
     \Delta\Phi_R^\top\one_n=0,\qquad
     \Delta\Phi_R^\top F=0 .
\]
The first condition matches the total mass in each positive-weight box up to the
common scale. The second matches the totals of the passive scores
in each such box. Both can be checked by summing along tree routes. More directly, form the candidate $Z$ on the right of
\eqref{eq:batchscale} even if balance fails. Let
\[
 c^\top=\frac{\one_{n+m}^\top Z}{n+m},\qquad
 E=\begin{pmatrix}S\\0\end{pmatrix}-L_+Z,\qquad
 \epsilon=\frac{\|E\|_F}{\ell}+\sqrt m\,\|c\|_2 ,
\]
where $0<\ell\le\lambda_2(L_+)$. A root affinity floor $\rho>0$
gives the possibly conservative choice $\ell=(n+m)\rho$ by
comparison with a complete graph. The residual uses a joint
Laplacian product by tree-passes. It requires the batch routes,
but no second linear solve.

\begin{corollary}[Decisions at risk]\label{cor:batchrisk}
Let $\delta_q$ be the gap between the largest and second largest
passive scores on query $q$. For every $\tau>0$ the number of
disagreements is at most
\[
 \#\{q:\delta_q\le\tau\}+
           \frac{2g^4\epsilon^2}{\tau^2}.
\]
\end{corollary}
\begin{proof}
The centered error is $Z_*-(Z-\one c^\top)=L_+^\dagger E$.
Restricting to query rows gives
$\|Z_{*,Q}-g^{-2}Y_0\|_F\le\epsilon$. Reversing a gap larger than
$\tau/g^2$ costs at least $\tau^2/(2g^4)$ in squared row norm by
Cauchy--Schwarz applied to the difference of two class coordinates.
\end{proof}

The bound separates the error in reproducing the overlaps that act
on this field from the fraction of small classification margins.
Uniform reservoir sampling alone controls neither term here. The cuts
were chosen using that reservoir, and labeled pins follow a
different retention rule. The result is conditional. It gives no
distribution-free sample size at which transduction becomes redundant.

\subsection{Realizing the hierarchy of Theorem~\ref{thm:twelve}}\label{app:twelve}
\paragraph{Realization in finite-dimensional space.}
Let $J_r=\one_r\one_r^\top$. In the pair ordering above, the
kernel has the block decomposition

\begin{equation}\label{eq:twelveblocks}
 96 K=17I_{12}+72(I_6\otimes J_2)+6(I_2\otimes J_6)+J_{12}.
\end{equation}
The diagonal completes each path to one. It cancels from the
Laplacian. The other three terms count membership of a pair, a
branch and the population. Their coefficients are \emph{increments}.
For two members of a pair the common increments sum to $(72+6+1)/96$.
The block decomposition is related to the eight-site hierarchy of
\citet{agliari2017dyson}. Here the source has both signs at distinct
levels of the hierarchy. We distinguish two geometric realizations.

The first realizes the distance kernel

$K_{ij}=\exp(-\|x_i-x_j\|_1)$. Give each box of affinity $\phi$
height $-\tfrac12\log\phi$ and each leaf height zero. A coordinate
for every nonroot box is the indicator of membership times the
drop in height from its parent. Only edges on the path from $i$ to
$j$ contribute to their distance. Its length is twice the height of
their common ancestor, as required.

The second uses axis-parallel cuts and the exponential of the
\emph{box range}. A strict binary cut of distinct finite points reduces the range in
both children. Equal heights at the two binary splits implementing
a three-way split cannot be obtained that way. Three trees suffice.

\begin{proposition}[A realization by three random cut trees]\label{prop:real12}
There are twelve points in $\R^5$ and three possible cut trees on
them whose mean range kernel is exactly \eqref{eq:twelveblocks}
at bandwidth one.
\end{proposition}
\begin{proof}
Let $d>0$ solve $2e^{-3d}+e^{-2d}=21/79$. The left side decreases
strictly from three to zero and is below $21/79$ at $d=1$.
Set $c=\log(96/79)$ and $z=\log 79-3d>0$. Use the points
\[
 x_{bjt}=(bz,\ d e_j,\ tc),\qquad b,t\in\{0,1\},\quad
 j=1,2,3 ,
\]
where $e_j$ is a coordinate vector in $\R^3$. The first coordinate
identifies the branch, the next three identify the pair within it
and the last distinguishes pair members. Cut first by branch. In tree $j$
isolate pair $j$ in each branch, separate the remaining two pairs
and finally split each pair. Every indicated split has positive
probability under the random cut rule.

The root range is $z+3d+c=\log96$ and a pair box has range $c$.
Two different pairs in one branch separate twice at range $3d+c$
and once at $2d+c$ across the three trees. Their mean affinity is
$e^{-c}(2e^{-3d}+e^{-2d})/3=7/96$. This gives every entry.
\end{proof}

\paragraph{Dependence on bandwidth normalization.}
For the five-percent rule of Section~\ref{sec:protocol}, replace
$c$ by $20-\log79$, keeping $z,d$ fixed. All three root ranges
are now 20 and the common bandwidth is one. All off-diagonal
affinities acquire the same factor $\alpha=96e^{-20}$. Thus
$K'=(1-\alpha)I+\alpha K$ and $L'=\alpha L$. Equilibrium Poisson
scores scale by $1/\alpha$. With zero anchor, replace the proximal
step by $\delta/\alpha$ and the residual step by $\alpha\eta$.
The proximal scores then scale by $1/\alpha$ and the residual
fields agree exactly. All decisions in Theorem~\ref{thm:twelve}
survive. The construction specifies a possible forest. It does
not claim that averaging unrestricted draws produces this forest's
kernel. Its frequency is a separate question.

\bibliographystyle{plainnat}
\bibliography{anisotropic_full}

\end{document}